\ifdefined\XeTeXversion\else\pdfoutput=1\fi
\documentclass{article}

\usepackage[T1]{fontenc}  %

\usepackage{microtype}
\usepackage{graphicx}
\usepackage{subfigure}
\usepackage{booktabs}
\usepackage{hyperref}

\usepackage[preprint]{icml2027}

\usepackage{amsmath}
\usepackage{amssymb}
\usepackage{mathtools}
\usepackage{amsthm}
\usepackage{multirow}
\usepackage{tabularx}
\usepackage{array}
\usepackage{caption}
\usepackage{placeins}
\usepackage{xcolor}
\usepackage[capitalize,noabbrev]{cleveref}

\theoremstyle{plain}

\theoremstyle{definition}
\newtheorem{definition}{Definition}

\newif\ifChaDone
\newif\ifChaHone
\newif\ifChaHtwo
\newif\ifChaHthree
\newif\ifChaDropAll
\newif\ifAnetDone
\newif\ifAnetHone
\newif\ifAnetHtwo
\newif\ifAnetHthree
\newif\ifAnetDropAll
\newif\ifQvhDone
\newif\ifQvhHone
\newif\ifQvhHtwo
\newif\ifQvhHthree
\newif\ifQvhDropAll
\newif\ifDosePass
\ChaDonetrue
\ChaHonetrue
\ChaHtwotrue
\ChaHthreetrue
\ChaDropAlltrue
\AnetDonetrue
\AnetHonetrue
\QvhDonetrue
\QvhHonetrue

\newcommand{\ChaModels}{10}

\newcommand{\ChaFlips}{12}
\newcommand{\ChaFlipsClean}{3}
\newcommand{\ChaRho}{\ensuremath{-}0.77}
\newcommand{\ChaRhoP}{0.007}
\newcommand{\ChaTauMiou}{0.16}
\newcommand{\ChaTauCiou}{0.82}
\newcommand{\ChaDTau}{0.67}
\newcommand{\ChaDTauLB}{0.49}

\newcommand{\AnetModels}{8}

\newcommand{\AnetFlips}{5}
\newcommand{\AnetFlipsClean}{1}
\newcommand{\AnetRho}{\ensuremath{-}0.60}
\newcommand{\AnetRhoP}{0.065}
\newcommand{\AnetTauMiou}{0.50}
\newcommand{\AnetTauCiou}{0.57}
\newcommand{\AnetDTau}{0.07}
\newcommand{\AnetDTauLB}{0.00}

\newcommand{\AnetNoTLFlips}{1}

\newcommand{\QvhModels}{10}

\newcommand{\QvhFlips}{4}
\newcommand{\QvhFlipsClean}{2}
\newcommand{\QvhRho}{\ensuremath{-}0.33}
\newcommand{\QvhRhoP}{0.174}
\newcommand{\QvhTauMiou}{0.78}
\newcommand{\QvhTauCiou}{0.73}
\newcommand{\QvhDTau}{\ensuremath{-}0.04}
\newcommand{\QvhDTauLB}{\ensuremath{-}0.09}

\newcommand{\DoseDiff}{0.28}

\newcommand{\pf}[1]{\csname if#1\endcsname passes\else fails\fi}

\def\gobbleRF#1flips{}
\let\AnetNoTLFlipsN\AnetNoTLFlips
\renewcommand{\AnetNoTLFlips}{\ifnum\AnetNoTLFlipsN=1 1 robust flip\expandafter\gobbleRF\else\AnetNoTLFlipsN\fi}

\newcommand{\HeadlineShareSota}{66\%}
\newcommand{\AuditPapers}{74}
\newcommand{\AuditEligible}{47}

\newcommand{\AuditCThreeStrict}{8}

\newcommand{\AuditAgreeCOne}{45}
\newcommand{\AuditAgreeCTwo}{46}
\newcommand{\AuditKappaCOne}{0.65}
\newcommand{\AuditEligibleLatest}{11}

\newcommand{\AuditEligibleOurs}{10}

\newcommand{\AuditNotEligible}{27}
\newcommand{\AuditCOneWord}{three}

\newcommand{\AuditCTwoWord}{two}

\newcommand{\AuditCiteNoFloorWord}{seven}
\newcommand{\AuditCThreeStrictWord}{eight}

\newcommand{\HeadlineShareRegime}{47\%}   %

\icmltitlerunning{Mind the Floor: How Much of a Temporal Video Benchmark Needs No Video?}

\begin{document}

\twocolumn[
  \icmltitle{Mind the Floor: How Much of a Temporal Video Benchmark Needs No Video?}

  \begin{icmlauthorlist}
    \icmlauthor{Monish Soundar Raj}{}
  \end{icmlauthorlist}

  \icmlkeywords{evaluation, benchmarks, temporal grounding, video LLMs, pre-registration}

  \vskip 0.25in
  {\begin{center}
    \includegraphics[width=0.93\textwidth]{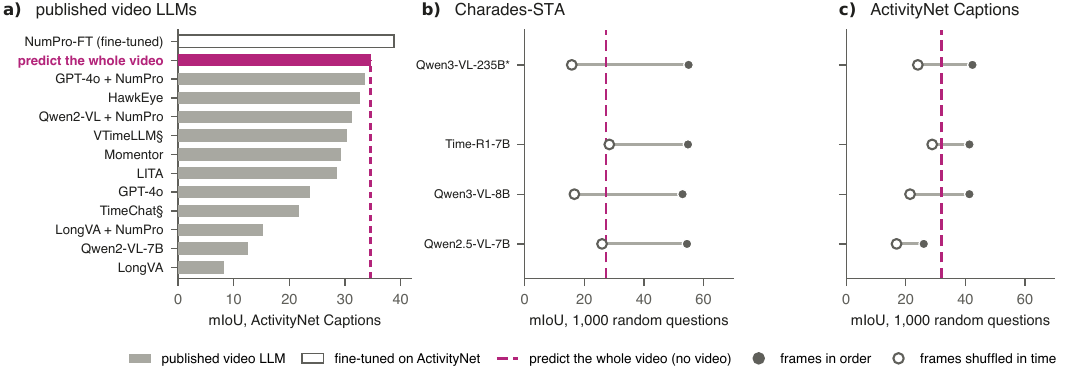}
    \captionof{figure}{\textbf{A prediction that never looks at the video sets a high floor.} (a) Predicting the whole
    video for every ActivityNet Captions val\_2 query, against all twelve video LLMs in one published
    table~\citep{wu2024numberit}, which does not name its split (on val\_1 the floor is above 9 of the 12); only a model
    fine-tuned on ActivityNet is above it. \S: trained on data that include ActivityNet Captions. (b, c) Three open 7--8B models and a frontier model
    (*) on 1,000 questions drawn uniformly from each benchmark, with the frames in order (filled) and shuffled in time
    (open). Shuffling costs them 26 to 39 points on Charades-STA and 9 to 20 on ActivityNet, and each of these four that clears
    the floor in order falls below it, or to within 1.1 points of it, once its frames are shuffled, so they use the video (\cref{sec:protocol}).}
    \label{fig:teaser}
  \end{center}}
  \vskip 0.1in
]

\makeatletter\global\icml@noticeprintedtrue\makeatother
{\let\thefootnote\relax\footnotetext{\textit{Preprint, version 2, December 2026.}}}

\begin{abstract}
Temporal video benchmarks, such as moment retrieval, grounded question answering and event boundary detection, are
read as measures of how well a model watches the video. We report three findings. First, much of their score is
available without watching: returning the whole video, a window fitted on the training labels, a model that reads only
the question, or evenly spaced boundaries score from the annotations alone, as blind baselines showed before video LLMs; yet in an LLM-assisted audit with rules
fixed in advance, only \AuditCOneWord\ of the \AuditEligible\ papers behind today's comparison tables report one. On the median of nine grounding benchmarks such a content-free floor
reaches \HeadlineShareRegime\ of the best same-split result when neither side uses the benchmark's training annotations
and \HeadlineShareSota\ when both may, and on Kinetics-GEBD nine evenly spaced boundaries per clip come within 0.008 F1 of
the newest unsupervised method. Second, the evaluation protocol can decide whether a model clears the floor: on
ActivityNet Captions three of the eight open video LLMs that pass our parse rule score below the whole-video guess, and
changing only the prompt and parser moves one from 9.0 mIoU above it to 1.6 below. Third, in a pre-registered test with
ten models (eight on the confirmatory benchmark), re-annotation reorders models on Charades-STA, where it shortened
the windows of the sentences it kept, and answer length accounts for it, replicating a pilot. On ActivityNet Captions, the
confirmatory benchmark, the shorter moments come from new, finer-grained questions instead; the primary pool reorders,
but not once the reproduction check sets two models aside, and the length explanation is not supported. We recommend reporting floor-normalised
mIoU with the protocol and label set, and release floorcheck, every model's per-query predictions and a reporting
checklist.
\end{abstract}

\section{Introduction}
\label{sec:intro}

Progress in machine learning is reported as a number on a benchmark, and the number is trusted to the extent that it
measures the capability the benchmark names. Benchmarks can instead reward regularities of their annotations:
hypothesis-only models do well on natural language inference~\citep{poliak2018hypothesis,gururangan2018artifacts},
blind models on visual question answering~\citep{goyal2017vqav2,agrawal2018dontjust}, and re-labelling reorders
ImageNet models~\citep{beyer2020imagenet,northcutt2021labelerrors}. For structured outputs the problem has a simple
form: a predictor that ignores the input still scores, and its score, the benchmark's \emph{content-free floor}, is a
property of the label distribution alone. We measure it for temporal video understanding, where progress is reported as
mean IoU between a predicted and an annotated interval (temporal grounding) or F1 between predicted and annotated event
boundaries, and these scores are read as how well a model watches.

In temporal grounding this was shown before video LLMs: a moment-frequency prior reached 19.4 R@1 on
DiDeMo against 28.1 for the proposed model~\citep{hendricks2017localizing}, a query-only model (Blind-TAN) came close to the best model on ActivityNet
Captions, whose accuracy barely changed when the video was shuffled~\citep{otani2020moment}, and predicting the whole
video (PredictAll) matched the state of the art there at R@1, IoU~0.3~\citep{yuan2021closer}. Few papers report it: in an audit whose rules were fixed before it began, \AuditCOneWord\ of the \AuditEligible\ papers
behind the comparison tables we use that report grounding results report a content-free baseline, and \AuditCiteNoFloorWord\ of the \AuditCThreeStrictWord\ that cite these studies
report none (\cref{app:audit}).

\paragraph{Finding 1: a floor that never looks reaches half to two thirds of the state of the art.} Predicting the whole video
scores, on each question, the share of the video that the annotated moment covers (\cref{eq:whole}). On ActivityNet
Captions that share is a third on average. The guess scores 34.6 mIoU on val\_2, above 11 of 12 video LLMs in a
standard table (\cref{fig:teaser}a), and beats all eight open video LLMs we ran at once on 23\% of the questions
(\cref{app:wins}). A model that reads only the question scores 43.2, and only two of the 18 open-model runs we paired
with it beat it (\cref{app:queryonly}). On the median of nine benchmarks that video LLMs report on, a content-free floor
reaches \HeadlineShareRegime\ of the best same-split result when neither side uses the benchmark's training annotations,
and \HeadlineShareSota\ when both may (\cref{fig:floor-share}). On event boundaries the floor is a timer: on
Kinetics-GEBD nine evenly spaced boundaries per clip score 0.737 F1, 0.008 below the newest unsupervised method,
because at the official tolerance the grid covers the clip (\cref{eq:grid}, \cref{sec:gebd}).

\paragraph{Finding 2: the protocol can decide who clears the floor.} In our runs, three of the eight open video LLMs
that pass our parse rule score below the whole-video floor on ActivityNet Captions, and which side of it a model lands
on can depend on how it is run: Time-R1 is 9.0 mIoU above the floor under its own prompt and 1.6 below it under a
common harness, which makes it answer with shorter spans (\cref{sec:protocol}). The protocol also sets what training
appears to buy: two reinforcement-learning models gain 2 to 8 mIoU over their base under one harness and 12 to 17 under
their own protocols, where the base fails our parse rule; \citet{evidence2026} measure such gains with the base under
each RL model's prompt. The models do use the video: shuffling the frames takes every model that clears the floor, from
7B models to a 235B frontier model, below it or to within 2 points of it.

\paragraph{Finding 3: labels can reorder models; length explains it on Charades.} TimeLens~\citep{zhang2025timelens}
re-annotated three grounding benchmarks with mostly shorter moments and reported that rankings change;
\citet{evidence2026} traced much of the change on Charades-STA to interval length. We tested that explanation with a
plan locked before any of our ten-model runs were scored (\cref{sec:labels}). On Charades-STA, which replicates the
pilot, the re-annotation shortened the windows of the sentences it kept, and all three pre-registered tests pass: the
label sets reorder models, and a score that ignores answer length restores agreement. On ActivityNet Captions, the
confirmatory benchmark, the kept sentences' windows did not shrink; the shorter moments come from new, finer-grained
questions. There the primary pool reorders, mostly through models trained on the new labels, but not once the plan's
reproduction rule sets aside the two models whose scores differ from TimeLens's published ones by more than 2 mIoU
(\cref{sec:labels}). The length explanation is not supported (H2 and H3 fail), and the dose-response check fails.

\paragraph{What to report.} A temporal benchmark score needs three things next to it: the content-free floor, the
protocol and the label set. We contribute floors for 23 temporal benchmarks and an audit of whether papers report them
(\cref{sec:floors,app:audit}); runs of fifteen open 4--12B, two frontier-scale and two video-native models under fixed,
swapped and authors' own protocols, with a frame-shuffling control (\cref{sec:protocol}); a pre-registered
test of whether label conventions decide rankings (\cref{sec:labels}); and one recommended score, floor-normalised
mIoU, with a checklist and floorcheck (\cref{sec:scores}). \cref{app:claims} tags each claim as pre-registered,
descriptive or exploratory.

\section{Related work}
\label{sec:related}

\paragraph{Content-free baselines and benchmark audits.} Benchmarks have also been audited through re-collected
test sets~\citep{recht2019imagenet}, arbitrary protocol choices~\citep{dehghani2021lottery} and lenient metrics under
which random predictions beat published time-series anomaly detectors~\citep{kim2022tsad,wu2021tsadflawed}, the closest
analogue to our event-boundary finding (SODA~\citep{fujita2020soda} is one for dense captioning). In video, single-frame
and blind baselines recalibrated summarisation and video-language
tasks~\citep{otani2019summaries,buch2022revisiting,lei2022singleframe}, equal splits are standard in unsupervised action
segmentation~\citep{sarfraz2021twfinch}, and shuffled frames test temporal order~\citep{huang2018whatmakes,liu2024tempcompass};
MMStar~\citep{chen2024mmstar}, video QA audits~\citep{tvbench2024,temporalbench2024,breakingdown2025},
TempCore~\citep{ok2026tempcore} and Video-Index~\citep{videoindex2026} find questions answerable without the image or
the video. These concern answers to questions; we study structured temporal outputs, where the shortcut is the shape of
the annotations.

\paragraph{Bias in temporal grounding.} Beyond the baselines in the introduction, \citet{otani2020moment} found that
human re-annotators score no better than the models; out-of-distribution re-splits~\citep{yuan2021closer}, debiasing
methods~\citep{lan2022debiased,zhou2021embracing,yang2021deconfounded,nan2021interventional,zhang2021debiasing,liu2022reducing},
shuffled videos~\citep{hao2022shuffling} and long videos~\citep{soldan2022mad} counter location bias, and fine-tuned
video LLMs memorise dataset shortcuts~\citep{han2026slotvtg}. \citet{evidence2026} test, with a placebo-controlled likelihood audit, whether answers rest on
the event's frames (post-training for accuracy does not raise this), fit a Charades prior window ([0, 0.47]; ours: [0, 0.46]), and on 870 Charades questions find that two label sets barely agree, mostly through interval length,
and that blind answering and one annotation style account for part of reinforcement-learning gains. Our floors are versions of these baselines; new here is whether the field absorbed them (the
audit), how much they explain on the 23 benchmarks video LLMs report on in 2024--26, ten models under fixed and
swapped protocols, the event-boundary audit and a pre-registered test of the length explanation (\cref{tab:related}).

\section{Finding 1: a content-free floor reaches half to two thirds of the state of the art}
\label{sec:floors}

In temporal grounding a model reads a video of duration $D$ and a sentence and returns an interval $p=[p_s,p_e]$; it is
scored by its temporal IoU with the annotated interval $g=[g_s,g_e]\subseteq[0,D]$, averaged over queries (mIoU) or
thresholded (R@0.3/0.5/0.7). In generic event boundary detection (GEBD)~\citep{shou2021gebd} it returns a set of time
points, scored by F1 against each annotator's boundaries at a tolerance of a fraction $\delta$ of the clip. Video LLMs
report on a common set of grounding benchmarks: Charades-STA~\citep{gao2017tall}, ActivityNet
Captions~\citep{krishna2017densecap}, QVHighlights~\citep{lei2021momentdetr}, NExT-GQA~\citep{xiao2024nextgqa},
ReXTime~\citep{chen2024rextime}, E.T.~Bench~\citep{liu2024etbench} and, recently, TVGBench~\citep{wang2025timer1} and
TimeLens-Bench~\citep{zhang2025timelens}. We cover 23 benchmarks: the 15 in \cref{tab:vtg-floors}, TACoS and YouCook2
steps~\citep{regneri2013tacos,zhou2018youcook2}, TimeLens's three re-annotations, and three GEBD datasets
(\cref{app:benchmarks}).

\begin{definition}
A \emph{content-free predictor} maps a query to an output using only the video's duration, statistics of the training
annotations and, at most, the query text; it never reads a frame. Its score on a benchmark is that benchmark's
\emph{content-free floor}.
\end{definition}

We use four for grounding, each a version of a pre-LLM baseline. \emph{Whole video} returns $[0,D]$ (PredictAll
in \citet{yuan2021closer}). \emph{Fixed window} returns one relative window $[aD, bD]$ with $a,b$ chosen on the
training split (a one-window prior, as in \citet{hendricks2017localizing,otani2020moment}). \emph{Text kNN} returns the
median relative start and end of the 50 training queries with the most similar wording (TF-IDF), scaled to $D$ (a
non-parametric query-only predictor). \emph{Query-only} is a small network trained on the training queries alone to
score every relative window, a modern Blind-TAN (\cref{app:queryonly}). For boundaries, \emph{grid} places $k$ evenly
spaced points with $k$ chosen on the training split. Where a benchmark has no training split, only untuned predictors
count as floors; a window chosen on the test set is reported only as an upper bound. NExT-GQA has grounding labels only
for validation and test, so its window is fitted on validation and scored on test. A benchmark's reported floor is the
highest of its train-fitted or untuned predictors (\cref{tab:vtg-floors-full} lists each); in our own runs we use the
untuned whole video, which is lower or equal. All are scored with each benchmark's official metric; on NExT-GQA our
whole-video row reproduces the benchmark's own random row.

Because $g\subseteq[0,D]$, the whole video's intersection with $g$ is $g$ and their union is $[0,D]$, so
\begin{equation}
\mathrm{IoU}([0,D], g) = (g_e - g_s)/D .
\label{eq:whole}
\end{equation}
Predicting the whole video therefore scores an mIoU equal to the mean share of the video that the annotated moments
cover, and an R@$\theta$ equal to the fraction of moments that cover at least $\theta$ of it. In Charades-STA, 547 of the 3,679 annotated moments we use end after the video's stated duration, so the
whole-video floor (27.0) is slightly below the mean share of the video (27.6\%).

For boundaries, a predicted boundary counts when it lies within $\delta D$ of an annotated one. Place $k$ boundaries
at $iD/(k+1)$, $i=1,\dots,k$: consecutive points are $D/(k+1)$ apart, so if
\begin{equation}
1/(k+1) \le 2\delta ,
\label{eq:grid}
\end{equation}
every time in $[D/(k+1)-\delta D,\ kD/(k+1)+\delta D]$ lies within $\delta D$ of a grid point. At the official GEBD
tolerance $\delta=0.05$, nine points cover $[0.05D, 0.95D]$: every annotated boundary away from the clip's ends lies
within tolerance of a grid point. Because matching is one-to-one, two boundaries near the same grid point cannot both
match, so a grid's F1 depends on how many boundaries annotators place and how evenly. Neither floor involves the video,
and both are known before any model is run.

\subsection{Temporal grounding}

\begin{table}[t]
\centering\footnotesize
\caption{Content-free floors against published models (sources and every model: \cref{tab:vtg-floors-full}).
\emph{Floor}: $^\mathrm{T}$fitted on the training split (NExT-GQA: validation), else untuned. \emph{Below}: models in
the source table at or below it; \emph{Table best}: their top score. \emph{Share}: the floor as a percentage of the best
same-split result found, not of Table best, when both sides may use the benchmark's training annotations (\cref{tab:sota}), and the untuned
floor against the best result without benchmark training when neither does (\cref{tab:regime}); for the controls,
built to defeat such a guess, the share of Table best. $^*$fine-tuned on the benchmark; $^\dagger$floor on validation, results
on test; $^\S$trained on Charades-STA, which Charades-CD re-splits.}
\label{tab:vtg-floors}
\setlength{\tabcolsep}{2.6pt}
\begin{tabular}{@{}llrrrrr@{}}
\toprule
 & & & & Table & \multicolumn{2}{c}{Share (\%)} \\
\cmidrule(l){6-7}
Benchmark & Metric & Floor & Below & best & Both & Neither \\
\midrule
ActivityNet & mIoU & 43.2$^\mathrm{T}$ & 12/12 & 38.8$^*$ & 82 & 84 \\
Charades-STA & mIoU & 34.0$^\mathrm{T}$ & 7/11 & 41.4$^*$ & 53 & 47 \\
NExT-GQA & mIoU & 24.7$^\mathrm{T}$ & 9/9 & 21.7 & 66 & 63 \\
ReXTime$^\dagger$ & mIoU & 37.3 & 14/14 & 36.3 & 83 & 83 \\
E.T.~Bench TVG & F1 & 30.7$^\mathrm{T}$ & 17/21 & 43.9 & 44 & 41 \\
TVGBench & R@0.5 & 17.5$^\mathrm{T}$ & 1/6 & 29.4 & 45 & 10 \\
YouCook2 loc. & F1 & 25.5$^\mathrm{T}$ & 6/6 & 22.4 & 70 & 2 \\
VUE-TR & AUC & 17.2 & 2/5 & 39.6 & 43 & 43 \\
V-STaR & tIoU & 19.3 & 10/13 & 24.5 & 66 & 66 \\
\emph{Median} & & & & & \emph{66} & \emph{47} \\
\midrule
\multicolumn{7}{@{}l}{\emph{Controls with low floors}} \\
Charades-CD & R@0.5 & 15.2$^\mathrm{T}$ & 0/5 & 64.3$^\S$ & \multicolumn{2}{c}{24} \\
QVHighlights & HIT@1 & 11.1$^\mathrm{T}$ & 0/9 & 70.7 & \multicolumn{2}{c}{16} \\
Ego4D-NLQ & F1 & 1.1 & 6/21 & 10.2 & \multicolumn{2}{c}{11} \\
VUE-TR-V2 & AUC & 10.5 & 0/4 & 49.6 & \multicolumn{2}{c}{21} \\
MomentSeeker & R1@0.3 & 2.6 & 0/18 & 29.6 & \multicolumn{2}{c}{9} \\
ExtremeWhen & mIoU & 0.27 & 1/7 & 11.5 & \multicolumn{2}{c}{2} \\
\bottomrule
\end{tabular}
\end{table}

\begin{figure}[t]
\centering
\includegraphics[width=\columnwidth]{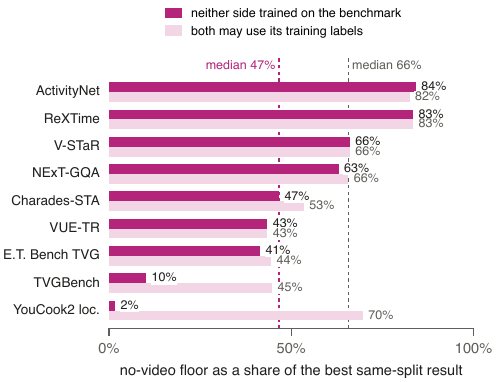}
\caption{\textbf{How much of each benchmark needs no video,} with the training regime matched: the content-free floor
as a share of the best same-split result, when neither side trains on the benchmark (the untuned floor against the best
result without benchmark training) and when both may (\cref{tab:regime}). Controls built to defeat such guesses have
low floors (\cref{tab:vtg-floors}).}
\label{fig:floor-share}
\end{figure}

\paragraph{Against published results.} On the median of the nine
main grounding benchmarks, a content-free floor reaches \HeadlineShareRegime\ of the best same-split result found up to
December 2026 when neither side uses the benchmark's training annotations, and \HeadlineShareSota\ when both may
(\cref{fig:floor-share}; \cref{tab:regime,tab:sota}). On the low-floor controls the floor is 2\% to 24\% of the best score in
the source table (\cref{tab:vtg-floors}). In the
score we recommend (\cref{sec:scores}), zeroed at these floors, those best results recover a median of 0.17 of the room above the floor when
both sides may train on the benchmark and 0.23 when neither does. At R@0.5 and
R@0.7 the median floor is 19.3 and 10.5 (\cref{tab:recall-floors}). Within single tables the floor is at or above most of the video LLMs compared on
ActivityNet, Charades-STA, NExT-GQA, ReXTime, YouCook2 and E.T.~Bench (the \emph{Below} column). These comparisons cross settings:
ReXTime's models are scored on other splits, E.T.~Bench's commercial models on a subset, and models fine-tuned on
YouCook2 do beat its floor. The strongest
floor, the query-only model, is above every model in ActivityNet's standard table (\cref{app:queryonly}).

\begin{table*}[t]
\centering\small
\caption{\textbf{The headline share with the training regime matched.} Left: the untuned floor (whole video, no training annotation used) against the best same-split result without training on the benchmark; neither side uses the benchmark's training annotations. Right: the reported floor (\cref{tab:vtg-floors}, which may be fitted on the training split) against the best same-split result overall, which may also use them. Share: floor as a percentage of the result, from the values shown. FN: the result in the recommended score of \cref{sec:scores}, (result $-$ floor)/(100 $-$ floor), the share of the room above the floor it recovers. Published values as in \cref{tab:sota}.}
\label{tab:regime}
\setlength{\tabcolsep}{4pt}
\begin{tabular}{@{}lrrrrrrrr@{}}
\toprule
 & \multicolumn{4}{c}{No training annotations on either side} & \multicolumn{4}{c}{Both may use them} \\
\cmidrule(lr){2-5}\cmidrule(l){6-9}
Benchmark (split, metric) & Untuned floor & Best without & Share & FN & Reported floor & Best found & Share & FN \\
\midrule
ActivityNet Captions (val\_2, mIoU) & 34.6 & 41.1 & 84 & 0.10 & 43.2 & 52.4 & 82 & 0.16 \\
Charades-STA (test, mIoU) & 27.1 & 58.1 & 47 & 0.43 & 34.0 & 63.6 & 53 & 0.45 \\
NExT-GQA (test, mIoU) & 21.1 & 33.5 & 63 & 0.16 & 24.7 & 37.6 & 66 & 0.17 \\
ReXTime (val, mIoU) & 37.3 & 44.7 & 83 & 0.12 & 37.3 & 44.7 & 83 & 0.12 \\
E.T.~Bench TVG (F1) & 28.6 & 69.0 & 41 & 0.57 & 30.7 & 69.0 & 44 & 0.55 \\
TVGBench (R@0.5) & 4.0 & 39.1 & 10 & 0.37 & 17.5 & 39.1 & 45 & 0.26 \\
YouCook2 localisation (val, F1) & 0.4 & 23.6 & 2 & 0.23 & 25.5 & 36.6 & 70 & 0.15 \\
VUE-TR (IoU AUC) & 17.2 & 39.6 & 43 & 0.27 & 17.2 & 39.6 & 43 & 0.27 \\
V-STaR (chain 1, m\_tIoU) & 19.3 & 29.2 & 66 & 0.12 & 19.3 & 29.2 & 66 & 0.12 \\
\midrule
Median & & & 47 & 0.23 & & & 66 & 0.17 \\
\bottomrule
\end{tabular}
\end{table*}

\paragraph{Controls and re-annotation.} Floors are low where moments are short relative to the video: QVHighlights
HIT@1, Ego4D-NLQ~\citep{grauman2022ego4d}, and long-video benchmarks such as VUE-TR-V2 and MomentSeeker
(\cref{tab:vtg-floors}). Shorter re-annotated moments lower them too: TimeLens's labels take the whole-video floor from
27.0 to 18.9 on Charades and from 33.1 to 18.3 on ActivityNet (\cref{app:relabel,app:moved}).

\subsection{Event boundaries: a timer nearly matches the field}
\label{sec:gebd}

On Kinetics-GEBD~\citep{shou2021gebd,kay2017kinetics} each clip of about 10\,s is annotated by about five raters, and
a predicted boundary counts if it lies within 5\% of the clip's duration of an unmatched human boundary, scored
against whichever rater it matches best (F1@0.05). Our port of the official code reproduces DDM-Net's~\citep{tang2022ddm}
published 0.764 from its released predictions and Temporal Perceiver's~\citep{tan2023temporalperceiver} 0.748 from its
released checkpoint, both exactly.

\begin{table}[t]
\centering\small
\caption{Kinetics-GEBD validation (18,465 clips), official protocol. No-video rows read only the clip's duration;
their parameters are chosen on the training split. Avg F1 averages tolerances from 5\% to 50\%. Published methods in
\cref{tab:gebd-board}; released models re-scored in \cref{app:gebd}.}
\label{tab:gebd}
\setlength{\tabcolsep}{4pt}
\resizebox{\columnwidth}{!}{\begin{tabular}{@{}llcc@{}}
\toprule
& Method & F1@0.05 & Avg F1 \\
\midrule
\multirow{3}{*}{No video} & Random positions & 0.546 & -- \\
& Nine evenly spaced & 0.737 & 0.781 \\
& Grid, every 1.5\,s & 0.688 & 0.873 \\
\midrule
\multirow{3}{*}{Unsupervised} & UBoCo~\citep{kang2022uboco} & 0.703 & 0.867 \\
& FlowGEBD~\citep{gothe2024flowgebd} & 0.713 & 0.845 \\
& LVLM, Nov.\ 2026~\citep{lvlmgebd2026} & 0.745 & 0.865 \\
\midrule
\multirow{3}{*}{Supervised} & DDM-Net & 0.764 & 0.873 \\
& DyBDet~\citep{zheng2024dybdet} & 0.796 & 0.890 \\
& BasicGEBD, CSN (released) & 0.821 & 0.902 \\
\bottomrule
\end{tabular}}
\end{table}

\paragraph{The floor.} Nine evenly spaced boundaries per clip, a count chosen on the training split, score 0.737
(\cref{tab:gebd}): above every unsupervised method we found published before November 2026 and 0.008 below the newest;
the strongest released supervised model reaches 0.821. A grid with no fitted parameter, one boundary per second, scores
0.726, above FlowGEBD (0.713), though only two of the fixed spacings we tried beat it (\cref{app:moved}).

\begin{figure}[t]
\centering
\includegraphics[width=\columnwidth]{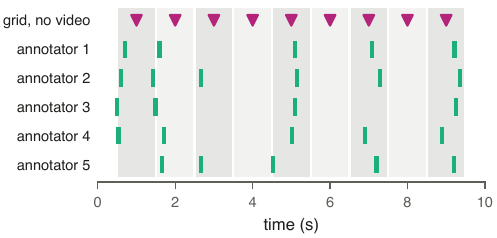}
\caption{One 10\,s Kinetics-GEBD validation clip: a boundary every second, placed without the video (top), against
the five annotators (green). Grey: the official tolerance around each grid point ($\pm$5\% of the clip). The windows
tile the clip, so all 25 annotated boundaries fall inside one. The clip is the first in the validation set with five
annotators, 3 to 6 boundaries each, and rater consistency of at least 0.5.}
\label{fig:gebd-clip}
\end{figure}

\paragraph{Why.} \cref{eq:grid} does most of the work: at a 5\% tolerance nine points cover the clip (\cref{fig:gebd-clip}), and 93.9\% of
human boundaries lie within tolerance of a 1\,s grid point. The rest comes from how evenly raters space boundaries.
Scored against annotations whose boundaries are moved to random positions in each clip, the 1\,s grid drops from 0.726
to 0.630, while against synthetic labels built from each rater's own gaps in shuffled order the nine-point grid scores
as on the real labels. The floor is a property of the annotations' spacing, not of where events happen; it is lower on
TAPOS~\citep{shao2020tapos} and weak on HMDB-GEBD, whose clips are short (\cref{app:gebd}).

\paragraph{Protocol choices that favour a timer.} Best-of-raters scoring lifts the grid from 0.585 against the first
rater alone to 0.726 against the best of five. Avg F1, which adds looser tolerances, rewards it outright: one boundary
every 1.5\,s ties DDM-Net (0.873), and 7 of 28 released runs are significantly below it. A strict 2\% tolerance
separates them again. And the community's evaluation code exists in a seconds and a frames version that differ by as
much as recent state-of-the-art margins on identical predictions (\cref{app:gebd}).

\section{Finding 2: the protocol can decide who clears the floor}
\label{sec:protocol}

\paragraph{Models.} We ran ten open 7--8B video LLMs: Qwen2.5-VL-7B~\citep{bai2025qwen25vl} and three models built on it
(Time-R1~\citep{wang2025timer1}, VideoChat-R1~\citep{li2025videochatr1}, TimeLens-7B~\citep{zhang2025timelens}),
MiMo-VL-7B-RL~\citep{xiaomi2025mimovl}, Qwen3-VL-8B~\citep{bai2025qwen3vl} and TimeLens-8B,
VideoChat-Flash~\citep{li2024videochatflash}, InternVL3.5-8B~\citep{wang2025internvl35} and
LLaVA-OneVision-7B~\citep{li2024llavaonevision} (\cref{tab:protocols}). They use five vision encoders but two families
of language model: nine use a Qwen language model, MiMo-VL its own. Each runs greedily under one fixed protocol for
both label sets of \cref{sec:labels}: the TimeLens evaluation harness for the Qwen and TimeLens models and MiMo-VL,
otherwise the model's own grounding prompt and parser, or the input format TimeLens used for it. Under the TimeLens
labels the five harness models reproduce TimeLens's published scores within 1.9 mIoU; Time-R1, VideoChat-R1 and
VideoChat-Flash differ by more than 2 on at least one benchmark, and as pre-registered the analysis is repeated without
them (\cref{app:repro}).
Outside this pool and exploratory: the same models under a second protocol, four models under their authors' own
evaluation code, two models released in 2026, two frontier-scale models (Qwen3-VL-235B and Kimi K3.1) and two that read the video
file itself (Pegasus 1.5 and Nova Pro; \cref{app:shuffle,app:icmlruns}).
\cref{tab:charades} gives the pool and the protocol swap in the recommended score of \cref{sec:scores}, 0 at the floor (every run: \cref{tab:fn-full}).

\begin{table}[t]
\centering\small
\caption{\textbf{The recommended score} for the pre-registered pool and the protocol swap: floor-normalised mIoU,
0 at the whole-video floor $f$ (bottom row, mIoU), under the original (O) and TimeLens (C) labels; bold: below the
floor. excl.: under 95\% of answers parse. $^\dagger$trained on TimeLens-style labels; $^\ddagger$on Charades-STA;
$^\S$on data that include ActivityNet. Every run, with mIoU: \cref{tab:fn-full}.}
\label{tab:charades}
\setlength{\tabcolsep}{2.6pt}
\resizebox{\columnwidth}{!}{\begin{tabular}{@{}llcccc@{}}
\toprule
 & & \multicolumn{2}{c}{Charades-STA} & \multicolumn{2}{c}{ActivityNet} \\
\cmidrule(lr){3-4}\cmidrule(l){5-6}
Model & Protocol & O & C & O & C \\
\midrule
\multicolumn{6}{@{}l}{\emph{Pre-registered pool, one fixed protocol each}} \\
VideoChat-R1-7B$^\ddagger$ & own & 0.40 & 0.25 & 0.10 & 0.20 \\
Time-R1-7B & own & 0.38 & 0.24 & 0.13 & 0.23 \\
Qwen2.5-VL-7B & harness & 0.38 & 0.26 & \textbf{$-$0.10} & 0.17 \\
Qwen3-VL-8B & harness & 0.37 & 0.36 & 0.12 & 0.35 \\
VideoChat-Flash-7B$^\S$ & own & 0.29 & 0.26 & \textbf{$-$0.12} & 0.09 \\
TimeLens-8B$^\dagger$ & harness & 0.24 & 0.45 & 0.09 & 0.43 \\
TimeLens-7B$^\dagger$ & harness & 0.21 & 0.37 & 0.06 & 0.34 \\
MiMo-VL-7B-RL & harness & 0.14 & 0.24 & excl. & excl. \\
InternVL3.5-8B & harness prompt & 0.03 & 0.18 & \textbf{$-$0.08} & 0.15 \\
LLaVA-OneVision-7B & harness prompt & \textbf{$-$0.25} & \textbf{$-$0.11} & excl. & excl. \\
\midrule
\multicolumn{6}{@{}l}{\emph{Exploratory: a second protocol}} \\
Time-R1-7B & harness & 0.41 & 0.24 & \textbf{$-$0.02} & 0.20 \\
VideoChat-R1-7B$^\ddagger$ & harness & 0.43 & 0.24 & 0.00 & 0.21 \\
Qwen2.5-VL-7B & Time-R1's & excl. & -- & excl. & excl. \\
InternVL3.5-8B & Time-R1's prompt & -- & -- & \textbf{$-$0.08} & -- \\
\midrule
\multicolumn{6}{@{}l}{\emph{Exploratory: the authors' own code}} \\
MiMo-VL-7B-RL & own code & 0.31 & 0.32 & \textbf{$-$0.01} & 0.25 \\
TRACE$^\S$ & own code & 0.10 & 0.10 & 0.07 & 0.18 \\
Grounded-VideoLLM & own code & 0.26 & 0.15 & 0.16 & 0.20 \\
TimeChat$^\S$ & own code & excl. & excl. & excl. & excl. \\
\midrule
\multicolumn{6}{@{}l}{\emph{Exploratory: released in 2026, and a frontier model}} \\
Qwen3.5-9B & harness & 0.47 & 0.35 & 0.17 & 0.40 \\
Gemma-4-12B & harness & 0.02 & 0.17 & \textbf{$-$0.05} & 0.18 \\
Qwen3-VL-235B & 32 frames & 0.38 & -- & 0.16 & -- \\
\midrule
Floor $f$ (mIoU) & & 27.0 & 18.9 & 33.1 & 18.3 \\
\bottomrule
\end{tabular}}
\end{table}

\paragraph{Against the floor.} On ActivityNet Captions three of the eight models that pass the parse rule score below
the whole-video floor of the original labels (33.1 mIoU on 5,196 val\_2 questions): VideoChat-Flash, Qwen2.5-VL-7B and
InternVL3.5-8B (\cref{tab:charades}), and so do the two the rule excludes (MiMo-VL 27.0, LLaVA-OneVision 12.4).
All three stay below it under the other prompts we tried (\cref{tab:variants}).
Time-R1 clears the floor by 9.0 points and Qwen3-VL-235B, given 32 timestamped frames, by 10.4 (95\% video-bootstrap
interval 9.1 to 11.7); of two models released in 2026, Qwen3.5-9B~\citep{qwen2026qwen35} clears it and
Gemma-4-12B~\citep{gemma2026gemma4} does not (\cref{app:new2026}). On 300 questions reweighted to the full set's moment
lengths, Kimi K3.1 and Pegasus 1.5 are 9.0 and 6.8 above it and Nova Pro is below it (\cref{app:shuffle}).
On Charades-STA, whose floor is lower (27.0), the strongest pool models clear it by 27 to 29 points (Qwen3.5-9B by 34.5),
while LLaVA-OneVision
is far below it and InternVL3.5 only just above it (\cref{tab:charades}).

\begin{figure}[t]
\centering
\includegraphics[width=\columnwidth]{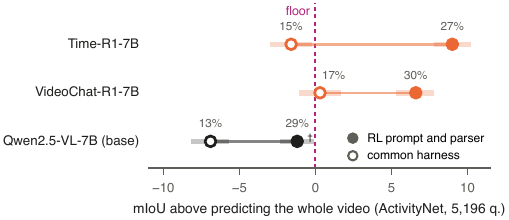}
\caption{\textbf{The protocol decides which side of the floor a model lands on.} ActivityNet Captions, all 5,196
original-label questions: mIoU above predicting the whole video, with 95\% video-bootstrap intervals. Filled: each RL
model under its own prompt and parser, and their base under Time-R1's ($^\dagger$94.1\% of its answers parse, under the
95\% rule); open: all three under the TimeLens harness. Numbers: the share of the video the answers cover
(\cref{tab:icmlruns}).}
\label{fig:swap}
\end{figure}

\paragraph{Swapping the protocol (exploratory).} Published numbers for one checkpoint already disagree:
Qwen2.5-VL-7B is reported at 29.0~\citep{li2025videochatr1} and 43.6~\citep{bai2025qwen25vl} mIoU on Charades-STA, and
it scores 39.2 to 54.7 in our runs under three protocols. On all of ActivityNet's original labels, running Time-R1 and
VideoChat-R1 under the TimeLens harness instead of their own prompts and parsers takes them from 9.0 and 6.6 points
above the floor to $-1.6$ and $0.3$ (\cref{fig:swap}).
The harness nearly halves the share of the video they answer with, while their length-free cIoU barely moves: answer
length, not where they look, decides which side of the floor they land on. Under the TimeLens labels, whose moments are
shorter, both stay well above the floor either way, and with both under the harness the pre-registered ActivityNet
pool keeps two robust flips instead of five (a sensitivity check, not a re-test).

Four models under their authors' own code, TRACE~\citep{guo2024trace}, Grounded-VideoLLM~\citep{wang2024groundedvideollm},
TimeChat~\citep{ren2024timechat} and MiMo-VL, split the same way on ActivityNet's original labels (\cref{tab:fn-full}), and
the protocol also decides whether a run counts: MiMo-VL parses 92.9\% of its ActivityNet answers under the harness,
below our 95\% rule, and 99.6\% under its own task; Grounded-VideoLLM clears the floor by 10.2 points with its inference
script's prompt and parses 2.5\% of its answers with its paper's (\cref{tab:icmlruns}).

\begin{figure*}[t]
\centering
\includegraphics[width=\textwidth]{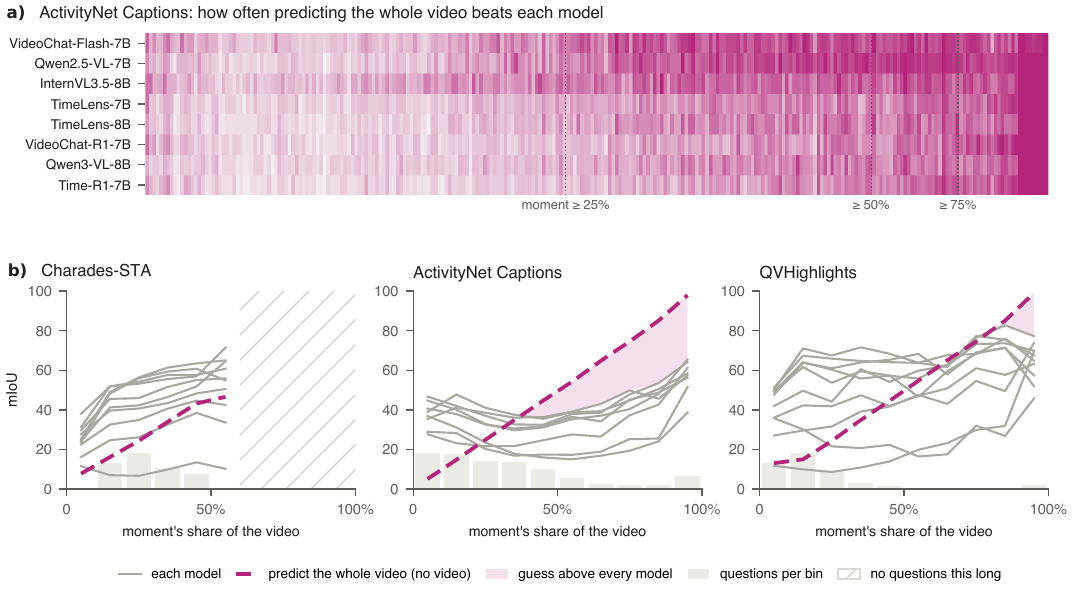}
\caption{\textbf{Where the no-video guess wins (exploratory).} (a) ActivityNet Captions, original labels: for each model
(rows) and each group of about 20 questions (columns, sorted by the share of the video the labelled moment covers), how
often predicting the whole video scores a higher IoU than the model's answer (light: never; dark: always). It beats all
eight models on 23\% of the questions. (b) mIoU against the moment's share of the video, in 10-point bins with at least
10 questions (a moment covering the whole video falls in the last bin): each model (grey), the whole-video guess
(dashed) and the number of questions per bin (bars); shaded: the guess averages above every model; hatched:
fewer than 10 questions. On ActivityNet the guess averages above every model for moments covering at least
37\% of the video (1,804 questions). On Charades-STA 21\% of moments are that long but only 0.4\% cover more than
half the video; on QVHighlights, 13\% and 8\%.}
\label{fig:floor-wins}
\end{figure*}

\paragraph{Do the models use the video? (exploratory)} Yes: shuffling their frames in time costs every model we
shuffled. On 1,000 uniformly drawn questions, shuffling Qwen3-VL-235B's frames takes it from 10.3 points above the
whole-video floor to 8.0 below on ActivityNet, and from 27.7 above to 11.5 below on Charades-STA, so its margin over
the guess needs the frames in order. The open models behave the same way on the same questions: on ActivityNet the five
that clear the floor lose 12 to 20 points and all land below it, and on Charades-STA the nine that clear it lose 21 to
36 points and end below the floor or at most 1.9 points above it (\cref{fig:teaser}b,c; \cref{tab:shuffle1000}).
Where moments are long the guess wins anyway: on the ActivityNet questions whose moment covers more than half the
video it averages 77.0 mIoU (by construction, the moment's share), and no model exceeds 50.4 (\cref{fig:floor-wins}).

\section{Finding 3: labels can reorder models (a pre-registered test)}
\label{sec:labels}

If a floor follows the annotations' length, mIoU may also rank models by how well their answer lengths match the
annotators' habits.

If a prediction and an annotation share their centre and lie inside the video, with lengths $l_p$ and $l_g$, the
shorter lies inside the longer, so
\begin{equation}
\mathrm{IoU} = \min(l_p, l_g)/\max(l_p, l_g) .
\label{eq:length}
\end{equation}
Two models that place every moment exactly can differ in mIoU through answer length alone, and a label set with
shorter moments can reverse their order. The length-free \emph{cIoU} moves a window of the annotated length $L$ to the
predicted centre $c$: $\mathrm{cIoU} = \mathrm{IoU}([c-L/2,\, c+L/2]\cap[0,D],\ g)$. It keeps where a model looked and
ignores how long it said the moment lasts (the substitution of \citet{evidence2026}, used here as a ranking score with
a reliability check).

\paragraph{Design.} TimeLens~\citep{zhang2025timelens} re-annotated Charades-STA, ActivityNet Captions and
QVHighlights, mostly with shorter moments, and reported that rankings change; \citet{evidence2026} traced much of the
change on 870 Charades questions to interval length. We tested that explanation on the ten models of \cref{tab:charades},
each run greedily under its usual protocol for both label sets: O, every original query on the videos TimeLens kept
(Charades 3,679; ActivityNet 5,196; QVHighlights 1,541), and C, every TimeLens query on them (3,363; 4,500; 1,541). The plan was locked and timestamped before any ten-model run was scored (pre-registration
v2.1, SHA-256 \texttt{a356aefc\ldots}; \cref{app:prereg}). \textbf{H1}, the label sets reorder models: at least three
pairs flip robustly between O and C (both differences' 95\% video-bootstrap intervals exclude zero), one without a
TimeLens-trained model. \textbf{H2}, predicted length explains the move: a model's mean predicted share of the video
under O is negatively rank-correlated with its standing gap, the change in its mIoU standardised across models from O
to C (one-sided permutation test, bootstrap bound, every leave-one-model-out pool). \textbf{H3}, removing length
restores agreement: Kendall's $\tau_b$ between the O and C rankings rises by at least 0.15 under cIoU, with a positive bootstrap
lower bound and the further conditions of \cref{tab:criteria}.
\textbf{Dose-response}: on QVHighlights, whose convention barely changes, $\tau_b$ under mIoU is at least 0.3 above
ActivityNet, the length-free gain is at most 0.15 in size, and there are fewer than three robust flips. ActivityNet is
confirmatory, Charades replicates a four-model pilot, and QVHighlights is the falsification check. A model is excluded
only if its run fails or fewer than 95\% of its answers parse (two on ActivityNet), and every analysis is repeated
without any model whose TimeLens-label score differs from TimeLens's published one by more than 2 mIoU (every criterion,
value and bound in \cref{tab:criteria}; procedures and power in \cref{app:power}).

\begin{table}[t]
\centering\small
\caption{Pre-registered tests. Flips: model pairs that reorder robustly between label sets (without a TimeLens-trained
model). $\rho$: rank correlation of predicted share with the standing gap. $\tau_b$: agreement of the O and C rankings
under mIoU and cIoU, with the gain's video-bootstrap lower bound (ActivityNet's upper bound: 0.14). Bottom: the pre-registered reproduction check (\cref{app:repro}). ActivityNet is
confirmatory.}
\label{tab:prereg}
\setlength{\tabcolsep}{3pt}
\resizebox{\columnwidth}{!}{\begin{tabular}{@{}lccc@{}}
\toprule
 & Charades & ActivityNet & QVHighlights \\
\midrule
Models & \ChaModels & \AnetModels & \QvhModels \\
Flips (clean) & \ChaFlips\ (\ChaFlipsClean) & \AnetFlips\ (\AnetFlipsClean) & \QvhFlips\ (\QvhFlipsClean) \\
$\rho$ ($p$) & \ChaRho\ (\ChaRhoP) & \AnetRho\ (\AnetRhoP) & \QvhRho\ (\QvhRhoP) \\
$\tau_b$ mIoU $\to$ cIoU & \ChaTauMiou\ $\to$ \ChaTauCiou & \AnetTauMiou\ $\to$ \AnetTauCiou & \QvhTauMiou\ $\to$ \QvhTauCiou \\
Gain, lower bound & \ChaDTau, \ChaDTauLB & \AnetDTau, \AnetDTauLB & \QvhDTau, \QvhDTauLB \\
\midrule
H1 / H2 / H3 & pass / pass / pass & pass / fail / fail & \multicolumn{1}{c}{--} \\
Dose-response & -- & -- & fail (\DoseDiff\ $<$ 0.3; 4 flips) \\
\midrule
\multicolumn{4}{@{}l}{\emph{Without models more than 2 mIoU from TimeLens's published scores}} \\
Models & 9 & 6 & 7 \\
H1 / H2 / H3 & pass / pass / pass & fail / fail / fail & \multicolumn{1}{c}{dose-response fail} \\
\bottomrule
\end{tabular}}
\end{table}

\begin{figure*}[t]
\centering
\includegraphics[width=0.95\textwidth]{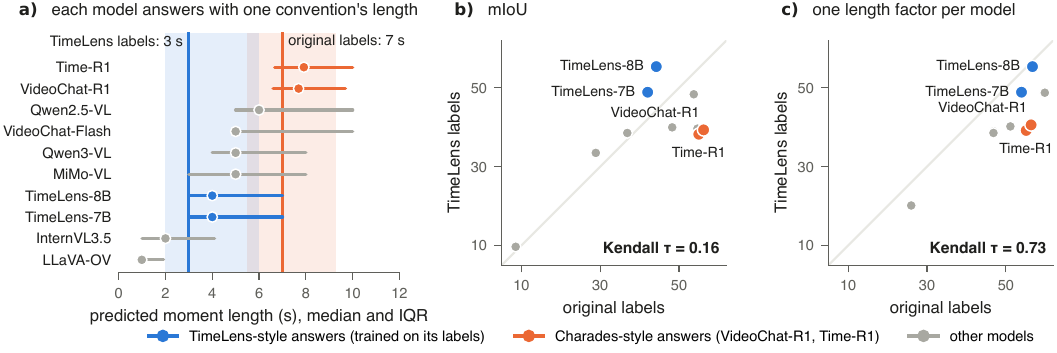}
\caption{\textbf{On Charades-STA, answer length decides the ranking} (ten models, our own runs). (a) Predicted moment
length on the 870 kept questions (median and interquartile range) against the median under the original (orange) and
TimeLens (blue) labels: models that follow one convention answer with its length. (b) mIoU under the two label sets.
(c) After one length factor per model, fitted on held-out videos without test-time ground truth, the label sets
largely agree. Grey: equal scores.}
\label{fig:length}
\end{figure*}

\paragraph{Results.} On Charades, where the re-annotation shortened the windows of the sentences it kept, all three
tests pass with no model excluded (\cref{tab:prereg}): twelve pairs flip
robustly, predicted share predicts the move, and removing length raises agreement from 0.16 to 0.82 (\cref{fig:length}); all three still
pass without VideoChat-R1, the one model the reproduction check flags there, and without the TimeLens-trained models.
Its three clean flips each involve Time-R1 or VideoChat-R1, and it replicates a pilot whose four models are in the
pool, so it is not independent of the hypothesis. On ActivityNet, the confirmatory benchmark, the kept sentences' windows did not shrink and the shorter moments
come from new, finer-grained questions. H1 passes in the primary pool, H2 misses the permutation test and H3 fails; keeping the two models the parse rule excluded leaves H3
failing (\cref{app:power}). Without Time-R1 and VideoChat-R1, whose TimeLens-label scores are 4.4 and 9.5 mIoU above
TimeLens's published ones, two robust flips remain and H1 fails too, as it does with both under one harness
(\cref{sec:protocol}). The comparison with all eight of TimeLens's published scores, which flags these two, was made after scoring
(\cref{app:repro}).
QVHighlights agrees more than ActivityNet, as predicted, but by less than the required 0.3 and has four robust flips,
not fewer than three, so the dose-response check fails on both counts. Two random halves of one label set agree at a
median $\tau_b \ge 0.91$ with no robust flip on every benchmark, so the disagreement between O and C is not sampling
noise (\cref{app:power}).

\paragraph{Reading.} Length explains the reordering where the re-annotation shortened the windows of kept sentences
(Charades), not where the shorter moments come from new questions (ActivityNet). With eight closely related models, resampling them cannot rule out a length
effect of the pre-registered size there (the bound is 0.14 with the models fixed; \cref{app:power}). Four of ActivityNet's five flips involve the TimeLens-trained models, and the one clean
flip is a pair 1.3 mIoU apart, both below the floor (\cref{app:firm}). On Charades every robust flip involves one of
four models whose answers follow one convention (\cref{app:labels-more,app:icmlruns}). With eight to ten closely related
models, this is a statement about them, not about models in general.

\section{What to report}
\label{sec:scores}

\paragraph{One score: floor-normalised mIoU.} A grounding score should sit on a scale where 0 means ``no better than a
guess that ignores the video''. We recommend reporting \emph{floor-normalised mIoU}, $(\mathrm{mIoU} - f)/(100 - f)$, with $f$
the whole-video floor on the same questions: lower than the floors of \cref{sec:floors}, but it needs only the annotation
file (\cref{eq:whole}), so it exists for every label set, re-annotations included. Where a training split exists, a
stricter zero can replace it if stated: on our questions the query-only model scores 33.4 against 27.0 on Charades-STA
and 42.2 against 33.1 on ActivityNet (\cref{app:queryonly}), where no model in our pre-registered pool scores above
it. Like Cohen's kappa~\citep{cohen1960kappa} and forecast skill scores~\citep{murphy1988skill}, it is
chance-corrected, with the floor as chance. It never reorders models within one benchmark and label set and puts scores across them on one scale;
where annotators disagree, a second annotation pass can replace 100 (\cref{app:scores}). In \cref{tab:charades} the pool's best model recovers 0.40 of the room above the floor on
Charades-STA's original labels and 0.13 on ActivityNet's, a gap that the best mIoU (56.2 against 42.1) understates. Event boundaries take the same form with a held-out rater, not
100, as the top, averaged over strict 1--3\% tolerances (\cref{app:gebd}).

\paragraph{A reporting checklist.}
\begin{enumerate}\setlength{\itemsep}{1pt}\setlength{\parskip}{0pt}
\item \textbf{Floor.} Report each benchmark's content-free floor next to its scores.
\item \textbf{Score.} Name the label set and, for grounding, report floor-normalised mIoU and the predicted-to-true
length ratio.
\item \textbf{Boundaries.} Report strict floor-normalised F1 and the code behind each number.
\item \textbf{Labels.} Score a model trained on a benchmark's annotation style under a second label convention too.
\item \textbf{Base models.} Compare a model with its base under the same protocol (\cref{app:swaps}).
\item \textbf{Revisions.} When revising labels, report re-timed and replaced queries separately.
\end{enumerate}

\paragraph{floorcheck.} One command scores a prediction file against a benchmark's annotations:
\begin{center}\footnotesize\texttt{floorcheck score {-}{-}pred p.jsonl {-}{-}gt t.json}\end{center}
It reads TimeLens-harness output, lmms-eval logs or generic rows and reports mIoU and R@0.3/0.5/0.7 with
video-bootstrap intervals, the whole-video floor (train-fitted ones with \texttt{{-}{-}train}), floor-normalised
mIoU, cIoU and the length ratio;
\texttt{floorcheck boundaries} does the same for event boundaries (NumPy only, seconds on a CPU). We release it,
every model's per-query predictions, the floor code and the timestamped pre-registration
at \url{https://github.com/MonishSoundarRaj/mind-the-floor} and \url{https://huggingface.co/datasets/MonishSoundarRaj1/mind-the-floor-predictions}.

\section{Limitations and scope}
\label{sec:limits}

The floors are exact properties of the annotation files; comparisons with published numbers cross evaluation settings
and are indicative. The confirmatory claim concerns ten open 7--8B models (eight on ActivityNet, six after the
reproduction check), nine on Qwen language models, each under one protocol, which sets its answer length
(\cref{app:swaps}); larger, proprietary, video-native and non-Qwen models appear only in exploratory analyses, added
after the Charades results, most on 300-question subsets with longer ActivityNet moments than the full set. Some models
were trained on these benchmarks' training data (\cref{tab:fn-full}), which cannot raise a floor but may favour them. Without a third annotation (Otani et al.'s
re-annotations remain unused) we cannot say which label set is right.

\section{Conclusion}
\label{sec:conclusion}

Blind baselines showed before video LLMs that temporal benchmarks reward annotation shape; few papers now report one.
A predictor that never reads a frame reaches \HeadlineShareRegime\ to \HeadlineShareSota\ of the best same-split result
on the median grounding benchmark, a timer nearly matches the newest unsupervised boundary detector, the protocol can
decide whether a model clears the floor, and labels reorder models through answer length where kept sentences are
re-timed, not where new questions replace them. Report floor-normalised mIoU with its protocol and label set.

\FloatBarrier  %

\section*{Impact Statement}
This paper aims to make evaluation in machine learning more reliable: a score reported next to its content-free floor
shows how much of it requires the input at all. We expect the main effect to be more cautious claims of progress on
temporal video benchmarks and better-designed benchmarks. A possible misuse is to dismiss a model as ``below the
floor'' on a benchmark where the floor reflects long annotated moments rather than a failure to use the video; we
therefore report frame-shuffling controls and low-floor benchmarks alongside the floors. All data are public benchmark
annotations and videos used under their licences; no new human data were collected. Our model runs used roughly 400
GPU-hours on cloud NVIDIA L40S GPUs (one run on an RTX PRO 6000).

\section*{AI Disclosure Statement}
We used generative AI tools, under the author's direction, to assist with writing experimental and analysis code, drafting and editing text, and
running the two-pass coding of our literature audit (\cref{app:audit}). All experimental results come from released
scripts and prediction files reviewed by the author; all citations, positive audit findings, and inter-pass coding
disagreements were verified directly against the source papers. The author takes full responsibility for the content of
the paper.

\newpage
\appendix
\onecolumn

\section{The paper's claims at a glance}
\label{app:claims}

\cref{tab:claims} lists each main-text claim with its kind: \emph{pre-registered} (a test fixed in the pre-registration,
\cref{app:prereg}), \emph{descriptive} (a property of the labels or a direct measurement, no hypothesis), or
\emph{exploratory} (added after the pre-registered results were known), and the questions and floor it rests on.

\begin{table}[h]
\centering\scriptsize
\caption{\textbf{Claims, their kind and the questions behind them.} O and C: original and TimeLens labels; floor:
predicting the whole video on those questions unless stated.}
\label{tab:claims}
\setlength{\tabcolsep}{3pt}
\begin{tabular}{p{0.38\textwidth}p{0.11\textwidth}p{0.30\textwidth}p{0.11\textwidth}}
\toprule
Claim & Kind & Questions (floor) & Where \\
\midrule
A content-free floor reaches 47\% of the best same-split result with neither side trained on the benchmark and 66\%
when both may (median of nine grounding benchmarks; \cref{tab:regime}) & Descriptive; 47\% and 57\% without the
query-only floor & Each benchmark's test split (best of untuned
and train-fitted floors) & \cref{sec:floors} \\
Nine evenly spaced boundaries come within 0.008 F1 of the newest unsupervised GEBD method & Descriptive & Kinetics-GEBD
validation & \cref{sec:gebd} \\
Three of the 47 papers behind our comparison tables that report grounding results report a content-free baseline
(1.3\% to 17.5\%); none of the 11 from 2026, too few to show a trend & Descriptive (audit rules fixed in advance) & 74 papers; full reading and a keyword screen &
\cref{app:audit} \\
A trained query-only model scores 43.2 mIoU on ActivityNet val\_2 and 34.0 on Charades-STA; on our ActivityNet
questions (42.2) only two of 18 paired runs beat it & Descriptive & Full val\_2 and Charades test; ActivityNet O 5,196 (33.1) &
\cref{app:queryonly} \\
The whole-video guess beats all eight open models at once on 23\% of ActivityNet questions (each one on 43 to
64\%) & Exploratory & ActivityNet O, 5,196 (per question) & \cref{app:wins} \\
Three of the eight open models that pass the parse rule are below the ActivityNet floor (the two excluded models too) & Descriptive &
ActivityNet O, 5,196 (33.1) & \cref{sec:protocol} \\
The protocol can decide who clears it: Time-R1 $+9.0$ vs $-1.6$, VideoChat-R1 $+6.6$ vs $+0.3$ & Exploratory &
ActivityNet O, 5,196 (33.1) & \cref{app:icmlruns} \\
Qwen3-VL-235B clears the ActivityNet floor by 10.4 (9.1 to 11.7) & Exploratory & ActivityNet O, 5,196 (33.1) &
\cref{app:icmlruns} \\
Shuffling frames costs the open models that clear the floor 21 to 36 points on Charades-STA & Exploratory & 1,000
uniform per benchmark (Charades 27.3) & \cref{tab:shuffle1000} \\
Shuffled, Qwen3-VL-235B falls below the floor ($-8.0$, $-11.5$) & Exploratory & 1,000 uniform per benchmark
(ActivityNet 32.1, Charades 27.3) & \cref{app:icmlruns} \\
RL gains over the base: 2 to 8 mIoU under one harness, 12 to 17 under the RL protocols, where the base model fails
the parse rule (9 and 14 on its parsed Charades-STA answers) & Exploratory & Charades O,
3,679 (27.0); ActivityNet O sample, 1,001 (35.2) & \cref{app:swaps} \\
Re-annotation reorders models and length accounts for it on Charades-STA (H1--H3 pass, also without the model the
reproduction check flags) & Pre-registered (replication) &
Charades O 3,679 / C 3,363 & \cref{sec:labels} \\
On ActivityNet the length explanation is not supported (H2, H3 fail), and the primary pool's reordering (H1) does not
survive the reproduction check (2 robust flips) &
Pre-registered (confirmatory) & ActivityNet O 5,196 / C 4,500 & \cref{sec:labels} \\
QVHighlights agrees more than ActivityNet, by less than the 0.3 required, and has four robust flips (dose-response
fails) & Pre-registered (falsification) & QVHighlights
O / C, 1,541 & \cref{sec:labels} \\
\bottomrule
\end{tabular}
\end{table}

\section{Related work in detail}
\label{app:related}

\cref{tab:related} summarises what the closest prior work showed and what this paper adds.

\begin{table}[h]
\centering\small
\caption{What closely related work showed, and what this paper adds.}
\label{tab:related}
\begin{tabular}{p{3.2cm}p{6.3cm}p{6.3cm}}
\toprule
Work & Showed & Added here \\
\midrule
\citet{hendricks2017localizing}, \citet{otani2020moment}, \citet{yuan2021closer} & A moment-frequency prior on
DiDeMo; blind baselines (prior-only, one verb, query-only Blind-TAN, whole-video PredictAll) beat many pre-LLM models on
Charades-STA and ActivityNet; on ActivityNet, shuffled segments barely change the best models' predictions; location and length
priors; overlong moments inflate scores; OOD re-splits; a discounted metric. & Whether the field absorbed this in the
video-LLM era: an audit of the papers behind today's comparison tables (\cref{app:audit}); floors for 23 benchmarks,
including those video LLMs report on in 2025-26, fitted on train only or untuned, with low-floor controls; comparison with our
own runs. \\
TimeLens~\citep{zhang2025timelens} & Re-annotated three benchmarks; rankings change under the new labels; a training
set in the new style. & Whether the label set's length convention explains why rankings change, tested
in advance: yes on Charades-STA; on ActivityNet Captions the reordering does not survive the plan's reproduction check,
and the length explanation is not supported;
which models change (mostly those that follow one convention). \\
\citet{evidence2026} & On 870 Charades questions and nine Qwen-family configurations, the label sets barely
agree; substituting the annotated length at the predicted centre raises TimeLens-8B's mIoU from 0.43 to 0.59. & A pre-registered test
across six vision/language combinations (nine of ten on Qwen language models) and three benchmarks (one confirmatory, one falsification), rank agreement before and
after removing length, scores that need no oracle length. \\
GEBD~\citep{shou2021gebd}, DiffGEBD~\citep{hwang2025diffgebd} & The official protocol; a diversity critique of its F1. &
A content-free grid near published methods; Avg~F1 tied by a timer; frame vs seconds evaluation code; a strict
floor-normalised score. \\
\bottomrule
\end{tabular}
\end{table}

\section{The pre-registered test in full}
\label{app:prereg}

The plan (pre-registration v2.1, its addendum and their OpenTimestamps proofs) is in the supplementary material. The result text for every outcome the plan distinguishes was written and committed before the confirmatory and falsification benchmarks were scored; the printed version follows the pass/fail flags computed from the results.

\paragraph{Models.} Ten open video LLMs from six vision/language combinations (five vision encoders, two
language-model families) (Table~\ref{tab:protocols}): Qwen2.5-VL-7B and
three models built on it (Time-R1, VideoChat-R1, TimeLens-7B); MiMo-VL-7B-RL (Qwen2.5-VL's vision encoder with Xiaomi's
MiMo-7B language model); Qwen3-VL-8B and TimeLens-8B; VideoChat-Flash (UMT and Qwen2); InternVL3.5-8B (InternViT and
Qwen3); and LLaVA-OneVision-7B (SigLIP and Qwen2). Nine of the ten use a Qwen language model. Two are trained on
TimeLens-100K, labels made automatically in TimeLens's style on other datasets' videos (TimeLens-7B/8B), and one on
the Charades-STA training split (VideoChat-R1); Time-R1 was post-trained on its own TimeRFT set (YT-Temporal, DiDeMo,
QuerYD, InternVid and HowTo100M videos), not on Charades-STA; VideoChat-Flash's instruction data include ActivityNet
Captions' training annotations in their original convention.
Every test is also reported without the TimeLens-trained models.\footnote{The pre-registration grouped MiMo-VL with
Qwen2.5-VL (five families) and listed Time-R1 as trained on Charades-STA; both are corrected here from the models' own
reports. No pre-registered test depends on either.}

\paragraph{Protocol.} We run every model ourselves, greedily, one L40S GPU per run, on the same videos under both
label sets. The four Qwen and TimeLens models use the TimeLens evaluation harness, and so does MiMo-VL, with
Qwen2.5-VL's input format. Every other model uses its own
grounding prompt and parser where it has one (Time-R1, VideoChat-R1, VideoChat-Flash), and otherwise the harness
prompt with the input format TimeLens used for comparable models (MiMo-VL as Qwen2.5-VL; InternVL3.5 with
TimeLens's GPT-4o protocol of 1 fps frames, each labelled with its time; LLaVA-OneVision with 32 frames and the
LLaVA-Video time instruction). Two inference changes make the run affordable without changing what the models compute:
the KV cache is enabled for Time-R1 and VideoChat-R1, which ship with it disabled, and for the models outside the harness each video is decoded once
rather than once per query.

\paragraph{Label sets.} O is every original-label query on the videos TimeLens kept (Charades 3,679; ActivityNet
5,196; QVHighlights 1,541); C is every TimeLens query on the same videos (3,363; 4,500; 1,541). Across the whole
sets, moments are much shorter under C on Charades (27.6\% of the video under O, 18.9\% under C) and ActivityNet
(33.1\% and 18.3\%), and about the same on QVHighlights (21.5\% and 20.9\% using each query's first window). The route differs (Section~\ref{sec:floors}):
Charades re-timed the 870 sentences it kept to shorter windows and wrote new ones as short; ActivityNet re-timed the 1,317 queries it kept (median IoU between old and new
window 0.50) without shortening them on average (29.4\% to 30.9\% of the video) and shortened the set through 3,183
new queries (13.0\% of the video, against 34.4\% for the original queries it dropped)\footnote{Our pre-registration
addendum states that ActivityNet's kept queries kept their windows; they were re-timed, as described here, and
no test criterion depends on that note.}; and
QVHighlights' kept queries grew longer while the set stayed level, and 524 of its original queries have several
windows, so that its whole-video floor under best-window scoring falls from 23.9 to 20.9; QVHighlights is not a
clean null. We report
these differences as found; the pre-registered roles of the three benchmarks are unchanged.

\paragraph{Validity: reproducing TimeLens's published scores.}\label{app:repro} The plan checks every model with a
published TimeLens-label score against it; a gap over 2.0 mIoU is reported and every analysis is repeated without that
model. TimeLens's Table~1~\citep{zhang2025timelens} reports all eight of its open models on all three benchmarks
(\cref{tab:repro}). Our earlier check of ActivityNet and QVHighlights used only the four models listed in TimeLens's
code repository; it is repeated here against the paper's table. The five models we run under the TimeLens harness
reproduce within 1.9 mIoU on every benchmark. The three we run under their own prompts and parsers do not everywhere:
VideoChat-R1 on all three benchmarks (by up to 28.4 on QVHighlights), Time-R1 on ActivityNet and QVHighlights, and
VideoChat-Flash on QVHighlights. Without the models flagged on each benchmark, Charades still passes H1 to H3 (nine
models; 9 robust flips, 2 without a TimeLens-trained model; $\rho = -0.77$; gain 0.61, lower bound 0.44); ActivityNet
fails all three (six models; 2 robust flips, one fewer than H1 needs; $\rho = -0.20$, $p = 0.36$; gain 0.00); and
QVHighlights has no robust flip ($\tau_b$ 1.00 under mIoU), so the dose-response check fails on its length-free gain
($-0.19$) and on its margin over ActivityNet (0.27). \cref{tab:criteria} lists every pre-registered criterion.

\begin{table}[h]
\centering\small
\caption{\textbf{Our TimeLens-label mIoU against TimeLens's published Table~1} (ours / published). Bold: a gap over
2.0 mIoU, which the plan answers by repeating the analysis without the model on that benchmark. excl.: fails the
parse rule. InternVL3.5 and LLaVA-OneVision have no published TimeLens-label score.}
\label{tab:repro}
\begin{tabular}{@{}llccc@{}}
\toprule
Model & Protocol & Charades-STA & ActivityNet & QVHighlights \\
\midrule
TimeLens-8B & harness & 55.4 / 55.2 & 53.0 / 53.2 & 65.4 / 65.5 \\
TimeLens-7B & harness & 48.9 / 48.8 & 46.4 / 46.2 & 56.1 / 56.0 \\
Qwen3-VL-8B & harness & 48.4 / 48.3 & 47.0 / 46.8 & 59.2 / 59.4 \\
Qwen2.5-VL-7B & harness & 39.6 / 39.3 & 32.5 / 31.4 & 33.5 / 31.6 \\
MiMo-VL-7B-RL & harness & 38.5 / 39.6 & excl. / 35.5 & 40.6 / 41.5 \\
VideoChat-Flash-7B & own & 40.0 / 39.7 & 25.8 / 24.8 & \textbf{30.4 / 32.7} \\
Time-R1-7B & own & 38.2 / 36.6 & \textbf{37.5 / 33.1} & \textbf{54.7 / 49.2} \\
VideoChat-R1-7B & own & \textbf{39.3 / 33.7} & \textbf{34.5 / 25.0} & \textbf{49.9 / 21.5} \\
\bottomrule
\end{tabular}
\end{table}

\begin{table}[h]
\centering\small
\caption{\textbf{Every pre-registered criterion} (plan v2.1 and its addendum), with its value, the video-bootstrap
one-sided 95\% bound, which is the plan's criterion, and in brackets the two-stage bound (models and videos resampled),
which the plan reports but, since its v2.1 revision, does not test (4 December, before any AWS job finished: a simulation
had put the two-stage bound at 0 under a strong simulated effect; amendment log of the locked file). LOO: every
leave-one-model-out pool. Deviations: the reproduction check of ActivityNet and QVHighlights is made against TimeLens's
Table~1 (\cref{tab:repro}) rather than, as first, its code repository; the plan's matched-query secondary (TF-IDF
similarity of at least 0.9) is reported on identical text only, a subset of it; secondary results are reported
uncorrected and none is called significant; two model descriptions were corrected (footnote 1). The pools without the
TimeLens-trained models do not compute the LOO conditions.}
\label{tab:criteria}
\setlength{\tabcolsep}{4pt}
\resizebox{\textwidth}{!}{\begin{tabular}{@{}llccc@{}}
\toprule
Test & Criterion & Charades-STA & ActivityNet & QVHighlights \\
\midrule
H1 & at least 3 robust flips & 12 & 5 & 4 \\
 & at least 1 without a TimeLens-trained model & 3 & 1 & 2 \\
 & \emph{verdict} & pass & pass & pass \\
\midrule
H2 & $\rho < 0$ & $-0.77$ & $-0.60$ & $-0.33$ \\
 & permutation $p < 0.05$ & 0.007 & 0.065 & 0.17 \\
 & bound on $-\rho > 0$ (two-stage, reported) & 0.75 (0.34) & 0.48 (0.04) & 0.30 ($-0.11$) \\
 & $\rho < 0$ in every LOO pool (largest) & yes ($-0.68$) & yes ($-0.46$) & yes ($-0.18$) \\
 & \emph{verdict} & pass & fail & fail \\
\midrule
H3 & gain $\ge 0.15$ & 0.67 & 0.07 & $-0.04$ \\
 & at least 3 fewer discordant pairs & 15 & 1 & $-1$ \\
 & gain's bound $> 0$ (two-stage, reported) & 0.49 (0.16) & 0.00 ($-0.33$) & $-0.09$ ($-0.30$) \\
 & gain $> 0$ in every LOO pool (smallest) & yes (0.56) & no (0.00) & no ($-0.11$) \\
 & $\tau_b$ under cIoU $\ge 0.5$ & 0.82 & 0.57 & 0.73 \\
 & its bound $> 0$ (two-stage, reported) & 0.73 (0.56) & 0.50 (0.17) & 0.64 (0.37) \\
 & cIoU split-half $\ge 0.6$ (O, C) & 0.96, 0.91 & 0.93, 1.00 & 0.87, 1.00 \\
 & \emph{verdict} & pass & fail & fail \\
\midrule
Dose-response & $\tau_b$ 0.3 above ActivityNet & & & 0.28 \\
 & $|$gain$|$ $\le 0.15$ & & & 0.04 \\
 & fewer than 3 robust flips & & & 4 \\
 & \emph{verdict} & & & fail \\
\midrule
\multicolumn{2}{@{}l}{Without the TimeLens-trained models: H1 / H2 / H3} & pass / pass / pass & fail / fail / fail & fail / fail / fail \\
\multicolumn{2}{@{}l}{Without models over 2.0 from TimeLens: H1 / H2 / H3} & pass / pass / pass & fail / fail / fail & fail / fail / fail \\
\multicolumn{2}{@{}l}{\quad models left out} & VideoChat-R1 & Time-R1, VideoChat-R1 & Time-R1, VideoChat-R1, VideoChat-Flash \\
\multicolumn{2}{@{}l}{\quad dose-response} & & & fail (0.27; $-0.19$; 0) \\
\bottomrule
\end{tabular}}
\end{table}
\paragraph{How firm the ActivityNet verdicts are.}\label{app:firm} H1's second condition, a flip without a TimeLens-trained model,
rests on one pair: InternVL3.5 and Qwen2.5-VL, 1.3 mIoU apart under the original labels, both below the whole-video
floor there (33.1), and in the same order under cIoU with either label set. Leaving out either model, the
TimeLens-trained models or the two models the reproduction check flags, H1 fails, and four of the five flips involve TimeLens-7B or TimeLens-8B. The H3 failure is
firm: the gain in $\tau_b$ is at most 0.10 in every leave-one-out pool, and 0.00 without VideoChat-R1 or without the
TimeLens-trained models. H2 misses only the permutation test; $\rho$ is negative in every leave-one-out pool.

\paragraph{One protocol, not identical inputs.} The two ActivityNet label files give each video a slightly different
duration (by up to 1.0\,s). InternVL3.5's adapter takes its frame times from that duration, so only 30\% of its answers
to the 1,317 identical-text questions are the same in the two runs (99 to 100\% for the Qwen-based models), and
VideoChat-Flash is not deterministic between runs (82\% the same here, 94\% on Charades, where the durations agree).
On those questions, scored under the TimeLens labels, InternVL3.5's original-run answers score 0.8 mIoU above its
TimeLens-run answers (0.4 or less for the other models); no verdict changes.
\paragraph{The cleanest test: same question, same prediction, different timing.} 870 Charades questions keep
identical text in both label sets, and on them the models give the same prediction under both (all except
VideoChat-Flash, which is not deterministic, on every question), so only the annotated timing differs. There, the two label sets rank the ten models almost independently ($\tau_b$ = 0.20 under
mIoU) and agree once length is removed (0.87). This replicates Jin et al.'s observation on the same questions with
models from six families (nine of the ten on Qwen language models) instead of one. On ActivityNet's 1,317 identical-text questions the two label sets agree
more to begin with ($\tau_b$ = 0.64) and removing length adds less (0.71 with one run's answers scored under both label
sets; 0.79 with each run's own answers).

\paragraph{Not an artefact of the oracle length.} cIoU gives every model the true length. A window of a fixed quarter
of the video at the predicted centre, which uses no ground-truth information, gives the same agreement ($\tau_b$ =
0.82), and the distance between predicted and true centres gives 0.78. Conversely, scoring only the predicted length,
placed at the true centre, reproduces the disagreement ($\tau_b = -0.29$). On Charades, where models look is
ranked the same by both label sets and how long they say moments last is not. On ActivityNet neither holds: the
fixed-quarter window gives $\tau_b$ = 0.14, centre distance 0.29 and predicted length alone 0.00, so there the label
sets also disagree about where moments are.

\paragraph{Also under recall at fixed thresholds (exploratory).} Most grounding papers report R@0.3, R@0.5 and R@0.7
rather than mIoU. On Charades the disagreement grows with the threshold: Kendall's $\tau_b$ between the O and C rankings is 0.38 under R@0.3, 0.16 under R@0.5 and 0.02 under R@0.7 (video-bootstrap 95\% interval $-$0.07 to 0.16), so at the strictest common threshold the two label sets' rankings show no detectable
agreement. With length removed (cIoU) the same thresholds give 0.82, 0.87 and 0.82. On Charades, a stricter threshold rewards
matching the convention's length more, not less. On ActivityNet agreement instead rises with the threshold (0.36, 0.50
and 0.64; 0.43, 0.64 and 0.71 under cIoU).

\paragraph{Not specific to TimeLens's labels (exploratory).} If length is what matters, changing only the length
convention of the original labels should reproduce the reordering. We keep every original moment's centre, scale its
length by one factor, and re-score the same original-label predictions. At the TimeLens labels' median length (a factor
of 0.42), the model ranking agrees with the TimeLens-label ranking at $\tau_b$ = 0.82 and hardly with the original one
(0.24): TimeLens-8B moves from sixth to first and TimeLens-7B from seventh to third, while Time-R1 and VideoChat-R1 fall
from second and first to seventh and sixth. Agreement with the TimeLens ranking rises as the factor approaches the
TimeLens length (0.16 at 1, 0.60 at 0.685, 0.82 at 0.42) and falls past it (0.73 at 0.3). On Charades, any change of
length convention reorders these models; the TimeLens re-annotation is one instance. On ActivityNet, shrinking the
original moments to the TimeLens median length (a factor of 0.19) also moves the ranking towards the TimeLens one
($\tau_b$ 0.50 to 0.79), but the re-annotation shortened that set through new queries rather than by shrinking kept
ones; at the factor that matches the mean share of the video (0.55), agreement is 0.57.

\paragraph{A usable correction.} If one number per model and label set carries the disagreement, one number should
undo it. Keeping each predicted centre and multiplying its length by a single factor, fitted on half of the videos
and applied to the other half (clipped to the video), raises $\tau_b$ on Charades from 0.16 to 0.73 without any
test-time ground truth (Figure~\ref{fig:length}c); on ActivityNet it leaves $\tau_b$ at 0.50. The fitted factors are themselves informative: the TimeLens models would need windows about 1.8 to 1.9
times longer to maximise mIoU under O and none under C, while VideoChat-R1 and Time-R1, whose answers follow Charades' convention, are already at their
optimum under O and too long under C (Table~\ref{tab:alpha}). Few labels are needed: fitted on 50 random videos and
scored on all others, the factor gives $\tau_b$ = 0.69 (median of 200 draws; 0.56 with 5 videos, 0.64 with 25), and a
second parameter (lengths mapped to $a\,l^{b}$) does not help (0.69).

\paragraph{A correction without paired labels (exploratory).} The factor still needs some videos with labels paired
to answers. A benchmark's length convention is also visible in its unpaired distribution of moment lengths, which a
benchmark can publish or take from its training split. Mapping each model's predicted lengths onto that distribution,
so that its $k$-th shortest answer gets the label set's $k$-th shortest annotated length (tied lengths take the middle
of their block) while every centre stays put, brings the two rankings to $\tau_b$ = 0.91 with the distribution
taken only from other videos, above the oracle-length score (0.82); matching the median length alone gives 0.47. No parameter is fitted per model. Content-free predictors stay at the bottom under this score (the whole video
16.1 under O and 8.1 under C, against 23.8 and 15.1 for the weakest model). We call the result
convention-matched mIoU (\cref{app:scores}): it removes each model's length habit and keeps where it looks.
It was defined on Charades and committed before any ActivityNet or QVHighlights output was scored, and is applied to
them unchanged. On ActivityNet it gives $\tau_b$ = 0.50, no better than mIoU (matching the median length alone: 0.14),
so it remains an exploratory diagnostic.

\paragraph{Also where the video is needed (exploratory).} On the queries no content-free predictor solves (neither the
whole video nor a fixed window fitted on other videos reaches IoU 0.3; 35\% of the original and 80\% of the TimeLens
queries), the two label sets still barely agree ($\tau_b$ = 0.24; on ActivityNet 0.50, as on all queries): with both label sets
restricted to their hard queries, the disagreement is no smaller. Restricting only the original labels, as the
pre-registered blind-proof test below does, moves ActivityNet's ranking toward the TimeLens one ($\tau_b$ 0.79), so
there the original labels' easy queries carry part of the disagreement.

\paragraph{Statistical procedures and power.}\label{app:power} Bootstrap bounds resample videos with replacement
(multinomial weights, 2,000 draws) and take the 5th percentile, a one-sided 95\% bound; two-stage bounds also resample
the models. H2's $p$-value permutes the standing gaps over models (100,000 permutations, one-sided). Split-half
reliability is the median $\tau_b$ between the cIoU rankings on two random halves of the videos over 200 splits: 0.96 and
0.91 on Charades (O and C), 0.93 and 1.00 on ActivityNet, 0.87 and 1.00 on QVHighlights. H2's video-bootstrap lower
bound on $-\rho$ is 0.75 on Charades, 0.48 on ActivityNet and 0.30 on QVHighlights (two-stage: 0.34, 0.04 and $-0.11$).
H3's two-stage bounds, reported as the plan requires: on the gain, 0.16 on Charades (0.00 without the TimeLens-trained
models), $-0.33$ on ActivityNet and $-0.30$ on QVHighlights; on $\tau_b$ under cIoU, 0.56, 0.17 and 0.37. On ActivityNet
the gain's one-sided 95\% video-bootstrap upper bound is 0.14 (0.15 is reached in 2.3\% of draws) and that of $\tau_b$
under cIoU 0.64 (critical values and power are released with the code).
With eight models, the exact one-sided 5\% critical value of Spearman's $\rho$ is $-0.643$ ($P = 0.048$ over all 40,320 orderings; $-0.619$ has
$P = 0.058$; with ten, $-0.564$), and one
pair that changes order moves $\tau_b$ by 0.071. Simulating model scores from a bivariate normal with latent correlation
$r$, H2 detects $r=-0.6$ with probability 0.42 and $r=-0.77$ (Charades' value) with 0.68 at eight models, and 0.53 and
0.81 at ten. The dose-response comparison uses each benchmark's own pool (ten models on QVHighlights, eight on
ActivityNet); on the same eight models QVHighlights' $\tau_b$ under mIoU is 0.64, 0.14 above ActivityNet.

\paragraph{Placebo and sensitivity (exploratory).} To calibrate how much two label sets can disagree by chance, we split
the videos at random into halves and compared the mIoU rankings of the two halves under the same label set (200 splits;
robust flips over 40 splits with 300 bootstrap draws). The halves agree closely: median $\tau_b$ 0.96 (O) and 0.91 (C) on
Charades, 1.00 and 1.00 on ActivityNet, 0.96 and 1.00 on QVHighlights, with no robust flip in any split (mIoU rankings; cIoU's
split-half reliability in \cref{app:power} happens to give the same two values on Charades). The O--C
disagreement ($\tau_b$ 0.16, 0.50 and 0.78; 12, 5 and 4 robust flips) is far outside this range, so H1 does not reflect
sampling noise. Keeping the two models the parse rule excluded on ActivityNet, with unparsed answers scored 0, gives
$\tau_b$ 0.60 under mIoU and 0.64 under cIoU, so H3 still fails. Adding the two models released in 2026 gives, on
ActivityNet, $\tau_b$ 0.64 under both scores (H3 still fails) and $\rho = -0.60$ with $p = 0.035$ over ten models (the
length-free gain is then 0; on Charades $\tau_b$ goes from 0.33 to 0.82). The other two post hoc pools give, on
ActivityNet, $\rho = -0.28$ ($p = 0.21$) with the excluded models kept and $\rho = -0.53$ ($p = 0.075$) with MiMo-VL
under its own code (\cref{app:icmlruns}); together, the post hoc pools do not settle whether H2's miss is one of power.

\paragraph{Pre-registered secondary analyses.} The plan lists secondary analyses to be reported whatever they show; the
two below were run after the primary analyses, with the same pools and parse rule.
The blind-proof test, unchanged from the plan: restricting O to the questions that no content-free predictor solves
($S$) moves its ranking toward C's by $\Delta\tau_b$ = 0.13 on Charades-STA (one-sided 95\% bound 0.00), 0.29 on
ActivityNet (0.21) and 0.04 on QVHighlights (0.00); without the TimeLens-trained models, 0.29 (0.07), 0.13 (0.13) and
0.07 (0.00). On Charades-STA the same number of shortest moments moves it as far ($\tau_b$ 0.33 against 0.29), so there
the subset acts through moment length; on ActivityNet $S$ ($\tau_b$ 0.79) beats the shortest moments (0.71), a
length-and-position-matched set (0.64) and the random-subset null, and $\Delta\tau_b$ is positive in every leave-one-out
pool: there, the questions a guess can solve carry much of the O--C disagreement (a secondary result, reported
uncorrected; the plan asks for Holm's correction only for secondary results called significant, and we call none so). Yuan et al.'s bias-aware dR@1,IoU@0.5
on O agrees with C at $\tau_b$ 0.24, 0.57 and 0.73 (mIoU on O: 0.16, 0.50 and 0.78), less than cIoU does on Charades-STA.

\section{Label conventions: further results}
\label{app:labels-more}

This appendix gives every model's scores under both label sets (\cref{tab:runs-full}) and the answer-length analysis
on Charades-STA (\cref{fig:length} in \cref{sec:labels}).

\begin{table}[h]
\centering\small
\caption{Our own runs under the original (O) and TimeLens (C) labels: mIoU and the length-free cIoU per model.
$^\dagger$trained on TimeLens-style labels; $^\ddagger$trained on Charades-STA (Time-R1 is not, but answers in its
convention). Floor row: predicting the whole video (mIoU) and the best constant centre chosen on the test set (cIoU, an
upper bound). Per-model QVHighlights scores are in \cref{tab:pool}; a one-column version is \cref{tab:charades}.}
\label{tab:runs-full}
\setlength{\tabcolsep}{5pt}
\begin{tabular}{@{}lcccc@{\hspace{14pt}}cccc@{}}
\toprule
 & \multicolumn{4}{c}{Charades-STA (replication)} & \multicolumn{4}{c}{ActivityNet Captions (confirmatory)} \\
\cmidrule(r{10pt}){2-5}\cmidrule{6-9}
Model & O mIoU & C mIoU & O cIoU & C cIoU & O mIoU & C mIoU & O cIoU & C cIoU \\
\midrule
VideoChat-R1-7B$^\ddagger$ & 56.2 & 39.3 & 57.3 & 43.9 & 39.7 & 34.5 & 48.8 & 37.9 \\
Time-R1-7B & 55.0 & 38.2 & 55.7 & 40.1 & 42.1 & 37.5 & 51.7 & 40.7 \\
Qwen2.5-VL-7B & 54.7 & 39.6 & 58.2 & 42.5 & 26.2 & 32.5 & 49.1 & 41.8 \\
Qwen3-VL-8B & 53.7 & 48.4 & 63.0 & 50.1 & 41.3 & 47.0 & 53.4 & 49.4 \\
VideoChat-Flash-7B & 48.3 & 40.0 & 56.0 & 42.3 & 24.9 & 25.8 & 44.0 & 33.8 \\
TimeLens-8B$^\dagger$ & 44.2 & 55.4 & 62.0 & 56.1 & 38.9 & 53.0 & 51.5 & 55.6 \\
TimeLens-7B$^\dagger$ & 42.0 & 48.9 & 60.4 & 51.8 & 37.3 & 46.4 & 49.7 & 50.7 \\
MiMo-VL-7B-RL & 36.9 & 38.5 & 47.4 & 40.4 & \multicolumn{4}{c}{excluded: 92.9\% of answers parsed} \\
InternVL3.5-8B & 28.9 & 33.5 & 59.1 & 44.9 & 27.5 & 30.2 & 46.6 & 39.9 \\
LLaVA-OneVision-7B & 8.6 & 9.7 & 26.0 & 20.0 & \multicolumn{4}{c}{excluded: 90.4\% of answers parsed} \\
\midrule
Content-free floor & 27.0 & 18.9 & 29.1 & 17.4 & 33.1 & 18.3 & -- & -- \\
\bottomrule
\end{tabular}
\end{table}

\FloatBarrier

\section{Content-free floors: further analyses}
\label{app:floors}

\begin{figure}[t]
\centering
\includegraphics[width=\textwidth]{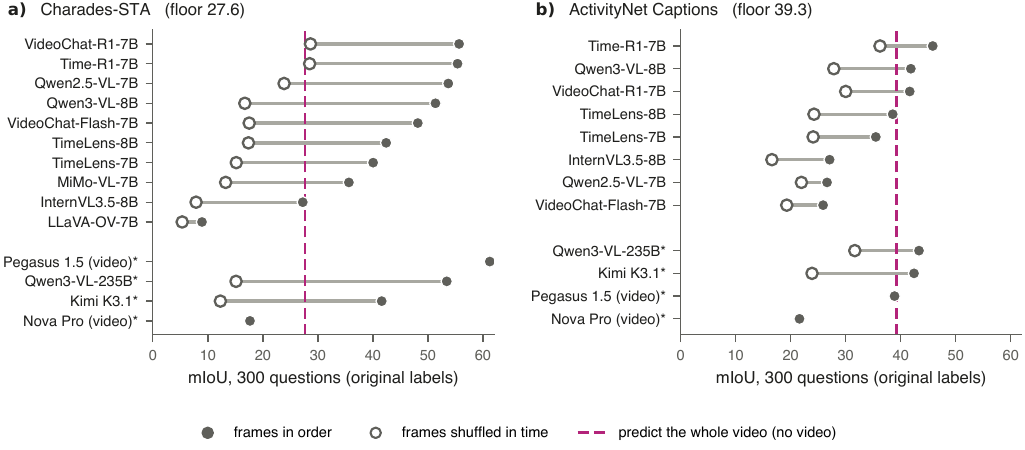}
\caption{\textbf{The models use the video; on these 300 ActivityNet questions, whose moments are long, they are close to the no-video guess (exploratory).} Every model on the same
300 original-label questions per benchmark, with the frames in order (filled) and shuffled in time (open); dashed: the
whole-video floor on those questions. Open models in the pool that passes the pre-registered parse rule on each
benchmark; *: frontier models through Amazon Bedrock, 32 frames as images, or the video file itself for the
video-native models, which were run with the frames in order only.}
\label{fig:shuffle}
\end{figure}

\paragraph{Published comparisons in detail.} Against the best score in each benchmark's own comparison table, which mixes training
regimes, the median of the nine main grounding benchmarks is 82\% (43\% to 114\%; \cref{fig:floor-share} gives the
regime-matched comparison), against 2\% to 24\% on the low-floor controls, and 60\% on the median of all 15 with a
published comparison. Within a single comparison table, the
whole-video floor on ActivityNet Captions is above 11 of the 12 video LLMs in Number~it's Table~1~\citep{wu2024numberit},
both those tuned for temporal grounding and general ones, with and without its prompting method: among them HawkEye
(32.7), VTimeLLM (30.4), Momentor (29.3), GPT-4o (23.7) and TimeChat (21.8). Only a model fine-tuned on ActivityNet
scores clearly higher (38.8); VTimeLLM, also trained on ActivityNet Captions data, is below the guess. Number~it does not state its split: on val\_2 the whole
video scores 34.6, on val\_1 32.3, just below HawkEye, where text kNN (34.4) is above it. Text kNN (36.4) is within 0.2 of the GRPO-trained
VideoChat-R1~\citep{li2025videochatr1} (36.6, reported in another paper). On Charades-STA the train-tuned fixed window
(30.5) is level with VTimeLLM (31.2) and TimeChat (30.6). The same Qwen2.5-VL-7B checkpoint appears at 29.0 in one
paper's table, 43.6 in its own report, and 54.7 in our run under TimeLens's protocol: on this benchmark the protocol
alone moves a model by more than the gaps between methods.
Swapping protocols (exploratory, Appendix~\ref{sec:swaps}) shows how much of a reported gain the protocol can carry.
With both models under the TimeLens harness, Time-R1 and VideoChat-R1 gain 2.2 and 3.6 mIoU over their base on
Charades-STA (against 12.1 and 17.0 under each RL model's own protocol) and 5.6 and 7.9 on 1,001 ActivityNet questions
(against 12.6 and 15.1). On ActivityNet the RL protocols nearly double the predicted span, from 14 to 18\% of the
video to 24 to 30\% (the labels average 35\%). This takes Time-R1 from 3.6 points below predicting the whole video
to 9.2 above it, and VideoChat-R1 from level with it ($-1.3$) to 4.4 above.
On NExT-GQA the fixed window is at or above 8 of the 9 models in Grounded-VideoLLM's NExT-GQA table on mIoU (SeViLA is 0.4 higher), though
not on mIoP.
On ReXTime the whole video (37.3, validation) is at the level of GPT-4o (36.3, 300-question mini-test; a different
split) and at or above all 14 models the paper reports, fine-tuned ones included. On E.T.~Bench TVG the best floor (about 30.7 F1) is above 17 of its 21 models, GPT-4V,
TimeChat and LITA among them, and below E.T.~Chat, GPT-4o and the two Gemini models. These comparisons cross evaluation settings and frame budgets, which is
why we also run open models ourselves, each under one fixed protocol for both label sets (Section~\ref{sec:labels}).
\paragraph{In our own runs.} On the original Charades-STA labels, in our own runs on the same 3,679 queries
(Section~\ref{sec:labels}), LLaVA-OneVision-7B scores 8.6 mIoU, far below predicting the whole video (27.0 on these
queries), and InternVL3.5-8B scores 28.9, between the whole video and the train-fitted window on these queries (30.6; 30.5 on the
full test set). The strongest open models clear the whole-video floor by 27 to 29 points and the train-fitted one by 23 to 26.
On ActivityNet Captions' original labels (5,196 queries), predicting the whole video scores 33.1 mIoU, and three of
the eight models in our pre-registered pool score below it (VideoChat-Flash 24.9, Qwen2.5-VL-7B 26.2, InternVL3.5-8B
27.5); the best, Time-R1, clears it by 9 points (42.1). Under the TimeLens labels, where the floor is 18.3, every model
is above it. On QVHighlights, where moments are shorter (floor 23.9 and 20.9), only LLaVA-OneVision scores below the
whole video under either label set.
Two models released in 2026, run after the pool was frozen (exploratory; Appendix~\ref{sec:new2026}), leave this
unchanged: Qwen3.5-9B is the strongest model we ran on the original Charades-STA and ActivityNet labels (61.5 and 44.5),
and is 11.3 points above the ActivityNet floor (from unrounded scores), and Gemma-4-12B is below it (29.5) because its answers are short
(median 8\% of the video, against 27\% for the labels), although its length-free cIoU (45.0) is within the range of
the pre-registered models.
\label{app:shuffle}\paragraph{Do the models use the video? (exploratory)} The floor could be high because the models ignore the frames.
On 300 original-label questions per benchmark (one per video) we ran every model again with its frames shuffled in time
(the same frames, count and timestamps), and two frontier models, Qwen3-VL-235B~\citep{bai2025qwen3vl} and Kimi K3.1~\citep{moonshot2026kimik31,kimi2026k3}, on 32 frames given as
images through Amazon Bedrock (Figure~\ref{fig:shuffle}). Shuffling lowers every model's score (LLaVA-OneVision's, already near zero, only slightly), so the models that clear
the floor use the video.
On Charades-STA it costs the open models 19 to 35 points (LLaVA-OneVision, already near zero, excepted) and leaves them
29 to 51\% of their score. On ActivityNet Captions they keep 61 to 82\%, and with the frames in order the best open
model is 6.6 points above predicting the whole video on these questions (45.8 against 39.3) and the frontier models
4.1 and 3.2, with 95\% intervals of 0.1 to 7.9 and $-1.5$ to 7.4. These questions' ActivityNet moments are longer than the full set's
(floor 39.3 against 33.1), which narrows every margin; reweighted to the full set's moment lengths the two frontier
models are 9.1 and 9.0 points above the floor, and Qwen3-VL-235B on the full set 10.4 (\cref{app:icmlruns}). Of two models that read the video file itself, TwelveLabs Pegasus 1.5~\citep{twelvelabs2026pegasus15}
scores 61.2 on Charades-STA, the best of every model scored on these 300 questions, and 38.9 on these ActivityNet questions, against a floor of 39.3, or 6.8 above the floor after reweighting
(3.2 to 10.3), and Amazon Nova Pro~\citep{amazon2025nova} is below the floor on both (17.6 and 21.6; 14 to 16\% of its
answers are a single time point or start after the video ends and score zero, and on the rest it scores 21.0 and
25.2, still below). Blacked-out frames are a weaker control, because several models
then refuse to answer (\cref{app:protocols}). On ActivityNet the floor is high because a long span is nearly as good an answer
under its original labels as watching, not because the models do not look.

\label{app:wins}\paragraph{Where the guess wins, question by question (exploratory).} Predicting the whole video scores, on each
question, the share of the video its moment covers. On ActivityNet Captions' original labels that guess beats each
model's own answer on 43 to 64\% of the questions, and all eight models at once on 23\% (all ten: Charades-STA 5\%,
QVHighlights 2\%). The wins sit where moments are long (Figure~\ref{fig:floor-wins}): from moments covering 37\% of the video
upwards (1,804 ActivityNet questions) the guess averages above every model, and on the fifth whose moment covers
more than half the video it averages 77.0 mIoU while no model exceeds 50.4.
Charades-STA has almost no such moments (0.4\%); QVHighlights has some (8\%), and on them too the guess averages above
every model (83.6 against at most 72.6), but too few to lift its floor.

\begin{figure}[t]
\centering
\includegraphics[width=\textwidth]{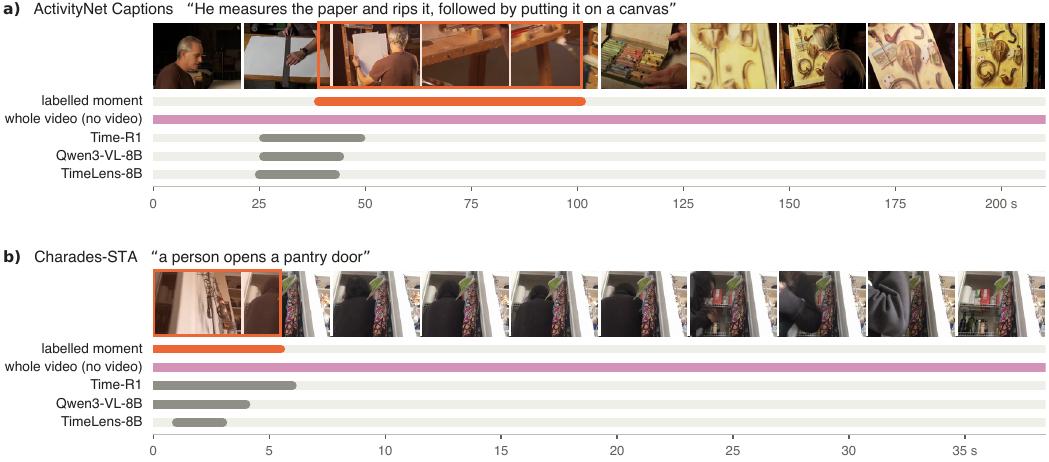}
\caption{\textbf{Two questions, chosen by rule (exploratory).} Frames across each video on the same time axis as the
answers; the orange box marks the labelled moment. (a) ActivityNet Captions, original labels: the median question among the 84 of 300 on which predicting the
whole video beats all eight models (IoU 0.30, against 0.00 to 0.13): the models answer with short spans near the start
of a long moment. (b) Charades-STA: the median question among the 16 on which every model beats the guess (0.14,
against 0.22 to 0.92). Frames from the Charades and
ActivityNet videos.}
\label{fig:gallery}
\end{figure}

\cref{fig:gallery} shows two questions chosen by rule: one where the guess beats every model and one where every
model beats the guess.

\begin{figure}[t]
\centering
\includegraphics[width=0.62\textwidth]{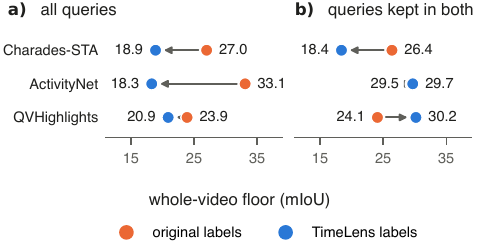}
\caption{Whole-video floor on the same videos under the original (orange) and the TimeLens (blue) labels. (a) All queries, each
scored against its best window as models are. (b) Queries kept in both label sets (matched one-to-one, TF-IDF
similarity $\geq 0.3$). Charades re-timed its sentences to shorter windows; ActivityNet re-timed its kept
windows without shortening them on average, so its drop comes from replaced queries; QVHighlights' kept windows grew.}
\label{fig:relabel}
\end{figure}

\paragraph{Controls.} Floors are low where moments are short relative to the video: QVHighlights HIT@1 (a fixed clip
scores 11.1 against 42.2 for Qwen2-VL-7B), and Ego4D-NLQ in E.T.~Bench's EPM task (whole video 1.1 F1).
So are two recent long-video benchmarks: on VUE-TR-V2 the whole video scores 10.5 IoU AUC against 49.6 for the best
system, and on MomentSeeker, whose moments cover 4\% of the video on average, it scores 2.6 R1@0.3 (recall at rank 1, IoU 0.3) against 29.6, though a
window fixed in hindsight on the test set (5.5) is within half a point of three of its twelve video LLMs. A floor is a
property of the annotations, not of the task.
\label{app:relabel}\paragraph{Re-annotation lowers the floor.} TimeLens~\citep{zhang2025timelens} re-annotated Charades-STA, ActivityNet
and QVHighlights. On the same videos, the whole-video floor falls from 27.0 to 18.9 on Charades, from 33.1 to 18.3 on
ActivityNet, and from 23.9 to 20.9 on QVHighlights (scoring each query against its best window, as for models; 21.5 to 20.9
with first windows only). This mostly says the cleaned moments are shorter: whole-video
IoU is the moment's share. The route differs by benchmark. On queries that appear in both label sets, Charades
re-timed the same sentences to shorter windows (whole-video floor 26.4 to 18.4 on these queries, matched one-to-one by
TF-IDF similarity of at least 0.3, Figure~\ref{fig:relabel}; on the 870 queries with identical text, 27.0\% to 18.5\% of the
video); on ActivityNet the kept queries' windows did not shrink (29.5 to 29.7; 29.4\% to 30.9\% on the 1,317 identical-text
queries), so the drop comes from replaced, finer-grained queries; and on QVHighlights the kept queries' windows
grew (24.1 to 30.2) while the set as a whole stayed level. Section~\ref{sec:labels}
asks what this shift in moment length does to model rankings.

\section{Do grounding papers report a floor? A literature audit}
\label{app:audit}

\paragraph{Rules.} The question, the population, the codes and the procedure were fixed and committed to the
repository before any paper was read for this audit (the protocol is in the supplementary material). The population
is every paper behind the comparison tables this paper uses: the source table and every model row for the nine main
grounding benchmarks (\cref{tab:vtg-floors-full}; V-STaR's rows from its own table), every paper in \cref{tab:sota}, eight temporal-localisation papers posted to arXiv between August and
December 2026 that we found by search, and the paper of every open model we ran. Commercial models without a paper, models without a
report (Qwen3.5) and the bias studies themselves \citep{hendricks2017localizing,otani2020moment,yuan2021closer,evidence2026}
are excluded. That gives \AuditPapers\ papers, each read in its latest arXiv version as of 13 December 2026. A paper is
eligible if it reports a temporal-grounding, moment-retrieval, grounded-question-answering or dense-caption localisation
result of its own. A \emph{content-free baseline} (C1) is any number on such a metric from a predictor that cannot
depend on the frames: the whole video or a constant interval, random intervals, a prior or window fitted on the
annotations, a query-only model, or a model given blank frames. We also coded video-dependence controls on grounding
(C2: frames shuffled, removed, masked or replaced) and citations of the grounding-bias studies (C3: \citet{otani2020moment},
\citet{yuan2021closer} or its journal version \citep{lan2022debiased}; more broadly, any work on grounding bias or
debiasing).

\paragraph{Coding.} Both passes were made with an LLM assistant (Claude; see the AI disclosure statement), working
from the protocol. In the first, reader instances read each paper in full and quoted every code; in the second, a fixed
keyword screen ran over every paper's text and each hit was read in context, and this screen was finished before the
first pass's codes were seen. On C1 the first pass coded three positives and the second two (and one borderline); they
agree on two, and on C1 for \AuditAgreeCOne\ of the \AuditEligible\ eligible papers in all (Cohen's $\kappa$ =
\AuditKappaCOne\ over yes, no and borderline, low because a yes is rare), and on C2 for \AuditAgreeCTwo. Every code is released with its quote, so
each can be checked by hand. We resolved the disagreements by reading the paper. UniTime's downstream question-answering baseline
feeds frames sampled from the whole video and reports IoP for that interval, so it counts as a whole-video floor,
marked implicit since the paper does not present it as a grounding baseline; it also moves the event to random
positions (C2). REZE's ``shuffled'' null permutes scores computed from the frames, so it counts as a control (C2),
not a floor. The keyword screen missed three citations split across lines, which the readers found. Every code, quote
and resolution is released with the code.

\paragraph{Result.} Of the \AuditPapers\ papers, \AuditEligible\ report grounding results; the other \AuditNotEligible\
are general vision-language models that a benchmark paper, or we, evaluated on grounding (two, VideoChat2 and Video-CCAM, report MVBench's
multiple-choice action localisation, which we do not count as grounding; VideoChat2 runs blank videos on it). Only
\AuditCOneWord\ of the \AuditEligible\ report a content-free baseline: HawkEye~\citep{wang2024hawkeye}, a random span of
the average training length (Charades-STA 20.1 and ActivityNet Captions 23.0 mIoU, below the floors of
\cref{tab:vtg-floors}); NExT-GQA~\citep{xiao2024nextgqa}, the benchmark's own random row, which returns the whole video
(21.1 mIoU); and UniTime~\citep{li2025unitime}, implicitly, as above. None of the \AuditEligibleLatest\ eligible papers
from 2026 and none of the \AuditEligibleOurs\ papers of the models we ran reports one. Of the \AuditCThreeStrict\ papers
that cite \citet{otani2020moment} or \citet{yuan2021closer}, \AuditCiteNoFloorWord\ report no floor, and the eighth
only implicitly. A video-dependence control on grounding appears in \AuditCTwoWord\ (UniTime and
REZE~\citep{li2027reze}).
Some state the problem in words without a number: VTimeLLM notes that a prediction spanning nearly the whole video
scores the moment's share of it on ActivityNet, ReXTime that models can learn language-only shortcuts, and TimeLens that
queries such as ``ending credits'' leak their position. As proportions, 3 of 47 is 6\% (exact 95\% interval 1\% to 18\%) and 0 of 11 for 2026 has an
upper bound of 28.5\%, too few to show a trend. The population was fixed by tables built earlier for \cref{sec:floors},
before this protocol; it is the papers behind our tables, not a random sample of the field, and an absent baseline need
not mean the authors did not check one.

\begin{table}[h]
\centering\scriptsize
\caption{\textbf{The audit, eligible papers} (\cref{app:audit}). Group: A, the comparison tables of
\cref{tab:vtg-floors}; B, \cref{tab:sota}; C, recent arXiv papers (August to December 2026); D, models we ran. C1: content-free baseline
($^\ast$implicit); C2: video-dependence control on grounding; C3: cites \citet{otani2020moment} or
\citet{yuan2021closer} (\checkmark), or only other grounding-bias work (($\checkmark$)). Ordered by arXiv year, then name.}
\label{tab:audit}
\begin{tabular}{@{}llllll@{}}
\toprule
Paper & arXiv & Group & C1 & C2 & C3 \\
\midrule
CG-DETR & 2311.08835 & A & -- & -- & ($\checkmark$) \\
LLoVi & 2312.17235 & A & -- & -- & -- \\
NExT-GQA (Temp[CLIP] NG+, FrozenBiLM NG+) & 2309.01327 & A & \checkmark & -- & -- \\
SeViLA & 2305.06988 & A & -- & -- & ($\checkmark$) \\
TimeChat & 2312.02051 & AD & -- & -- & -- \\
UniVTG & 2307.16715 & A & -- & -- & ($\checkmark$) \\
VTimeLLM & 2311.18445 & A & -- & -- & \checkmark \\
DIBS & 2404.02755 & B & -- & -- & -- \\
E.T. Bench (E.T. Chat) & 2409.18111 & A & -- & -- & -- \\
Grounded-VideoLLM & 2410.03290 & AD & -- & -- & -- \\
HawkEye & 2403.10228 & A & \checkmark & -- & ($\checkmark$) \\
LangRepo & 2403.14622 & A & -- & -- & -- \\
LITA & 2403.19046 & A & -- & -- & -- \\
Momentor & 2402.11435 & A & -- & -- & -- \\
Number it (NumPro) & 2411.10332 & A & -- & -- & ($\checkmark$) \\
ReXTime & 2406.19392 & A & -- & -- & -- \\
TimeSuite & 2410.19702 & A & -- & -- & -- \\
TRACE & 2410.05643 & AD & -- & -- & -- \\
VideoStreaming & 2405.16009 & A & -- & -- & -- \\
VTG-LLM & 2405.13382 & A & -- & -- & -- \\
MiMo-VL & 2506.03569 & D & -- & -- & -- \\
Qwen2.5-VL & 2502.13923 & AD & -- & -- & -- \\
Qwen3-VL & 2511.21631 & D & -- & -- & -- \\
TAR & 2508.07683 & B & -- & -- & -- \\
TempSamp-R1 & 2509.18056 & B & -- & -- & ($\checkmark$) \\
Time-R1 & 2503.13377 & ABD & -- & -- & \checkmark \\
TimeExpert & 2508.01699 & B & -- & -- & -- \\
TimeLens & 2512.14698 & D & -- & -- & \checkmark \\
UniTime & 2506.18883 & B & \checkmark$^\ast$ & \checkmark & \checkmark \\
V-STaR & 2503.11495 & A & -- & -- & -- \\
VideoChat-Flash & 2501.00574 & AD & -- & -- & -- \\
VideoChat-R1 & 2504.06958 & D & -- & -- & -- \\
VideoLLaMA 3 & 2501.13106 & A & -- & -- & -- \\
Vidi & 2504.15681 & AB & -- & -- & -- \\
Vidi2.5 & 2511.19529 & A & -- & -- & -- \\
Zoom-Zero & 2512.14273 & B & -- & -- & -- \\
DSE-VTG & 2609.08850 & C & -- & -- & \checkmark \\
EvoGround & 2605.13803 & B & -- & -- & \checkmark \\
GroundFormer & 2608.15708 & C & -- & -- & -- \\
LOVER & 2609.15224 & BC & -- & -- & -- \\
MeSD & 2610.06342 & B & -- & -- & -- \\
Open-o3-Video-v2 & 2610.17656 & C & -- & -- & -- \\
REZE & 2608.04480 & C & -- & \checkmark & \checkmark \\
SBS & 2609.04183 & C & -- & -- & -- \\
SPAN & 2612.12777 & C & -- & -- & \checkmark \\
SumGround & 2609.34598 & C & -- & -- & -- \\
TaRO & 2606.09248 & B & -- & -- & -- \\
\bottomrule
\end{tabular}
\end{table}

\section{A trained query-only floor}
\label{app:queryonly}

A trained query-only floor is the modern counterpart of Blind-TAN~\citep{otani2020moment}. It meets the
definition of \cref{sec:floors}, so it is one of the reported floors. The query alone (TF-IDF over
word unigrams and bigrams, reduced to 256 dimensions) feeds a two-layer MLP that scores every relative window on a
$32\times32$ start--end grid, trained with 2D-TAN's scaled-IoU targets on the benchmark's training split; a random
tenth of the training queries (not split by video) is held out for early stopping, and the highest-scoring window,
scaled by the video's duration, is the prediction (three seeds). The vectoriser, the
reduction and early stopping use the training split only, and the settings were fixed once, without tuning. No frame is
read, so it is a content-free predictor in the sense of \cref{sec:floors}. It reads the query: trained with the
training labels permuted across queries, the same model falls to a single-window prior (shuffled column of
\cref{tab:queryonly}).

It is the strongest floor we have (\cref{tab:queryonly}). On ActivityNet Captions val\_2 it scores 43.2 mIoU (42.7 to
43.5 over seeds), against 36.4 for text kNN: above every model in the standard comparison table (best 38.8; that table
does not name its split) and 82\% of the best same-split result we found (52.4, trained on ActivityNet;
\cref{tab:sota}). On Charades-STA it scores 34.0, 53\% of the best found (63.6). On the questions of our own runs it
scores 42.2 on ActivityNet Captions (41.8 to 42.4). All 18 runs of \cref{tab:fn-full} that pass the parse rule
there can be paired with it question by question: with paired 95\% video-bootstrap
intervals, two score above it (Qwen3.5-9B, $+2.3$ [0.7, 3.9]; Grounded-VideoLLM with its own code, $+1.8$ [0.6, 2.9]),
three are level (Qwen3-VL-235B, $+1.4$ [$-0.1$, 2.8]; Time-R1 under its own protocol, $0.0$ [$-1.5$, 1.3]; Qwen3-VL-8B,
$-0.9$ [$-2.4$, 0.7]) and 13 are below it. On Charades-STA it scores 33.4, below 15 of the 19 runs. So on ActivityNet
Captions the question read without the video recovers nearly as much as the best open models we ran recover with it.
The model uses the benchmark's training annotations, as the fine-tuned results do; most of the video LLMs we ran were
not trained on them. It sets the reported floor on Charades-STA, ActivityNet Captions, NExT-GQA, TVGBench (R@0.5) and E.T.~Bench's Charades
part; on ReXTime the whole video stays higher.

\begin{table}[h]
\centering\small
\caption{\textbf{A trained query-only floor} (\cref{app:queryonly}; a reported floor): mIoU, and R@0.5 / R@0.7 for the
query-only model (mean of three seeds, range in brackets); shuffled queries: the same model trained with the labels
permuted across queries (mean of three seeds). Original labels.}
\label{tab:queryonly}
\resizebox{\textwidth}{!}{\begin{tabular}{@{}lrrrrrr@{}}
\toprule
Benchmark (questions) & Whole video & Text kNN & Fixed window & Query-only MLP & R@0.5 / 0.7 & Shuffled queries \\
\midrule
Charades-STA (test, 3,720) & 27.1 & 28.4 & 30.5 & 34.0 [33.6, 34.3] & 35.7 / 19.3 & 28.9 \\
ActivityNet Captions (val\_2, all) & 34.6 & 36.4 & 34.6 & 43.2 [42.7, 43.5] & 43.4 / 26.3 & 33.1 \\
ActivityNet Captions (val\_1, all) & 32.3 & 34.4 & 32.3 & 39.8 [39.7, 39.9] & 38.9 / 23.9 & -- \\
Charades-STA (our runs, 3,679) & 27.0 & 28.1 & 30.6 & 33.4 [33.0, 33.7] & 35.0 / 18.4 & 29.0 \\
ActivityNet Captions (our runs, 5,196) & 33.1 & 35.6 & 33.1 & 42.2 [41.8, 42.4] & 42.0 / 25.2 & 31.8 \\
\bottomrule
\end{tabular}}
\end{table}

\begin{table}[h]
\centering\small
\caption{\textbf{All four content-free predictors on every main grounding benchmark with a training split} (NExT-GQA:
fitted on validation), each under the benchmark's official metric; bold: the reported floor. Query-only: mean of three
seeds, range in brackets. VUE-TR and V-STaR have no training split, and YouCook2 localisation scores sets of segments,
so their floors are unchanged.}
\label{tab:queryonly-all}
\begin{tabular}{@{}llrrrr@{}}
\toprule
Benchmark & Metric & Whole video & Fixed window & Text kNN & Query-only \\
\midrule
Charades-STA (test) & mIoU & 27.1 & 30.5 & 28.4 & \textbf{34.0} [33.6, 34.3] \\
ActivityNet Captions (val\_2) & mIoU & 34.6 & 34.6 & 36.4 & \textbf{43.2} [42.7, 43.5] \\
NExT-GQA (test; fitted on val) & mIoU & 21.1 & 21.3 & 19.7 & \textbf{24.7} [24.3, 25.0] \\
ReXTime (val) & mIoU & \textbf{37.3} & 37.0 & 31.4 & 33.8 [33.5, 34.1] \\
E.T.~Bench TVG, Charades-STA part & F1 & 34.4 & 38.5 & 37.2 & \textbf{38.6} [38.1, 39.2] \\
E.T.~Bench TVG, QVHighlights part & F1 & \textbf{22.9} & 22.6 & 19.4 & 22.5 [21.9, 23.4] \\
TVGBench & R@0.5 & 4.0 & 4.4 & 13.9 & \textbf{17.5} [17.1, 18.1] \\
\bottomrule
\end{tabular}
\end{table}
\section{The 23 benchmarks}
\label{app:benchmarks}

Grounding, nine main benchmarks (\cref{tab:vtg-floors}): ActivityNet Captions (val\_2), Charades-STA (test), NExT-GQA
(test), ReXTime (val), E.T.~Bench TVG, TVGBench, YouCook2 localisation (val), VUE-TR and V-STaR (chain 1). Grounding,
eight controls with low floors, mostly because their moments are short relative to the video (Charades-CD instead
moves test moments away from the training positions, and QVHighlights HIT@1 asks for one clip): Charades-CD (test-ood), QVHighlights
(HIT@1), TACoS (test), YouCook2 steps (val), Ego4D-NLQ (E.T.~Bench), VUE-TR-V2, MomentSeeker and ExtremeWhenBench.
Grounding, TimeLens's three re-annotations of Charades-STA, ActivityNet Captions and QVHighlights. Event boundaries:
Kinetics-GEBD~\citep{shou2021gebd}, TAPOS~\citep{shao2020tapos} and HMDB-GEBD~\citep{kuehne2011hmdb}. Fifteen of the
seventeen grounding benchmarks other than the re-annotations have a published comparison table; over all fifteen the
floor's median share of the best score in that table is 60\%.

\section{Current best results}
\label{app:sota}

\cref{tab:sota} compares each floor with the best result on the same split and metric that we found in a sweep of
papers up to December 2026, read from each paper's own tables, both overall and without training on the benchmark's
own annotations. The sweep is not exhaustive. Against the best result overall the median floor is 66\% (43\% to 83\%);
against the best result without training on the benchmark, also 66\%. The standard comparison tables behind
\cref{tab:vtg-floors} are older and often smaller: their ReXTime best is on the mini-test split, and their E.T.~Bench
best is a commercial model scored on a 470-question subset.

\begin{table}[h]
\centering\scriptsize
\caption{Content-free floor against the standard comparison table and against the best same-split results we found.
FT: trained on the benchmark's training annotations. Share: floor as a percentage of the best result (overall / without
training on the benchmark).}
\label{tab:sota}
\begin{tabular}{@{}lrrllr@{}}
\toprule
Benchmark (split, metric) & Floor & Table best & Best found & Without benchmark training & Share \\
\midrule
ActivityNet Captions (val\_2, mIoU) & 43.2 & 38.8 & 52.4 TempSamp-R1, FT~\citep{li2025tempsamp} & 41.1 TAR~\citep{guo2026tar} & 82 / 105 \\
Charades-STA (test, mIoU) & 34.0 & 41.4 & 63.6 UniTime, FT~\citep{li2025unitime} & 58.1 Time-R1~\citep{wang2025timer1} & 53 / 59 \\
NExT-GQA (test, mIoU) & 24.7 & 21.7 & 37.6 Zoom-Zero, FT on val~\citep{shen2025zoomzero} & 33.5 LOVER~\citep{chen2026lover} & 66 / 74 \\
ReXTime (val, mIoU) & 37.3 & 36.3 & 44.7 Zoom-Zero~\citep{shen2025zoomzero} & 44.7 Zoom-Zero & 83 / 83 \\
E.T.~Bench TVG (F1) & 30.7 & 43.9 & 69.0 EvoGround~\citep{jung2026evoground} & 69.0 EvoGround & 44 / 44 \\
TVGBench (R@0.5) & 17.5 & 29.4 & 39.1 TaRO-8B~\citep{zheng2026taro} & 39.1 TaRO-8B & 45 / 45 \\
YouCook2 localisation (val, F1) & 25.5 & 22.4 & 36.6 DIBS, FT~\citep{wu2024dibs} & 23.6 TimeExpert~\citep{yang2025timeexpert} & 70 / 108 \\
VUE-TR (IoU AUC) & 17.2 & 39.6 & 39.6 Vidi~\citep{vidi2025} & 39.6 Vidi & 43 / 43 \\
V-STaR (chain 1, m\_tIoU) & 19.3 & 24.5 & 29.2 MeSD~\citep{zhu2026mesd} & 29.2 MeSD & 66 / 66 \\
\midrule
Median & & & & & 66 / 66 \\
\bottomrule
\end{tabular}
\end{table}

\paragraph{Matching the training regime.} The second 66\% above mixes regimes: the floor may be fitted on the training annotations while the results it is set against are not. \cref{tab:regime} matches the regime on both sides. With neither side using the benchmark's training annotations (the whole video against the best result without training on the benchmark), the median share is 47\%; with both allowed to use them, it is the 66\% of the main text. YouCook2 localisation moves most, from 108\% in the mixed comparison to 2\%, because its floor needs nine segments fitted on training data. Both comparisons use the same split and metric on each side; the sweep is not exhaustive. Our own runs beat two of its
denominators: Qwen3.5-9B scores 61.5 on 3,679 of Charades-STA's 3,720 test questions and 44.5 on our ActivityNet
questions (its training data are not disclosed). Counted as a result without benchmark training, the Charades run would
move that benchmark's regime-matched share from 47\% to 44\% and the median from 47\% to 44\%.

\paragraph{Floors at fixed IoU thresholds.} Most grounding papers report recall at IoU 0.3, 0.5 and 0.7 next to or instead of mIoU. \cref{tab:recall-floors} gives the floors at those thresholds. They fall as the threshold rises: over the eight benchmarks where recall applies the median floor is 19.3 at R@0.5 and 10.5 at R@0.7, with ActivityNet Captions (43.4 and 26.3) and ReXTime (34.4 and 24.1) highest.

\begin{table}[h]
\centering\small
\caption{\textbf{Floors at fixed IoU thresholds} for the nine main grounding benchmarks: at each threshold the highest of the whole video, the window fitted on the training split, text kNN and the query-only model (NExT-GQA: fitted on validation; VUE-TR and V-STaR have no training split, so only the whole video counts). Published: the metrics the benchmark's own tables report; where they are R@ the floor can be read against them directly. E.T.~Bench's F1 averages hits at IoU 0.1, 0.3, 0.5 and 0.7 over its two sources; YouCook2 localisation scores sets of segments, so recall at one IoU does not apply.}
\label{tab:recall-floors}
\begin{tabular}{@{}llrrrr@{}}
\toprule
Benchmark (split) & Published & mIoU & R@0.3 & R@0.5 & R@0.7 \\
\midrule
Charades-STA (test) & R@0.3/0.5/0.7, mIoU & 34.0 & 49.5 & 35.7 & 19.3 \\
ActivityNet Captions (val\_2) & R@0.3/0.5/0.7, mIoU & 43.2 & 59.2 & 43.4 & 26.3 \\
NExT-GQA (test) & IoU@0.3/0.5, mIoU & 24.7 & 35.2 & 18.9 & 8.2 \\
ReXTime (val) & R@0.3/0.5, mIoU & 37.3 & 50.6 & 34.4 & 24.1 \\
E.T.~Bench TVG (mean of its two sources) & F1 over IoU 0.1 to 0.7 & 24.7 & 37.3 & 19.8 & 9.5 \\
TVGBench & R@0.3/0.5/0.7 & 20.9 & 28.6 & 17.5 & 9.0 \\
VUE-TR (test) & IoU AUC & 17.2 & 17.2 & 13.1 & 11.5 \\
V-STaR (chain 1) & R@0.3/0.5/0.7, m\_tIoU & 19.3 & 14.9 & 0.1 & 0.0 \\
YouCook2 localisation (val) & F1 of segment sets & -- & -- & -- & -- \\
\bottomrule
\end{tabular}
\end{table}

\section{Protocols, validity and checks}
\label{app:protocols}

\begin{table}[t]
\centering\small
\caption{How each model was run. Every model uses greedy decoding on one L40S GPU, except as noted, and the same protocol
under both label sets. ``Harness'': the TimeLens evaluation code (prompt asking for ``\texttt{<start> - <end> seconds}'', 2\,fps, a pixel
budget per model family, answer parsed by TimeLens's \texttt{extract\_time}).}
\label{tab:protocols}
\resizebox{\textwidth}{!}{\begin{tabular}{llll}
\toprule
Model & Prompt and parser & Video input & Notes \\
\midrule
Qwen2.5-VL-7B, TimeLens-7B & Harness & 2\,fps, $\le$14,336 visual tokens & TimeLens-7B adds timestamps \\
Qwen3-VL-8B, TimeLens-8B & Harness & 2\,fps, $\le$14,336 visual tokens, timestamps & \\
Time-R1-7B & Its own (``a to b'' in \texttt{<answer>}) & As Qwen2.5-VL & KV cache on (shipped off) \\
VideoChat-R1-7B & Its own (think template and parser) & 2\,fps, 3,584 visual tokens & KV cache on \\
MiMo-VL-7B-RL & Harness, answer after \texttt{</think>} & As Qwen2.5-VL & TimeLens's setting \\
VideoChat-Flash-7B & Its own (lmms-eval task) & 512 frames & Own chat API, fp16 \\
InternVL3.5-8B & Harness prompt & 1\,fps, $\le$64 frames tagged ``Frame at $t$s'' & Adapted from TimeLens's GPT-4o setting \\
LLaVA-OneVision-7B & Harness prompt & 32 frames, LLaVA-Video time instruction & \\
\midrule
\multicolumn{4}{l}{\emph{Exploratory, 2026 models} (vLLM; thinking off where the template allows)} \\
Qwen3.5-9B & Harness prompt and parser & As Qwen3-VL (2\,fps, $\le$14,336 tokens) & BF16 \\
Gemma-4-12B & Harness prompt and parser & As InternVL3.5 & BF16 \\
\midrule
\multicolumn{4}{l}{\emph{Exploratory, authors' own protocols} (each repository's own loader, prompt, chat template and parser)} \\
TRACE (Mistral-7B) & Its own (\texttt{mr.txt}, time tokens) & 128 frames & FP16 \\
TimeChat (LLaMA-2-7B) & Its own (zero-shot grounding prompt, \texttt{extract\_time}) & 96 frames & Its sampling (top-$p$ 0.8, $T$ = 1, seed 42) \\
Grounded-VideoLLM (Phi-3.5) & Its own (inference-script prompt, 300 time tokens) & 96 frames, 12 segments & BF16 \\
MiMo-VL-7B-RL & Its own (lmms-eval \texttt{charades\_boxed}, thinking) & 2\,fps, $\le$256 frames, $\le$16,384 tokens & vLLM 0.34, RTX PRO 6000 \\
\bottomrule
\end{tabular}}
\end{table}

\paragraph{Validity.} On Charades-STA, under the TimeLens labels, our runs reproduce TimeLens's Table~1 within 0.3 mIoU for TimeLens-8B
(55.4 vs 55.2), TimeLens-7B (48.9 vs 48.8), Qwen3-VL-8B (48.4 vs 48.3), Qwen2.5-VL-7B (39.6 vs 39.3) and VideoChat-Flash-7B (40.0 vs
39.7), and within 2.0
for Time-R1 (38.2 vs 36.6) and MiMo-VL (38.5 vs 39.6). VideoChat-R1 differs by 5.6 (39.3 vs 33.7); as pre-registered,
every analysis is repeated without it and no verdict changes. On ActivityNet and QVHighlights the same check flags
more models, and there the ActivityNet reordering does not survive it (\cref{app:repro}).

\paragraph{Inference engine.} The 2026 models run through vLLM. Running Qwen3-VL-8B through the same vLLM path, with the
harness's frame sampling, gives 48.0 mIoU on Charades under the TimeLens labels against 48.4 in the harness, with the
same mean predicted share (0.244) and no parse failures.

\paragraph{MiMo-VL.} Under the harness prompt MiMo-VL answers without reasoning (an empty think block) and in 23\% of
answers writes times in a malformed form (``\texttt{<0.1> - <3.1>}''), which score 19.5 mIoU against about 42 for its other
answers. Its original-label score (36.9) is therefore well below the 50.0 its authors report on Charades-STA (as
listed in TimeLens's Table 7); its
TimeLens-label score matches TimeLens's own run of it. We keep it, as the protocol is TimeLens's and parsing succeeds for 98.4\% and 98.5\% of answers under the two label sets.
On ActivityNet, only 93.8\% of its original-label and 92.9\% of its TimeLens-label answers are usable (the rule takes
the lower). Of the 5,196 original-label answers, 154 repeat the answer template
(``\texttt{<start time> - <end time>}''), 27 give the time as ``not available'', 18 are otherwise unreadable, 92 start after
the video ends and 33 are empty or reversed. Under the pre-registered rule it is therefore excluded from the
ActivityNet tests, before any of its ActivityNet outputs were scored; its predictions are released with the rest.
LLaVA-OneVision is excluded from the ActivityNet tests for the same reason. The rule takes the lower of the two label
sets: 95.5\% of its original-label answers are usable, but only 90.4\% of its TimeLens-label answers. Of those 4,500
answers, 396 give a zero-length span (for example ``The event happens in 180.00 - 180.00 seconds'') and 37 start at
or after the end of the video. It too was excluded before any of its ActivityNet outputs were scored, and its
predictions are released.

\paragraph{Unparsed answers.} An answer is unparsed if it is missing, has zero length, or starts at or after the end
of the video (the harness's no-answer fallback). Such answers score 0 everywhere. This rule was fixed before any
ActivityNet or QVHighlights output was scored (dated addendum); on Charades it affects at most 0.4\% of answers.

\begin{table}[t]
\centering\small
\caption{Length factor that maximises mIoU on Charades for each model under each label set (1.0 = its lengths are
already IoU-optimal), and mean absolute log ratio of predicted to true length.}
\label{tab:alpha}
\resizebox{0.72\textwidth}{!}{\begin{tabular}{lcccc}
\toprule
Model & factor (O) & factor (C) & $|\log\frac{\hat{L}}{L}|$ (O) & $|\log\frac{\hat{L}}{L}|$ (C) \\
\midrule
VideoChat-R1-7B & 1.00 & 0.76 & 0.29 & 0.94 \\
Time-R1-7B & 1.00 & 0.84 & 0.33 & 0.94 \\
Qwen2.5-VL-7B & 1.04 & 1.00 & 0.29 & 0.82 \\
Qwen3-VL-8B & 1.37 & 1.00 & 0.43 & 0.64 \\
VideoChat-Flash-7B & 1.19 & 1.00 & 0.47 & 0.73 \\
TimeLens-8B & 1.80 & 1.00 & 0.64 & 0.52 \\
TimeLens-7B & 1.87 & 1.00 & 0.69 & 0.54 \\
MiMo-VL-7B-RL & 1.74 & 1.00 & 0.68 & 0.72 \\
InternVL3.5-8B & 3.61 & 1.62 & 1.18 & 0.62 \\
LLaVA-OneVision-7B & 8.00$^\dagger$ & 7.21 & 1.81 & 1.17 \\
\bottomrule
\multicolumn{5}{l}{\footnotesize $^\dagger$at the edge of the searched range (1/8 to 8).}
\end{tabular}}
\end{table}

\paragraph{Published comparisons per benchmark.} Table~\ref{tab:vtg-floors-full} lists the published models
behind each row of Table~\ref{tab:vtg-floors}, read from the cited tables (2026-12-05).

\begin{table}[p]
\centering\scriptsize
\caption{Every published model behind Table~\ref{tab:vtg-floors}, from the cited table, highest first; a semicolon
separates models above the floor from those at or below it. Floors read no frame: fitted on training data (T), untuned
(whole video), or chosen on the test set (H, an upper bound). TVGBench's (T) floors are fitted on the union of the
Charades-STA, ActivityNet and QVHighlights training splits; TVGBench also draws on TACoS, Ego4D-NLQ and HiREST. Cross-paper comparisons; our own runs are in
Table~\ref{tab:charades}. $^*$fine-tuned on the benchmark. Number~it's table lists Momentor's ActivityNet and
Charades-STA scores swapped; we use Momentor's own (29.3 and 28.5). Models: VTimeLLM~\citep{huang2024vtimellm},
HawkEye~\citep{wang2024hawkeye}, Momentor~\citep{qian2024momentor}, TimeChat~\citep{ren2024timechat}, LITA~\citep{huang2024lita},
TimeSuite~\citep{zeng2024timesuite}, VTG-LLM~\citep{guo2024vtgllm}, E.T.~Chat~\citep{liu2024etbench}, UniVTG~\citep{lin2023univtg}.
Sources: ActivityNet, Charades-STA,
QVHighlights~\citep{wu2024numberit}; NExT-GQA~\citep{wang2024groundedvideollm}; ReXTime~\citep{chen2024rextime}; E.T.~Bench,
Ego4D-NLQ~\citep{liu2024etbench}; TVGBench~\citep{wang2025timer1}; YouCook2~\citep{guo2024trace};
VUE-TR~\citep{vidi2025,vidi2025v2}; V-STaR~\citep{cheng2025vstar}; Charades-CD~\citep{yuan2021closer,evidence2026};
MomentSeeker~\citep{yuan2025momentseeker}; ExtremeWhen~\citep{extremewhen2026}. Controls: Charades-CD moves test moments away from the training positions, QVHighlights HIT@1
(highlight detection) asks for one clip (its moment-retrieval floor is not low: 23.9 mIoU in our runs), and the rest
have short moments in long videos.}
\label{tab:vtg-floors-full}
\begin{tabularx}{\textwidth}{@{}>{\raggedright\arraybackslash}p{3.0cm}l>{\raggedright\arraybackslash}p{2.6cm}>{\raggedright\arraybackslash}X@{}}
\toprule
Benchmark (split) & Metric & Content-free floor & Published models (source table) \\
\midrule
ActivityNet Captions (val\_2 / val\_1)~\citep{wu2024numberit} & mIoU & query-only 43.2 / 39.8 (T); text kNN 36.4 / 34.4 (T); whole video 34.6 / 32.3 & NumPro-FT$^*$ 38.8, GPT-4o + NumPro 33.6, HawkEye 32.7, Qwen2-VL + NumPro 31.3, VTimeLLM 30.4, Momentor 29.3, LITA 28.6, GPT-4o 23.7, TimeChat 21.8, LongVA + NumPro 15.2, Qwen2-VL 12.5, LongVA 8.2 (all at or below) \\
Charades-STA (test)~\citep{wu2024numberit} & mIoU & query-only 34.0 (T); fixed window 30.5 (T) & NumPro-FT$^*$ 41.4, Qwen2-VL + NumPro 38.5, GPT-4o + NumPro 37.6, GPT-4o 35.4; HawkEye 33.7, VTimeLLM 31.2, TimeChat 30.6, Momentor 28.5, LongVA + NumPro 18.9, LongVA 14.6, Qwen2-VL 7.9 \\
NExT-GQA (test)~\citep{wang2024groundedvideollm} & mIoU & query-only 24.7 (T); fixed window 21.3 (T) & SeViLA 21.7, Grounded-VideoLLM (Phi3.5) 21.1, Grounded-VideoLLM (Vicuna) 20.8, LLoVi 20.0, VideoStreaming 19.3, LangRepo 18.5, Temp[CLIP] NG+ 12.1, FrozenBiLM NG+ 9.6, VIOLETv2 3.1 (all at or below) \\
ReXTime (val; published on test and mini-test)~\citep{chen2024rextime} & mIoU & whole video 37.3 & mini-test: GPT-4o 36.3, Gemini-1.5-Pro 28.4, Reka-Core 28.0, GPT-4V 26.7, Claude3-Opus 23.6; test, zero-shot: UniVTG 28.2, CG-DETR 23.9, LITA 21.5, VTimeLLM 20.1, TimeChat 11.7; test, fine-tuned: UniVTG$^*$ 34.6, VTimeLLM$^*$ 29.9, CG-DETR$^*$ 26.5, TimeChat$^*$ 26.3 (all at or below) \\
E.T.~Bench TVG~\citep{liu2024etbench} & F1 & 30.7 (T): mean of the best floors of its Charades-STA (38.6, query-only) and QVHighlights (22.9) parts, as its code averages sources & Gemini-1.5-Flash 43.9, Gemini-1.5-Pro 43.1, GPT-4o 40.4, E.T.~Chat 38.6; GPT-4V 27.0, TimeChat 26.2, LITA 22.2, Qwen-VL-Chat 16.2, VTG-LLM 15.9, VTimeLLM 7.6, Bunny-Llama3-V 7.0, Video-ChatGPT 7.0, Video-LLaVA 7.0, PLLaVA 6.9, LLaVA-1.5 6.1, LLaMA-VID 5.5, XComposer 4.9, LLaVA-InternLM2 2.7, MiniCPM-V-2.5 2.0, mPLUG-Owl2 1.1, Video-LLaMA-2 0.1 \\
TVGBench~\citep{wang2025timer1} & R@0.3/0.5/0.7 & text kNN 28.6 / query-only 17.5 / 9.0 (T) & Time-R1 41.8/29.4/16.4, Gemini-2.5-Pro 39.1/24.4/12.8, TRACE 37.0/25.5/14.6, VideoChat-Flash 32.8/19.8/10.4, TimeSuite 31.1/18.0/8.9; TimeChat 22.4/11.9/5.3 \\
YouCook2 (val), dense-caption localisation~\citep{guo2024trace} & F1 & 9 equal segments 25.5 (T) & TRACE 22.4, VTG-LLM 17.5, TimeChat 12.6, VideoChat 3.4, Valley 1.5, Video-LLaMA 0.1 (all at or below) \\
VUE-TR~\citep{vidi2025} & IoU AUC & whole video 17.2 & Vidi-1.5 39.6, Vidi 35.4, Gemini-2.0-Flash 21.2; Gemini-2.5-Pro 15.2, GPT-4o 13.6 \\
V-STaR (chain 1)~\citep{cheng2025vstar} & m\_tIoU & whole video 19.3 & Gemini-2-Flash 24.5, Video-LLaMA3 23.0, TRACE 19.7; 10 models at or below, e.g.\ Qwen2-VL 19.2, VTimeLLM 17.1, GPT-4o 16.7, Qwen2.5-VL 11.5 \\
\midrule
\multicolumn{4}{@{}l}{\emph{Controls with low floors}} \\
Charades-CD (test-ood)~\citep{evidence2026} & R@0.5 & fixed window 15.2 (T) & TimeZero 64.3, VideoChat-R1 64.0, Time-R1 59.1, Qwen2.5-VL-7B 44.9, TimeLens-8B 42.3 (TimeZero and VideoChat-R1 are trained on Charades-STA, which Charades-CD re-splits; public base checkpoints; a constant (0, 10)\,s window scores 15.0) \\
QVHighlights (val)~\citep{wu2024numberit} & HIT@1 & fixed clip 11.1 (T) & GPT-4o + NumPro 70.7, GPT-4o 68.7, Qwen2-VL + NumPro 43.4, Qwen2-VL 42.2, NumPro-FT$^*$ 37.2, VTG-LLM 33.5, LongVA + NumPro 24.3, TimeChat 23.9, LongVA 20.4 \\
TACoS (test) / YouCook2 steps (val) & mIoU & fixed window 9.2 / 8.5 (T) & -- \\
Ego4D-NLQ (E.T.~Bench EPM)~\citep{liu2024etbench} & F1 & whole video 1.1 & E.T.~Chat 10.2, Gemini-1.5-Pro 6.2, Gemini-1.5-Flash 5.4, LITA 4.6, GPT-4o 4.5, Qwen-VL-Chat 4.0, TimeChat 3.9, VTG-LLM 3.7, LLaVA-1.5 1.9, Video-LLaVA 1.9, VTimeLLM 1.9, GPT-4V 1.8, XComposer 1.5, Video-ChatGPT 1.3, LLaMA-VID 1.2; PLLaVA 1.1, mPLUG-Owl2 0.2, LLaVA-InternLM2 0.1, Bunny-Llama3-V 0.1, MiniCPM-V-2.5 0.1, Video-LLaMA-2 0.0 \\
VUE-TR-V2 (test)~\citep{vidi2025v2} & IoU AUC & whole video 10.5; fixed window 10.5 (H) & Vidi2.5 49.6, Vidi2 48.8, Gemini 3 Pro Preview 37.6, GPT-5 17.2 \\
MomentSeeker (all)~\citep{yuan2025momentseeker} & R@1, IoU 0.3 & whole video 2.6; fixed window 5.5 (H) & Gemini-2.5-Pro 29.6, InternVideo2 19.7, GPT-4o 18.2, LanguageBind 18.2, Qwen2.5-VL-72B 17.2, Video-LLaMA3 16.4, InternVL3-38B 15.8, E5V 14.3, CoVR 13.0, MM-Ret 12.4, UniIR 11.2, Eagle2.5 8.7, Qwen2.5-VL-7B 8.1, VideoChat-Flash 7.3, LLaVA-Video-72B 6.3, TimeChat 5.9, InternVL3-8B 5.9, Lita 5.6 \\
ExtremeWhenBench (hour-long)~\citep{extremewhen2026} & mIoU & whole video 0.27; fixed window 0.50 (H) & Gemini-3.5-flash 11.5, Qwen3.5-9B 11.0, Gemini-2.5-flash 5.3, GPT-5.4 1.3, InternVL3.5-8B 0.3, LLaVA-OV-7B 0.3; LLaVA-NextVideo-7B 0.1 (a CLIP retrieval baseline, not counted, scores 26.9) \\
\bottomrule
\end{tabularx}
\end{table}

\paragraph{Protocol swaps.}\label{sec:swaps}\label{app:swaps} Each RL model was trained from Qwen2.5-VL-7B and ships its own
evaluation protocol (prompt, frames, answer format). We ran the base model under both RL protocols and each RL model
under the TimeLens harness, on Charades-STA with the original labels (3,679 questions) and on a random sample of 1,001
ActivityNet Captions questions (every question of 287 videos drawn at random, seed 0; a different sample from the
1,000 questions drawn one by one in \cref{tab:variants,tab:shuffle1000}), where each model's own-protocol run is restricted to the same
questions (Table~\ref{tab:swaps}). On Charades-STA the RL models score about 2 mIoU higher under the harness, and the
base model loses 11.8 and 15.5 under the RL protocols; unusable answers explain only part of that (6 to 7\% of
answers, counted as zero), since on the answers it gives in the expected format it scores 45.7 and 42.1, against 54.7
under the harness. On ActivityNet the RL protocols lengthen the predicted span towards the labels' (from 0.14 to 0.18
of the video under the harness to 0.24 to 0.30; the labels average 0.35): the base model gains 5.8 under Time-R1's
protocol and loses 1.5 under VideoChat-R1's, and the RL models gain 12.8 and 5.7 under their own. The gain from RL
training with both models under the harness is 2.2 and 3.6 mIoU on Charades-STA (95\% video-bootstrap intervals 1.6
to 2.8 and 2.7 to 4.4) and 5.6 and 7.9 on ActivityNet (4.3 to 6.8 and 6.2 to 9.6); with both under the RL model's
own protocol it is 12.1 and 17.0, and 12.6 and 15.1.

\begin{table}[t]
\centering\small
\caption{\textbf{Protocol swaps} (exploratory; original labels, mIoU, an unusable answer counted as zero). Rows:
model (Qwen2.5-VL-7B is the base of both RL models); columns: the evaluation protocol it runs under; floor: predicting
the whole video. The base model gives a usable answer for 93 to 96\% of the questions under the RL protocols, every
other run for 99\% or more. On ActivityNet the mean predicted share of the video is 0.14, 0.15 and 0.18 under the
harness (base, Time-R1, VideoChat-R1) and 0.24 to 0.30 under the RL protocols; the labels average 0.35.}
\label{tab:swaps}
\setlength{\tabcolsep}{5pt}
\begin{tabular}{lccc}
\toprule
& \multicolumn{3}{c}{Protocol} \\
\cmidrule(l){2-4}
Model & Harness & Time-R1 & VideoChat-R1 \\
\midrule
\multicolumn{4}{@{}l}{\emph{Charades-STA, 3,679 questions (floor 27.0)}} \\
Qwen2.5-VL-7B & 54.7 & 42.9 & 39.2 \\
Time-R1-7B & 56.9 & 55.0 & -- \\
VideoChat-R1-7B & 58.3 & -- & 56.2 \\
\midrule
\multicolumn{4}{@{}l}{\emph{ActivityNet, 1,001 questions (floor 35.2)}} \\
Qwen2.5-VL-7B & 26.0 & 31.8 & 24.5 \\
Time-R1-7B & 31.6 & 44.4 & -- \\
VideoChat-R1-7B & 33.9 & -- & 39.6 \\
\bottomrule
\end{tabular}
\end{table}

\paragraph{Models released in 2026 (exploratory).}\label{sec:new2026}\label{app:new2026} Qwen3.5-9B~\citep{qwen2026qwen35} (the harness's Qwen3-VL video
settings, 2 fps) and Gemma-4-12B~\citep{gemma2026gemma4} (TimeLens's frame protocol, 1 fps, at most 64 frames) were run on the six label sets
after the pool was frozen, served with vLLM with TimeLens's prompt and parser, and scored with the pre-registered
loader (Table~\ref{tab:new2026}); both give a usable answer for over 99\% of the questions. Qwen3.5-9B matches the
labels' length on Charades-STA (mean predicted share 0.28, labels 0.28) and is the strongest model we ran on the
original labels there and on ActivityNet. Gemma-4-12B answers with short spans (median 9\% of the video on
Charades-STA and 8\% on ActivityNet, against 26\% and 27\% for the labels), so its mIoU on the original Charades-STA and ActivityNet labels is near or below the
whole-video floor while its cIoU is not. With both added to the pool, the ActivityNet H3 outcome
is unchanged: the length-free score still does not bring the two label sets' rankings together
($\Delta\tau_{\text{len}} = 0.00$; 10 models); H2's permutation test would pass in this post hoc pool ($\rho = -0.60$,
$p = 0.035$; \cref{app:power}).

\begin{table}[t]
\centering\small
\caption{\textbf{Models released in 2026} (exploratory; not in the pre-registered pool). mIoU and the length-free
cIoU under the original (O) and TimeLens (C) labels, with the whole-video floor of each label set.}
\label{tab:new2026}
\setlength{\tabcolsep}{3pt}
\begin{tabular}{llccccc}
\toprule
& & & \multicolumn{2}{c}{Qwen3.5-9B} & \multicolumn{2}{c}{Gemma-4-12B} \\
\cmidrule(lr){4-5}\cmidrule(lr){6-7}
Benchmark & Labels & Floor & mIoU & cIoU & mIoU & cIoU \\
\midrule
Charades-STA & O & 27.0 & 61.5 & 64.9 & 28.5 & 55.3 \\
 & C & 18.9 & 47.4 & 54.6 & 32.3 & 41.4 \\
ActivityNet & O & 33.1 & 44.5 & 54.8 & 29.5 & 45.0 \\
 & C & 18.3 & 50.8 & 54.1 & 33.3 & 39.9 \\
QVHighlights & O & 23.9 & 60.7 & 68.8 & 51.4 & 61.7 \\
 & C & 20.9 & 62.5 & 66.9 & 47.4 & 53.8 \\
\bottomrule
\end{tabular}
\end{table}

\paragraph{Blacked-out frames.} With every frame replaced by black (same count, size and timestamps), several models
stop answering in the expected format: on Charades-STA, Qwen2.5-VL gives a usable span for 40\% of the questions and
VideoChat-R1 for 26\%, against 99 to 100\% with shuffled frames. A drop under black frames therefore mixes refusals
with lost grounding, which is why the main text uses shuffled frames.

\paragraph{Per-model scores on QVHighlights.} Table~\ref{tab:pool} lists every model's scores on the falsification
benchmark, with the whole-video floor of each label set (Charades-STA and ActivityNet: Table~\ref{tab:runs-full}).
\begin{table}[t]
\centering
\small
\caption{\textbf{Per-model scores on QVHighlights (falsification check).} mIoU and the length-free cIoU under the
original (O) and TimeLens (C) labels, same protocol as Table~\ref{tab:charades}; Charades-STA and ActivityNet Captions
are in Table~\ref{tab:runs-full}. Whole video: predicting $[0, D]$ for every query.}
\label{tab:pool}
\begin{tabular}{lcccc}
\toprule
Model & mIoU O & mIoU C & cIoU O & cIoU C \\
\midrule
InternVL3.5-8B & 48.8 & 43.9 & 64.6 & 54.4 \\
LLaVA-OneVision-7B & 13.4 & 10.5 & 26.3 & 20.5 \\
MiMo-VL-7B & 42.1 & 40.6 & 49.4 & 45.8 \\
Qwen2.5-VL-7B & 29.6 & 33.5 & 53.6 & 50.2 \\
Qwen3-VL-8B & 59.3 & 59.2 & 65.9 & 62.4 \\
Time-R1-7B & 64.3 & 54.7 & 68.9 & 59.4 \\
TimeLens-7B & 56.1 & 56.1 & 64.2 & 64.0 \\
TimeLens-8B & 62.5 & 65.4 & 68.7 & 69.6 \\
VideoChat-Flash-7B & 32.8 & 30.4 & 48.0 & 40.5 \\
VideoChat-R1-7B & 58.9 & 49.9 & 64.7 & 55.1 \\
\midrule
Whole video (no video) & 23.9 & 20.9 & -- & -- \\
\bottomrule
\end{tabular}
\end{table}

\begin{figure}[t]
\centering
\includegraphics[width=0.62\textwidth]{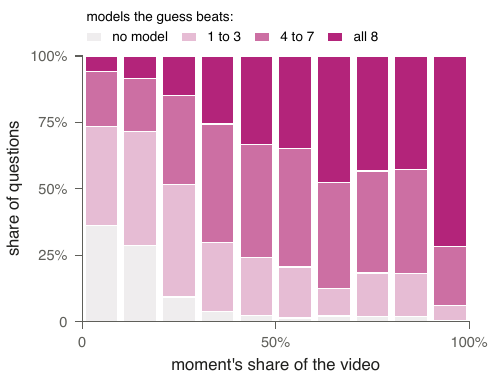}
\caption{\textbf{How many models lose to the guess, by moment length} (ActivityNet Captions, original labels). Share of
questions in each 10-point bin of moment length on which predicting the whole video beats 0, 1 to 3, 4 to 7 or all 8
models. The bins hold 1,011, 989, 806, 777, 581, 302, 143, 104, 110 and 373 questions, from the shortest moments to
the longest.}
\label{fig:floor-wins-bars}
\end{figure}

\begin{figure}[t]
\centering
\includegraphics[width=0.62\textwidth]{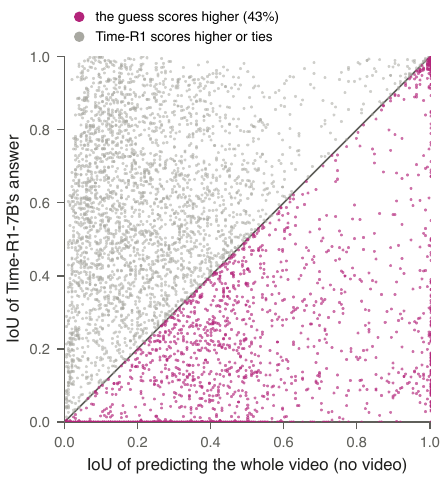}
\caption{\textbf{Time-R1 against the guess, question by question} (ActivityNet Captions, original labels, 5,196
questions). Below the diagonal the whole-video guess scores higher than Time-R1's answer.}
\label{fig:floor-wins-scatter}
\end{figure}

\paragraph{Where the guess wins, two more views.} Figure~\ref{fig:floor-wins-bars} counts, for each moment length, how
many of the eight models lose to the whole-video guess on ActivityNet Captions; Figure~\ref{fig:floor-wins-scatter}
compares the strongest model, Time-R1, with the guess question by question.

\section{Second protocols, authors' own code and a frontier model (exploratory)}
\label{app:icmlruns}

The runs in this section were added after the pre-registered results were known. None is part of the pre-registration
and none changes a pre-registered verdict; the same loaders, parse rule and statistics are used. Intervals are 95\% video-bootstrap
intervals of the margin over predicting the whole video (1,000 draws).

\paragraph{The same models under a second protocol, on all of ActivityNet.} \cref{tab:icmlruns} extends the 1,001-question
swaps of \cref{app:swaps} to the full label sets. Under the TimeLens harness settings (its prompt, 2\,fps, the answer read
after the thinking block), Time-R1 and VideoChat-R1 answer with shorter spans (0.15 and 0.17 of the video, against 0.27
and 0.30 under their own protocols) and fall to the original-label floor, while their length-free cIoU changes by less than 2 points
(51.7 and 50.5; 48.8 and 50.7). Under the TimeLens labels, whose moments are shorter, both stay 16 to 19 points above
the floor either way. Qwen2.5-VL under Time-R1's protocol lengthens its spans to 0.29 and rises from 6.9 below the floor
to 1.2 below, but only 94.1\% of its answers parse; InternVL3.5 under Time-R1's reasoning prompt lengthens its spans
(0.28 against 0.21) without changing its score. Time-R1's own runs, here and in the pool, use its prompt and parser
with the harness's visual budget (14,336 $\times$ 28 $\times$ 28 pixels). At its repository's default of 3,584
$\times$ 28 $\times$ 28 it scores the same on 1,000 uniformly drawn ActivityNet questions (41.5 against 41.4 mIoU, 9.4
above the floor, 7.0 to 12.0; \cref{tab:variants}) and 1.4 lower on Charades-STA (53.6), where its R@0.3, 0.5 and 0.7
(77.8, 60.5, 34.6) match its paper's zero-shot 78.1, 60.8 and 35.5 (the paper's mIoU, 58.1, is higher than ours). The
visual budget is not what moves it across the floor. VideoChat-Flash ships one grounding prompt, built
for Charades-STA, whose in-context example ("24.3 - 30.4 seconds") it repeats verbatim for 78 ActivityNet questions;
its median span there is 6.2\,s against 31.1\,s in the labels, so its place below the ActivityNet floor (\cref{tab:charades})
partly reflects that prompt. With the example removed and the prompt otherwise unchanged, on 1,000 uniformly drawn
questions, 13.6\% of its answers restate the query without a time (failing the parse rule) and the rest are longer
(mean share 0.25 against 0.17) and sit at the floor: 34.0 mIoU against 33.6 on those 864 questions, where the prompt with
the example scores 23.6. Counting the 136 as misses it scores 29.4, 2.7 below the floor ($-4.9$ to $-0.4$). The example
explains part of the gap, not a place above the floor. Qwen2.5-VL and InternVL3.5 stay below the floor under two prompts
each.

\paragraph{Models under their authors' own evaluation code.} TRACE, TimeChat and Grounded-VideoLLM, and MiMo-VL under its
own lmms-eval task, were run with each repository's loader, prompt, chat template and parser (\cref{tab:protocols}). We
checked each against its own paper on Charades-STA. Two reproduce: MiMo-VL scores 49.4 mIoU against its reported 50.0, and
TimeChat 32.2 and 13.5 at R@0.5 and R@0.7 against its reported 32.2 and 13.4 (only 4.5\% of its Charades-STA answers are a
single time point, so its ActivityNet failure below is the model's, not the harness's). Two do not. TRACE scores 34.1
mIoU and 26.0 R@0.5 against its reported zero-shot 38.7 and 40.3, although on ActivityNet, which its training data
include, it comes within 1.6 points of its reported 39.0, 37.7 and 24.0 (mIoU, R@0.5, R@0.7). Grounded-VideoLLM scores
above its paper's zero-shot numbers on both benchmarks (Charades-STA 45.9 against 36.8 mIoU; ActivityNet 43.9 against
36.1), so the released checkpoint is probably not the paper's zero-shot model. Read the TRACE and Grounded-VideoLLM rows
with that in mind. On ActivityNet's original labels MiMo-VL is at the floor ($-0.4$), TRACE clears it by 4.6 and
Grounded-VideoLLM by 10.8; under the TimeLens labels all three clear the floor by 14 to 21 points (TRACE 14.3,
Grounded-VideoLLM 15.9, MiMo-VL 20.7), the split the second-protocol runs show. For Grounded-VideoLLM we used the prompt of its inference script with greedy decoding; its
paper evaluates grounding with another prompt and reports 36.1 mIoU zero-shot on ActivityNet, so the released checkpoint
or the prompt may differ from the paper's, and 24\% of its answers cover 90\% of the video or more (mean predicted share
0.42 against the labels' 0.33). Under the paper's grounding prompt (``At which time interval in the video can we see
\ldots{} occurring?'') the released checkpoint gives a start and an end for 25 of 1,000 uniformly drawn questions: 49\%
of its answers contain no time token and 48\% a single one (``It happens in$\langle$196$\rangle$''). That protocol
therefore could not be evaluated with this checkpoint, and its 0.6 mIoU there is not a result about the model. TimeChat, whose own decoding samples ($T$ = 1) and whose training data include ActivityNet
Captions, answers with a single time point (start equal to end) for 2,445 of the 5,196 questions; the pre-registered rule
counts these answers as unusable (52.9\% usable), and counted as misses it scores 9.0. Its answers' centres carry no
localisation: their length-free cIoU is 28.9, against 28.4 for always answering the video's midpoint. With greedy
decoding instead of sampling, on 1,000 uniformly drawn questions, the single-point answers rise from 48.9\% to 60.3\% and
its score falls from 8.1 to 7.2, so the failure is not an artefact of sampling. MiMo-VL, which
failed the parse rule on ActivityNet under the harness settings (92.9\%), parses 99.6\% of its answers under its own task
(lmms-eval's Charades-STA task applied unchanged to the other benchmarks), and it clears both floors by 22 to 26 points
on Charades-STA (49.4 and 45.1 mIoU) and QVHighlights (46.4 and 43.0).

\begin{table}[h]
\centering\small
\caption{\textbf{ActivityNet Captions, full label sets, under a second protocol or the authors' own code} (exploratory).
mIoU and margin over predicting the whole video (O 33.1, C 18.3) with 95\% video-bootstrap intervals; share: mean
predicted share of the video under O. Rows marked pool are the pre-registered runs of \cref{tab:charades}.
$^a$94.1\% (O) and 89.6\% (C) of answers parse, under the 95\% rule. $^b$52.9\% and 54.0\% usable (47\% and 46\% single time points). $^c$Trained on ActivityNet
Captions. Own prompt: Time-R1's prompt and parser at the harness's visual budget. --: not run.}
\label{tab:icmlruns}
\setlength{\tabcolsep}{3.5pt}
\begin{tabular}{llccccc}
\toprule
Model & Protocol & O & margin & C & margin & share \\
\midrule
Time-R1-7B & own prompt (pool) & 42.1 & 9.0 [7.8, 10.2] & 37.5 & 19.2 [18.0, 20.4] & 0.27 \\
 & TimeLens harness & 31.5 & $-1.6$ [$-3.0$, $-0.2$] & 34.2 & 16.0 [14.6, 17.3] & 0.15 \\
VideoChat-R1-7B & own (pool) & 39.7 & 6.6 [5.3, 7.8] & 34.5 & 16.2 [15.1, 17.3] & 0.30 \\
 & TimeLens harness & 33.4 & 0.3 [$-1.1$, 1.7] & 35.3 & 17.0 [15.7, 18.4] & 0.17 \\
Qwen2.5-VL-7B & harness (pool) & 26.2 & $-6.9$ [$-8.2$, $-5.7$] & 32.5 & 14.2 [12.9, 15.6] & 0.13 \\
 & Time-R1's & 31.9$^a$ & $-1.2$ [$-2.3$, $-0.1$] & 30.5$^a$ & 12.3 [11.2, 13.4] & 0.29 \\
InternVL3.5-8B & harness prompt (pool) & 27.5 & $-5.6$ [$-6.8$, $-4.5$] & 30.2 & 11.9 [10.8, 12.9] & 0.21 \\
 & Time-R1's prompt & 27.8 & $-5.4$ [$-6.4$, $-4.4$] & -- & & 0.28 \\
\midrule
MiMo-VL-7B-RL & own lmms-eval task & 32.7 & $-0.4$ [$-1.7$, 0.9] & 39.0 & 20.7 [19.4, 22.0] & 0.25 \\
TRACE$^c$ & own & 37.7 & 4.6 [3.1, 6.0] & 32.6 & 14.3 [13.1, 15.7] & 0.26 \\
Grounded-VideoLLM & own & 43.9 & 10.8 [9.7, 11.7] & 34.2 & 15.9 [14.9, 16.9] & 0.42 \\
TimeChat$^c$ & own & 9.0$^b$ & excluded & 6.6$^b$ & excluded & 0.17 \\
\midrule
Qwen3-VL-235B & 32 timestamped frames & 43.5 & 10.4 [9.1, 11.7] & -- & & 0.31 \\
\bottomrule
\end{tabular}
\end{table}

\begin{table}[h]
\centering\small
\caption{\textbf{Variant reruns on 1,000 ActivityNet Captions questions} drawn uniformly from the original labels (seed 0;
whole-video floor 32.1) (exploratory). Each pair is one model on the same questions; the first row of each pair is its run
in \cref{tab:charades} or \cref{tab:icmlruns} restricted to them. Unparsed answers count as misses; parsed: share of
answers that pass the parse rule; share: mean predicted share of the video over parsed answers.}
\label{tab:variants}
\setlength{\tabcolsep}{4pt}
\begin{tabular}{llcccc}
\toprule
Model & Run & mIoU & margin [95\%] & parsed (\%) & share \\
\midrule
Time-R1-7B & own prompt, harness visual budget & 41.4 & 9.3 [6.7, 11.8] & 99.2 & 0.27 \\
 & own prompt, own visual budget & 41.5 & 9.4 [7.0, 12.0] & 99.5 & 0.26 \\
VideoChat-Flash & own prompt (Charades-STA example) & 25.7 & $-6.4$ [$-8.6$, $-4.1$] & 100.0 & 0.17 \\
 & own prompt, example removed & 29.4 & $-2.7$ [$-4.9$, $-0.4$] & 86.4 & 0.25 \\
TimeChat & own code, sampled ($T$ = 1) & 8.1 & $-24.0$ [$-26.0$, $-22.1$] & 51.1 & 0.15 \\
 & own code, greedy & 7.2 & $-24.9$ [$-26.8$, $-23.0$] & 39.7 & 0.20 \\
Grounded-VideoLLM & own code, inference-script prompt & 42.3 & 10.2 [8.1, 12.3] & 100.0 & 0.42 \\
 & own code, paper's prompt & 0.6 & -- & 2.5 & -- \\
\bottomrule
\end{tabular}
\end{table}

\paragraph{The pre-registered statistics under other protocols (sensitivity, not a re-test).} Replacing a model's
pre-registered run by its run under a second protocol changes ActivityNet's statistics: with Time-R1 under the harness,
3 robust flips (pre-registered: 5), $\tau_b$ 0.71 under mIoU and 0.64 under cIoU, $\rho=-0.40$; with VideoChat-R1, 4
flips, 0.64 and 0.50, $\rho=-0.24$; with both, 2 flips, 0.86 and 0.64, $\rho=-0.05$. Adding MiMo-VL under its own task
as a ninth model on ActivityNet, where its harness run was excluded, gives 7 flips, $\tau_b$ 0.50 and 0.39 and $\rho=-0.53$
($p = 0.075$). On Charades-STA, with Time-R1 and VideoChat-R1 under the harness on both label sets (so every model
shares one protocol), the same check gives 16 robust flips against 13 for the pre-registered pool under this check's own bootstrap draws
(12 in \cref{tab:prereg}), $\tau_b$ 0.11 and
0.64 against 0.16 and 0.82, and $\rho=-0.76$ ($p = 0.008$) against $-0.77$ ($p = 0.007$): the Charades-STA result does
not rest on mixed protocols. Replacing MiMo-VL's harness run by its own task on Charades-STA gives 18 flips, $\tau_b$ $-0.02$ and 0.64 and $\rho=-0.76$
($p = 0.007$). On ActivityNet, then, part of the O--C disagreement in the pre-registered pool comes from the two RL
models' own prompts, which answer with long spans. With each model under its own normal protocol, the RL models' gain
over their base under the harness is 0.3 (95\% interval $-0.6$ to 1.2) and 1.6 (0.6 to 2.5) mIoU on Charades-STA and 18.4
and 13.6 on the 1,001 ActivityNet questions.

\paragraph{A frontier model on the full sets, and the 300-question subsets.} Qwen3-VL-235B (Amazon Bedrock, the 32-frame
protocol of \cref{app:shuffle}) on all 5,196 ActivityNet and 3,679 Charades-STA original-label questions scores 43.5
and 54.7 mIoU, first and third among it and the pool's ten (on Charades-STA 0.07 above Qwen2.5-VL-7B; Qwen3.5-9B, released in 2026, scores 44.5 on ActivityNet),
10.4 (9.1 to 11.7) and 27.8 (26.4 to 29.1) above predicting the
whole video; 99.8 and 100\% of its answers parse. The 300-question subsets of \cref{app:shuffle} have longer ActivityNet
moments than the full set (floor 39.3 against 33.1), which narrows every margin. Post-stratifying them to the full
set's moment-share quintiles recovers the ten open models' full-set margins with a mean absolute error of 1.4 points
(largest 3.1, Time-R1; signed mean $+0.5$; the unweighted subset understates them by about 5; with ten bins 1.6 and 3.6),
and gives Qwen3-VL-235B 9.1 (5.4 to 12.7), close to its full run, Kimi K3.1 9.0 (5.4 to 12.6) and Pegasus 1.5 6.8 (3.2
to 10.3); with ten bins, 9.5, 9.4 and 7.1. The ten checks share the same 300 questions, and the subset's ActivityNet
floor is about three standard deviations above what its design (300 random videos, one question each) gives on average
(34.9), so the shuffle control was rerun on 1,000 uniformly drawn questions (below). Charades-STA's subset matches
the full set (moment share 0.283 against 0.276).

\paragraph{Shuffled frames on 1,000 random questions.} On 1,000 questions drawn uniformly from each original label set
(seed 0), Qwen3-VL-235B with its frames shuffled in time drops from 42.4 to 24.0 mIoU on ActivityNet and from 55.0 to
15.8 on Charades-STA, from 10.3 (7.8 to 12.7) above the whole-video floor to 8.0 below it ($-9.9$ to $-6.3$), and from
27.7 above to 11.5 below. Its margin over the guess therefore needs the frames in order. The same control for the ten
open models (\cref{tab:shuffle1000}; each model's own protocol, as in \cref{tab:charades}) shows the same pattern.
\begin{table}[h]
\centering\small
\caption{\textbf{Frames shuffled in time on 1,000 random questions} (exploratory). mIoU with the frames in order and shuffled, on 1,000 questions drawn uniformly from each benchmark's original labels (seed 0). Whole-video floor on these questions: Charades-STA 27.3, ActivityNet Captions 32.1. Unparsed answers count as misses; MiMo-VL and LLaVA-OneVision parse 92.7\% and 94.5\% of their in-order ActivityNet answers, under the 95\% rule.}
\label{tab:shuffle1000}
\begin{tabular}{lcccc}
\toprule
 & \multicolumn{2}{c}{Charades-STA} & \multicolumn{2}{c}{ActivityNet Captions} \\
Model & in order & shuffled & in order & shuffled \\
\midrule
Qwen2.5-VL-7B & 54.5 & 26.0 & 26.0 & 16.9 \\
Time-R1-7B & 54.8 & 28.4 & 41.4 & 28.9 \\
VideoChat-R1-7B & 56.8 & 29.2 & 38.9 & 24.4 \\
TimeLens-7B & 42.2 & 14.8 & 36.1 & 17.9 \\
MiMo-VL-7B-RL & 36.6 & 14.0 & 26.5 & 12.4 \\
Qwen3-VL-8B & 53.0 & 16.7 & 41.3 & 21.4 \\
TimeLens-8B & 44.0 & 18.4 & 37.9 & 19.7 \\
VideoChat-Flash-7B & 48.3 & 17.8 & 25.7 & 19.2 \\
InternVL3.5-8B & 27.6 & 6.9 & 26.0 & 11.9 \\
LLaVA-OneVision-7B & 8.3 & 5.6 & 11.6 & 10.5 \\
\midrule
Qwen3-VL-235B (frontier) & 55.0 & 15.8 & 42.4 & 24.0 \\
\bottomrule
\end{tabular}
\end{table}

\section{Supporting numbers for the main text}
\label{app:moved}

The main text cites these by reference; they are collected here in the order of its sections.

\paragraph{Published comparisons (\cref{sec:floors}).} Without ReXTime the median share of the comparison-table best is
80.5\%. Within single tables, predicting the whole video on ActivityNet Captions (34.6 on val\_2) is above 11 of 12
video LLMs~\citep{wu2024numberit}, among them HawkEye (32.7), VTimeLLM (30.4) and GPT-4o (23.7), and text kNN scores 36.4;
on NExT-GQA a fixed window is at or above 8 of 9 models on mIoU (not on mIoP); on ReXTime the whole video (37.3 on
validation) is at or above all 14 models reported, though those are scored on the test and mini-test splits; on YouCook2
localisation the grid is above all six video LLMs compared, though not models fine-tuned on YouCook2 (best 36.6
F1~\citep{wu2024dibs}); and on E.T.~Bench the best floor is above 17 of 21 models (commercial ones scored on a
470-question subset).

\paragraph{Re-annotation (\cref{sec:floors}).} On TimeLens's three re-annotated sets the whole-video floors are 18.3 to
20.9 mIoU. Both re-annotations rewrote most queries: only 870 of Charades' 3,363 and 1,317 of ActivityNet's 4,500
TimeLens queries keep an original query's text (\emph{kept} queries). Charades re-timed its kept queries to shorter
moments (27.0\% to 18.5\% of the video) and its new ones are as short (19.1\%); ActivityNet re-timed its kept queries
without shortening them (29.4\% to 30.9\%), and its new ones are much shorter (13.0\%).

\paragraph{Our runs (\cref{sec:protocol}).} The ActivityNet original-label set has 5,196 questions on 1,455 val\_2
videos. Under the TimeLens labels the five models we run under TimeLens's harness reproduce its published scores
within 1.9 mIoU on all three benchmarks; the three run under their own prompts and parsers differ by more than 2.0 on
at least one (VideoChat-R1 on all three, Time-R1 on ActivityNet and QVHighlights, VideoChat-Flash on QVHighlights;
\cref{tab:repro}). The whole-video floor is highest at loose thresholds: R@0.3/0.5/0.7 of 46.0, 19.9 and 11.3 on ActivityNet (on
Charades 34.4, 0.2 and 0.0). The three models below the ActivityNet floor score 24.9 (VideoChat-Flash), 26.2
(Qwen2.5-VL-7B) and 27.5 (InternVL3.5-8B); VideoChat-Flash's median predicted span there is 6.2\,s against 31.1\,s in the
labels. Qwen3.5-9B clears the ActivityNet floor by 11.3. On Charades-STA LLaVA-OneVision scores 8.6 and InternVL3.5 28.9,
between the whole-video floor (27.0) and the train-fitted floor on these questions (30.6). Under the harness Time-R1 and VideoChat-R1
answer with 15 and 17\% of the video instead of 27 and 30\%, and their cIoU moves from 51.7 to 50.5 and from 48.8 to
50.7; under the TimeLens labels both stay 16 to 19 points above the floor; with both under the harness $\tau_b$ rises
from 0.50 to 0.86 (intervals and the other runs in \cref{tab:icmlruns}). MiMo-VL under its own task is $-0.4$ ($-1.7$ to
0.9) from the original-label floor and 20.7 above the TimeLens-label one; TimeChat's single time points are 47\% of its
answers. On the 300 questions per benchmark the open models keep 61 to 82\% of their ActivityNet score when shuffled.

\paragraph{Event boundaries (\cref{sec:gebd}).} The nine-point grid scores 0.737 [0.735, 0.739], 0.027 below DDM-Net.
Of fixed spacings from 0.5 to 2\,s only 1.0 and 1.3\,s beat FlowGEBD. The median gap between human boundaries is
1.38\,s, and against synthetic labels built from each rater's own gaps in shuffled order the nine-point grid scores
0.741. On TAPOS, with one annotator, a boundary every 2\,s, a fixed spacing not fitted on training data, is still above two
published unsupervised methods;
HMDB-GEBD's clips last about 2.6\,s. Best-of-raters and Avg F1 comparisons use paired bootstrap with Holm correction.
At a 2\% tolerance the grid trails DDM-Net by 0.132 instead of 0.027, and the seconds and frames versions of the
evaluation code differ by 0.004 to 0.005 F1 on identical predictions. Under the strict floor-normalised score Temporal
Perceiver scores 0.273 and the nine-point grid $-0.035$, and the score ranks methods as strict F1 does ($\tau = 0.98$; \cref{sec:gebd-norm}).

\paragraph{The pre-registered test (\cref{sec:labels}).} Moments cover 27.6\% and 18.9\% of the video on Charades (O and
C), 33.1\% and 18.3\% on ActivityNet, 21.5\% and 20.9\% on QVHighlights. On Charades predicted share predicts the move
($\rho = -0.77$, $p = 0.007$), cIoU's split-half reliability is 0.96 and 0.91, and all three tests still pass without
VideoChat-R1, the one model whose C score differs from TimeLens's published one by more than 2.0 mIoU (39.3 against
33.7). On ActivityNet $\rho$ = \AnetRho\ ($p$ = \AnetRhoP) and is negative in every leave-one-out pool; $\tau_b$ moves
from \AnetTauMiou\ to \AnetTauCiou, the length-free gain is at most 0.10 in every leave-one-out pool and reaches the
pre-registered 0.15 in 2.3\% of bootstrap draws, and cIoU's split-half reliability is 0.93 and 1.00. QVHighlights'
margin over ActivityNet is \DoseDiff\ against the required 0.3 (0.14 on the same eight models), with \QvhFlips\ robust
flips. On Charades, the 870 kept questions, each model's answers scored under both label sets, rank the ten models
almost independently ($\tau_b$ = 0.20) and agree once length is removed (0.87), and shrinking every original moment to
the TimeLens median length reproduces the TimeLens ranking (0.82); on ActivityNet the kept questions agree more to begin
with (0.64), removing length adds less (0.71), and scores that use no ground-truth length agree only at 0.14 and 0.29.
On Charades, TimeLens-8B and -7B rank sixth and seventh under O and near the top under C, while VideoChat-R1 and Time-R1
do the reverse; the other six models agree ($\tau_b$ 0.73 under mIoU, 1.00 under cIoU).

\section{Scores: definitions and every run}
\label{app:scores}

\paragraph{Floor-normalised mIoU.} \cref{sec:scores} recommends $(\mathrm{mIoU}-f)/(100-f)$ with $f$ the whole-video
floor on the evaluated questions. The whole video needs only the test annotations (\cref{eq:whole}) and exists for
every label set, including re-annotations without a training split; where a training split exists, a train-fitted floor
is higher (\cref{tab:fn-full}: the fixed window or text kNN by a few points, the query-only model by 6 on Charades-STA
and 9 on ActivityNet) and can replace it if the choice is stated. Against the train-fitted window
on our Charades-STA questions (30.6), InternVL3.5 scores $-0.02$ under the original labels. \cref{tab:fn-full} gives
mIoU and the floor-normalised score for every run on Charades-STA and ActivityNet Captions.

\paragraph{Other scales and two diagnostics.} Where a benchmark has a second independent annotation pass, its score
$c$ treated as a model can replace 100, $(\mathrm{mIoU}-f)/(c-f)$, as a held-out rater does for event boundaries
(\cref{app:gebd}). ActivityNet Captions has one: each val\_2 moment overlaps the closest val\_1 moment of its video at
$c$ = 49.7 mIoU, an optimistic estimate matched by time, not by sentence. With the query-only floor (43.2) the room above
the floor is then 6.5 points: the question alone gets 87\% of the way to the second pass. Two length diagnostics built on
Charades rescale (length-calibrated) or remap (convention-matched) each model's predicted lengths without the true
length; they raise agreement between label sets on Charades from 0.16 to 0.73 and 0.91 but leave ActivityNet at 0.50, so
they are diagnostics, not scores. cIoU needs the oracle length and has its own floor (29.1 on Charades). floorcheck
computes all of these from a prediction file and the annotations, with video-bootstrap intervals.

\begin{table}[h]
\centering\small
\caption{\textbf{Every model we ran on Charades-STA and ActivityNet Captions}: mIoU and floor-normalised mIoU (FN) under
the original (O) and TimeLens (C) labels, with $f$ the whole-video floor on the same questions. Unparsed answers
score 0. $^e$fewer than 95\% of answers parse (the benchmark's pair of cells is excluded in \cref{tab:charades}; parse rates in \cref{tab:runs-full}
and \cref{tab:icmlruns}). Train-fitted floors on the same questions: Charades-STA O 30.6 (fixed window), ActivityNet O 35.6 (text kNN); trained query-only model (\cref{app:queryonly}): Charades-STA O 33.4, ActivityNet O 42.2; on C the whole video is the highest.}
\label{tab:fn-full}
\setlength{\tabcolsep}{4pt}
\begin{tabular}{@{}llcccccccc@{}}
\toprule
 & & \multicolumn{4}{c}{Charades-STA} & \multicolumn{4}{c}{ActivityNet Captions} \\
\cmidrule(lr){3-6}\cmidrule(l){7-10}
 & & \multicolumn{2}{c}{O} & \multicolumn{2}{c}{C} & \multicolumn{2}{c}{O} & \multicolumn{2}{c}{C} \\
Model & Protocol & mIoU & FN & mIoU & FN & mIoU & FN & mIoU & FN \\
\midrule
\multicolumn{10}{@{}l}{\emph{Pre-registered pool, one fixed protocol each}} \\
VideoChat-R1-7B$^\ddagger$ & own & 56.2 & 0.401 & 39.3 & 0.252 & 39.7 & 0.098 & 34.5 & 0.199 \\
Time-R1-7B & own & 55.0 & 0.384 & 38.2 & 0.238 & 42.1 & 0.135 & 37.5 & 0.235 \\
Qwen2.5-VL-7B & harness & 54.7 & 0.379 & 39.6 & 0.256 & 26.2 & \textbf{$-$0.103} & 32.5 & 0.174 \\
Qwen3-VL-8B & harness & 53.7 & 0.367 & 48.4 & 0.363 & 41.3 & 0.122 & 47.0 & 0.351 \\
VideoChat-Flash-7B$^\S$ & own & 48.3 & 0.292 & 40.0 & 0.260 & 24.9 & \textbf{$-$0.123} & 25.8 & 0.092 \\
TimeLens-8B$^\dagger$ & harness & 44.2 & 0.236 & 55.4 & 0.450 & 38.9 & 0.087 & 53.0 & 0.425 \\
TimeLens-7B$^\dagger$ & harness & 42.0 & 0.206 & 48.9 & 0.370 & 37.3 & 0.063 & 46.4 & 0.344 \\
MiMo-VL-7B-RL & harness & 36.9 & 0.135 & 38.5 & 0.242 & 27.0$^e$ & \textbf{$-$0.092}$^e$ & 34.7$^e$ & 0.201$^e$ \\
InternVL3.5-8B & harness prompt & 28.9 & 0.026 & 33.5 & 0.180 & 27.5 & \textbf{$-$0.084} & 30.2 & 0.146 \\
LLaVA-OneVision-7B & harness prompt & 8.6 & \textbf{$-$0.252} & 9.7 & \textbf{$-$0.114} & 12.4 & \textbf{$-$0.310} & 10.6$^e$ & \textbf{$-$0.093}$^e$ \\
\midrule
\multicolumn{10}{@{}l}{\emph{Exploratory: a second protocol}} \\
Time-R1-7B & harness & 56.9 & 0.410 & 38.0 & 0.235 & 31.5 & \textbf{$-$0.024} & 34.2 & 0.195 \\
VideoChat-R1-7B$^\ddagger$ & harness & 58.3 & 0.428 & 38.1 & 0.237 & 33.4 & 0.004 & 35.3 & 0.208 \\
Qwen2.5-VL-7B & Time-R1's & 42.9$^e$ & 0.218$^e$ & -- & -- & 31.9$^e$ & \textbf{$-$0.018}$^e$ & 30.5$^e$ & 0.150$^e$ \\
InternVL3.5-8B & Time-R1's prompt & -- & -- & -- & -- & 27.8 & \textbf{$-$0.080} & -- & -- \\
\midrule
\multicolumn{10}{@{}l}{\emph{Exploratory: the authors' own code}} \\
MiMo-VL-7B-RL & own code & 49.4 & 0.308 & 45.1 & 0.323 & 32.7 & \textbf{$-$0.007} & 39.0 & 0.253 \\
TRACE$^\S$ & own code & 34.1 & 0.097 & 27.1 & 0.101 & 37.7 & 0.068 & 32.6 & 0.175 \\
Grounded-VideoLLM & own code & 45.9 & 0.260 & 31.0 & 0.149 & 43.9 & 0.161 & 34.2 & 0.195 \\
TimeChat$^\S$ & own code & 33.2 & 0.086 & 22.3$^e$ & 0.042$^e$ & 9.0$^e$ & \textbf{$-$0.360}$^e$ & 6.6$^e$ & \textbf{$-$0.143}$^e$ \\
\midrule
\multicolumn{10}{@{}l}{\emph{Exploratory: released in 2026, and a frontier model}} \\
Qwen3.5-9B & harness & 61.5 & 0.473 & 47.4 & 0.352 & 44.5 & 0.170 & 50.8 & 0.398 \\
Gemma-4-12B & harness & 28.5 & 0.021 & 32.3 & 0.166 & 29.5 & \textbf{$-$0.054} & 33.3 & 0.184 \\
Qwen3-VL-235B & 32 frames & 54.7 & 0.380 & -- & -- & 43.5 & 0.155 & -- & -- \\
\midrule
Whole video ($f$) & & 27.0 & 0 & 18.9 & 0 & 33.1 & 0 & 18.3 & 0 \\
\bottomrule
\end{tabular}
\end{table}

\section{Event boundaries: details}
\label{app:gebd}

Generic event boundary detection (GEBD)~\citep{shou2021gebd} asks for the moments where one event ends and the next
begins. On Kinetics-GEBD~\citep{shou2021gebd,kay2017kinetics}, each clip of about 10\,s is annotated by about five
raters. The official score is F1 at a relative distance (Rel.Dis) of 0.05: a predicted boundary counts if it lies
within 5\% of the clip's duration of an unmatched human boundary, so about $\pm$0.5\,s on a typical clip, and each
clip is scored against whichever rater it matches best. Methods also report Avg F1, the mean over Rel.Dis 0.05 to
0.5. We use a port of the official challenge code, with ground truth rebuilt by the official preparation scripts;
it reproduces DDM-Net's~\citep{tang2022ddm} published 0.764 from its released predictions and Temporal
Perceiver's~\citep{tan2023temporalperceiver} 0.748 from its released checkpoint, both exactly.

\subsection{A no-video floor}
\label{sec:gebd-floor}

Our content-free baselines read only each clip's duration. \emph{Evenly spaced} places $N$ boundaries at equal
intervals; \emph{grid} places one every $k$ seconds; \emph{random} places the same number at random positions, as a
control. $N$ and $k$ are chosen on the training split and scored on the 18,465 eligible validation clips.
Figure~\ref{fig:gebd-clip} shows why a grid does well: at the official tolerance each grid
point covers a window of $\pm$5\% of the clip, and these windows tile it.

Nine evenly spaced boundaries score F1@0.05 0.737 [0.735, 0.739], and a boundary every second scores 0.726, while
boundaries at random positions, their number chosen on train, score 0.546 (Table~\ref{tab:gebd-board}). The tuned floor is
above every unsupervised method we found published before November 2026, including FlowGEBD~\citep{gothe2024flowgebd} (0.713)
and UBoCo~\citep{kang2022uboco} (0.703), and only 0.008 below the newest, an LVLM-based method~\citep{lvlmgebd2026}
(0.745). Supervised methods clear it: DDM-Net by 0.027, and the strongest released model, with a CSN backbone, by
0.084 (0.821 under the official code). The untuned grid is fragile: over spacings from 0.5 to 2\,s it beats FlowGEBD only at 1.0 and 1.3\,s
(F1 from 0.489 at 0.5\,s to 0.726 at 1\,s), so we treat the train-tuned baseline as the floor.

\begin{table}[t]
\centering\small
\caption{Kinetics-GEBD validation, official protocol. No-video rows read only the clip duration; their parameters
are chosen on train. R: re-scored by us from released predictions or checkpoints. Other rows as published.}
\label{tab:gebd-board}
\resizebox{0.72\textwidth}{!}{\begin{tabular}{llcc}
\toprule
& Method & F1@0.05 & Avg F1 \\
\midrule
\multirow{4}{*}{No video} & Random positions (count chosen on train) & 0.546 & -- \\
& Grid, every 1.0\,s & 0.726 & 0.781 \\
& 9 evenly spaced & \textbf{0.737} & 0.781 \\
& Grid, every 1.5\,s (tuned for Avg F1) & 0.688 & \textbf{0.873} \\
\midrule
\multirow{4}{*}{Unsupervised} & CoSeg~\citep{wang2021coseg}
  & 0.656 & 0.782 \\
& UBoCo~\citep{kang2022uboco} & 0.703 & 0.867 \\
& FlowGEBD~\citep{gothe2024flowgebd} & 0.713 & 0.845 \\
& LVLM (Nov 2026)~\citep{lvlmgebd2026} & 0.745 & 0.865 \\
\midrule
\multirow{7}{*}{Supervised} & Temporal Perceiver~\citep{tan2023temporalperceiver} (R) & 0.748 & 0.860 \\
& DDM-Net~\citep{tang2022ddm} (R) & 0.764 & 0.873 \\
& BasicGEBD, as published~\citep{zheng2024efficientgebd} & 0.768 & 0.866 \\
& BasicGEBD, CSN backbone, released (R) & 0.821 & 0.902 \\
& EfficientGEBD~\citep{zheng2024efficientgebd} & 0.783 & 0.883 \\
& DiffGEBD~\citep{hwang2025diffgebd} & 0.784 & 0.875 \\
& DyBDet~\citep{zheng2024dybdet} & 0.796 & 0.890 \\
\bottomrule
\end{tabular}}
\end{table}

\paragraph{Why the floor is high.} Three properties of the protocol combine. The tolerance is wide relative to the
spacing of human boundaries: 93.9\% of ground-truth boundaries lie within Rel.Dis 0.05 of a 1\,s grid point, with a
median gap of 1.38\,s between consecutive boundaries on clips of median length 10.0\,s. Best-of-raters scoring
rewards a regular grid, because some rater usually annotated at a similar density: scored against the first rater
only, the grid gets 0.585, rising to 0.726 against the best of five. And human annotations are themselves evenly
spread. Scoring the grid against annotations whose boundaries are moved to random positions within each clip (counts kept)
lowers it from 0.726 to 0.630, so about 0.63 comes
from tolerance and density alone and about 0.10 from that regularity.

The floor follows from spacing alone. If every rater's boundaries are replaced by their own gaps in shuffled
order, a pure spacing model of the annotations, the no-video baseline scores about the same (within 0.03) against these synthetic
labels as against the real ones: 0.741 vs 0.737 on Kinetics-GEBD, 0.569 vs 0.539 on HMDB-GEBD (HMDB51 clips~\citep{kuehne2011hmdb} annotated in the GEBD release~\citep{shou2021gebd}),
and 0.338 vs 0.339 on TAPOS~\citep{shao2020tapos}. Against uniformly random labels with the same counts the nine-point grid drops (from 0.737 to
0.641 on Kinetics-GEBD; the 1\,s grid above, from 0.726 to 0.630), so what matters is how evenly humans space their boundaries, not where they put them. The effect is weaker where clips are shorter or
raters fewer: on HMDB-GEBD (median clip 2.6\,s) the best floor is 0.539 against 0.779 for a held-out human, and on
TAPOS, with one annotator, a boundary every 2\,s (a fixed spacing, not fitted on training data; the train-fitted
evenly spaced floor scores 0.339) scores 0.387, above FlowGEBD (0.375) and PA (0.360) but below the
supervised methods.

\subsection{The official metric compresses progress}
\label{sec:gebd-metric}

A high floor need not hide progress if the metric spreads methods out above it. Here it does not.

\begin{figure}[t]
\centering
\includegraphics[width=0.62\textwidth]{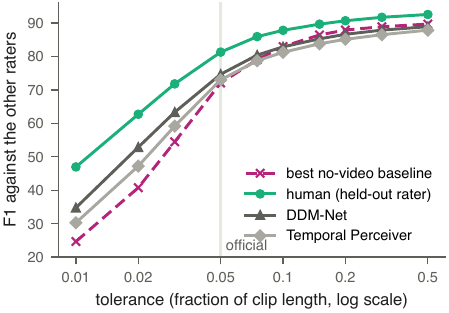}
\caption{F1 against the other raters across tolerances on Kinetics-GEBD. The no-video line is the best content-free
configuration at each tolerance. Methods separate from it only below the official tolerance (0.05).}
\label{fig:gebd-tol}
\end{figure}

\paragraph{Tolerance and rater matching.} Figure~\ref{fig:gebd-tol} and Table~\ref{tab:gebd-scoring} score DDM-Net and the no-video floor under
four variants of the same matching rule. Under the official score DDM-Net leads by 0.027. Averaging over raters
instead of taking the best leaves a lead of 0.005, even with DDM-Net's threshold re-tuned on validation in its
favour; at the stricter Rel.Dis 0.02 the lead grows to 0.132. Snapping helps only at the strict
tolerance: moving each grid point to the nearest visual change lowers official F1 from 0.721 to 0.685 but raises
F1@0.02 from 0.404 to 0.464 (931 clips; a random shift of the same size gives 0.656 and 0.390).

\begin{table}[t]
\centering\small
\caption{DDM-Net against the no-video floor (9 evenly spaced) under variants of the GEBD score. Brackets: 95\%
bootstrap intervals over videos.}
\label{tab:gebd-scoring}
\resizebox{0.72\textwidth}{!}{\begin{tabular}{lccc}
\toprule
Score & DDM-Net & No video & Gap \\
\midrule
Official F1@0.05 (best of raters) & 0.764 [0.762, 0.767] & 0.737 [0.735, 0.739] & +0.027 \\
F1@0.05, mean over raters & 0.605 & 0.600 & +0.005 \\
F1@0.02, best of raters & 0.552 & 0.420 & +0.132 \\
F1@0.02, mean over raters & 0.355 & 0.250 & +0.105 \\
\bottomrule
\end{tabular}}
\end{table}

\begin{figure}[t]
\centering
\includegraphics[width=\textwidth]{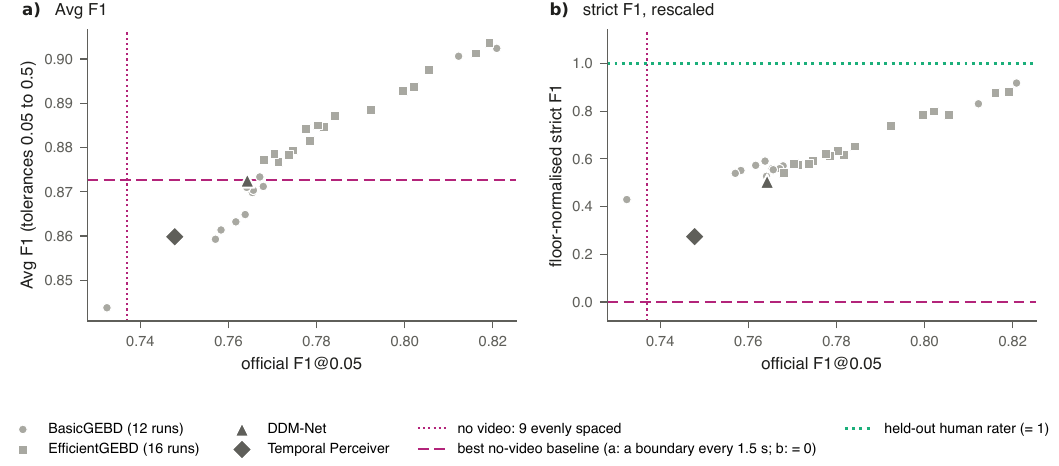}
\caption{\textbf{GEBD metrics against a timer.} The 28 runs released by the EfficientGEBD authors, with DDM-Net and
Temporal Perceiver, re-scored by us. (a) Avg F1 against official F1@0.05: a boundary every 1.5\,s (dashed) ties
DDM-Net; seven runs are significantly below it, two nominally below and one indistinguishable (paired video bootstrap,
10,000 draws, Holm over 28). (b) Strict F1
(tolerances 1--3\%) rescaled so the no-video floor is 0 and a held-out rater is 1 (green). Dotted vertical line: nine
evenly spaced boundaries on official F1.}
\label{fig:gebd28}
\end{figure}

\paragraph{Avg F1 rewards a timer.} Avg F1 adds loose tolerances, where a dense grid matches almost everything. A
boundary every 1.5\,s, chosen on train to maximise Avg F1, scores 0.873 [0.871, 0.874], tying DDM-Net (0.873
[0.871, 0.874]) and above Temporal Perceiver (0.860) and the newest unsupervised method (0.865). We re-scored the 28
runs the EfficientGEBD authors released (BasicGEBD and EfficientGEBD with ResNet-18 to 152 and CSN backbones). With
10,000 paired bootstrap draws and Holm correction over the 28, seven are significantly below the timer on Avg F1, two more
are below it in 96 to 97\% of draws but not after correction, and one is indistinguishable from it; all ten are BasicGEBD configurations with ResNet backbones (Figure~\ref{fig:gebd28}).
The 30 re-scored models (these 28, DDM-Net and Temporal Perceiver) are well separated from one another under the
official score (413 of 435 pairs), so the problem is not noise but a metric on which a content-free predictor reaches
the range of published methods.

\paragraph{Two versions of the evaluation code.} GEBD codebases ship two implementations of the same metric. One
measures tolerance in seconds (the LOVEU challenge code, DDM-Net, Temporal Perceiver, LCVS); the other in frame
indices (the official repository's notebook, SC-Transformer, DiffGEBD, EfficientGEBD and BasicGEBD). On identical
predictions the frame version is 0.004 to 0.005 higher for every one of the 28 runs, for example 0.8249 against
0.8209 for the best CSN model, with identical ground truth. Published comparison tables may mix the two, and the
difference is larger than some recent margins between methods (0.001 between DiffGEBD and EfficientGEBD, whose
repositories both ship the frame version).
We can only verify which code each repository ships, not which produced every published number.

\subsection{A floor-normalised strict score}
\label{sec:gebd-norm}

We recommend reporting, next to the official number, a score that puts the floor at 0 and a human at 1:
\[
  S_\tau = \frac{F1_\tau - F1_\tau^{\text{floor}}}{F1_\tau^{\text{human}} - F1_\tau^{\text{floor}}},
\]
averaged over the strict tolerances $\tau \in \{0.01, 0.02, 0.03\}$, where methods separate from the floor. The
human reference holds out one rater per clip and scores it against the rest; every method is scored against the
same remaining raters. The floor is the best no-video baseline chosen on train for each tolerance (12 evenly spaced
boundaries). The best released model (BasicGEBD, CSN) scores 0.918 [0.904, 0.932], DDM-Net 0.505 [0.492, 0.518],
Temporal Perceiver 0.273 [0.261, 0.284], and nine evenly spaced boundaries $-0.035$. We found no way to game the score
without the video: no-video strategies tuned on train to maximise it all land below zero on validation (phased grid
$-0.18$, jittered spacing $-0.24$, learned prior positions $-0.81$, random $-1.29$). Its ranking agrees closely with
plain F1@0.02 (Kendall's $\tau = 0.98$ over the re-scored methods), so it is strict F1 rescaled to be comparable
across datasets, not a new ranking. \texttt{floorcheck} computes it with bootstrap intervals.

\begin{thebibliography}{102}
\providecommand{\natexlab}[1]{#1}
\providecommand{\url}[1]{\texttt{#1}}
\expandafter\ifx\csname urlstyle\endcsname\relax
  \providecommand{\doi}[1]{doi: #1}\else
  \providecommand{\doi}{doi: \begingroup \urlstyle{rm}\Url}\fi

\bibitem[Agrawal et~al.(2018)Agrawal, Batra, Parikh, and
  Kembhavi]{agrawal2018dontjust}
Agrawal, A., Batra, D., Parikh, D., and Kembhavi, A.
\newblock {Don't Just Assume; Look and Answer: Overcoming Priors for Visual
  Question Answering}.
\newblock In \emph{Proceedings of the IEEE Conference on Computer Vision and
  Pattern Recognition (CVPR)}, pp.\  4971--4980, 2018.

\bibitem[{Amazon AGI}(2025)]{amazon2025nova}
{Amazon AGI}.
\newblock {The Amazon Nova Family of Models: Technical Report and Model Card}.
\newblock \emph{arXiv preprint arXiv:2506.12103}, 2025.

\bibitem[Bai et~al.(2025{\natexlab{a}})Bai, Cai, Chen, Chen, Chen, Cheng,
  et~al.]{bai2025qwen3vl}
Bai, S., Cai, Y., Chen, R., Chen, K., Chen, X., Cheng, Z., et~al.
\newblock {Qwen3-VL Technical Report}.
\newblock \emph{arXiv preprint arXiv:2511.21631}, 2025{\natexlab{a}}.

\bibitem[Bai et~al.(2025{\natexlab{b}})Bai, Chen, Liu, Wang, Ge, Song, Dang,
  Wang, Wang, Tang, Zhong, Zhu, Yang, Li, Wan, Wang, Ding, Fu, Xu, Ye, Zhang,
  Xie, Cheng, Zhang, Yang, Xu, and Lin]{bai2025qwen25vl}
Bai, S., Chen, K., Liu, X., Wang, J., Ge, W., Song, S., Dang, K., Wang, P.,
  Wang, S., Tang, J., Zhong, H., Zhu, Y., Yang, M., Li, Z., Wan, J., Wang, P.,
  Ding, W., Fu, Z., Xu, Y., Ye, J., Zhang, X., Xie, T., Cheng, Z., Zhang, H.,
  Yang, Z., Xu, H., and Lin, J.
\newblock {Qwen2.5-VL Technical Report}.
\newblock \emph{arXiv preprint arXiv:2502.13923}, 2025{\natexlab{b}}.

\bibitem[Beyer et~al.(2020)Beyer, H{\'e}naff, Kolesnikov, Zhai, and van~den
  Oord]{beyer2020imagenet}
Beyer, L., H{\'e}naff, O.~J., Kolesnikov, A., Zhai, X., and van~den Oord, A.
\newblock {Are we done with ImageNet?}
\newblock \emph{arXiv preprint arXiv:2006.07159}, 2020.

\bibitem[Buch et~al.(2022)Buch, Eyzaguirre, Gaidon, Wu, Fei-Fei, and
  Niebles]{buch2022revisiting}
Buch, S., Eyzaguirre, C., Gaidon, A., Wu, J., Fei-Fei, L., and Niebles, J.~C.
\newblock {Revisiting the ``Video'' in Video-Language Understanding}.
\newblock In \emph{Proceedings of the IEEE/CVF Conference on Computer Vision
  and Pattern Recognition (CVPR)}, 2022.

\bibitem[Cai et~al.(2024)Cai, Tan, Zhang, Zou, Zhang, Yao, Zhu, Gu, Zhong,
  Shang, Dou, Park, Gao, Lee, and Yang]{temporalbench2024}
Cai, M., Tan, R., Zhang, J., Zou, B., Zhang, K., Yao, F., Zhu, F., Gu, J.,
  Zhong, Y., Shang, Y., Dou, Y., Park, J., Gao, J., Lee, Y.~J., and Yang, J.
\newblock {TemporalBench: Benchmarking Fine-grained Temporal Understanding for
  Multimodal Video Models}.
\newblock \emph{arXiv preprint arXiv:2410.10818}, 2024.

\bibitem[Chen et~al.(2024{\natexlab{a}})Chen, Liao, Lin, Yu, Chen, and
  Wang]{chen2024rextime}
Chen, J.-J., Liao, Y.-C., Lin, H.-C., Yu, Y.-C., Chen, Y.-C., and Wang,
  Y.-C.~F.
\newblock {ReXTime: A Benchmark Suite for Reasoning-Across-Time in Videos}.
\newblock In \emph{Advances in Neural Information Processing Systems (NeurIPS),
  Datasets and Benchmarks Track}, 2024{\natexlab{a}}.

\bibitem[Chen et~al.(2026)Chen, Xiao, and Yang]{chen2026lover}
Chen, K., Xiao, J., and Yang, X.
\newblock {Long-to-Short Video Evidence Reasoning for Grounded Question
  Answering}.
\newblock In \emph{Proceedings of the Conference on Empirical Methods in
  Natural Language Processing (EMNLP)}, pp.\  5752--5766, 2026.

\bibitem[Chen et~al.(2024{\natexlab{b}})Chen, Li, Dong, Zhang, Zang, Chen,
  Duan, Wang, Qiao, Lin, and Zhao]{chen2024mmstar}
Chen, L., Li, J., Dong, X., Zhang, P., Zang, Y., Chen, Z., Duan, H., Wang, J.,
  Qiao, Y., Lin, D., and Zhao, F.
\newblock {Are We on the Right Way for Evaluating Large Vision-Language
  Models?}
\newblock In \emph{Advances in Neural Information Processing Systems
  (NeurIPS)}, 2024{\natexlab{b}}.

\bibitem[Cheng et~al.(2025)Cheng, Hu, Liu, Si, Li, and Gong]{cheng2025vstar}
Cheng, Z., Hu, J., Liu, Z., Si, C., Li, W., and Gong, S.
\newblock {V-STaR: Benchmarking Video-LLMs on Video Spatio-Temporal Reasoning}.
\newblock \emph{arXiv preprint arXiv:2503.11495}, 2025.

\bibitem[Cohen(1960)]{cohen1960kappa}
Cohen, J.
\newblock {A Coefficient of Agreement for Nominal Scales}.
\newblock \emph{Educational and Psychological Measurement}, 20\penalty0
  (1):\penalty0 37--46, 1960.

\bibitem[Cores et~al.(2024)Cores, Dorkenwald, Mucientes, Snoek, and
  Asano]{tvbench2024}
Cores, D., Dorkenwald, M., Mucientes, M., Snoek, C. G.~M., and Asano, Y.~M.
\newblock {Lost in Time: A New Temporal Benchmark for VideoLLMs}.
\newblock \emph{arXiv preprint arXiv:2410.07752}, 2024.

\bibitem[Dehghani et~al.(2021)Dehghani, Tay, Gritsenko, Zhao, Houlsby, Diaz,
  Metzler, and Vinyals]{dehghani2021lottery}
Dehghani, M., Tay, Y., Gritsenko, A.~A., Zhao, Z., Houlsby, N., Diaz, F.,
  Metzler, D., and Vinyals, O.
\newblock {The Benchmark Lottery}.
\newblock \emph{arXiv preprint arXiv:2107.07002}, 2021.

\bibitem[Feng et~al.(2025)Feng, Lai, Li, Wang, Wang, Huang, and
  Cao]{breakingdown2025}
Feng, B., Lai, Z., Li, S., Wang, Z., Wang, S., Huang, P., and Cao, M.
\newblock {Breaking Down Video LLM Benchmarks: Knowledge, Spatial Perception,
  or True Temporal Understanding?}
\newblock \emph{arXiv preprint arXiv:2505.14321}, 2025.

\bibitem[Fujita et~al.(2020)Fujita, Hirao, Kamigaito, Okumura, and
  Nagata]{fujita2020soda}
Fujita, S., Hirao, T., Kamigaito, H., Okumura, M., and Nagata, M.
\newblock {SODA: Story Oriented Dense Video Captioning Evaluation Framework}.
\newblock In \emph{European Conference on Computer Vision (ECCV)}, 2020.

\bibitem[Gao et~al.(2017)Gao, Sun, Yang, and Nevatia]{gao2017tall}
Gao, J., Sun, C., Yang, Z., and Nevatia, R.
\newblock {TALL: Temporal Activity Localization via Language Query}.
\newblock In \emph{Proceedings of the IEEE International Conference on Computer
  Vision (ICCV)}, 2017.

\bibitem[{Gemma Team}(2026)]{gemma2026gemma4}
{Gemma Team}.
\newblock {Gemma 4 Technical Report}.
\newblock \emph{arXiv preprint arXiv:2607.02770}, 2026.

\bibitem[Gothe et~al.(2024)Gothe, Agarwal, Ghosh, Vachhani, Kashyap, and
  Raja]{gothe2024flowgebd}
Gothe, S.~V., Agarwal, V., Ghosh, S., Vachhani, J.~R., Kashyap, P., and Raja,
  B. R.~K.
\newblock {What's in the Flow? Exploiting Temporal Motion Cues for Unsupervised
  Generic Event Boundary Detection}.
\newblock In \emph{Proceedings of the IEEE/CVF Winter Conference on
  Applications of Computer Vision (WACV)}, 2024.

\bibitem[Goyal et~al.(2017)Goyal, Khot, Summers-Stay, Batra, and
  Parikh]{goyal2017vqav2}
Goyal, Y., Khot, T., Summers-Stay, D., Batra, D., and Parikh, D.
\newblock {Making the V in VQA Matter: Elevating the Role of Image
  Understanding in Visual Question Answering}.
\newblock In \emph{Proceedings of the IEEE Conference on Computer Vision and
  Pattern Recognition (CVPR)}, pp.\  6904--6913, 2017.

\bibitem[Grauman et~al.(2022)Grauman, Westbury, Byrne, Chavis, Furnari,
  Girdhar, Hamburger, Jiang, Liu, Liu, Martin, Nagarajan, Radosavovic,
  Ramakrishnan, Ryan, Sharma, Wray, Xu, Xu, Zhao, Bansal, Batra, Cartillier,
  Crane, Do, Doulaty, Erapalli, Feichtenhofer, Fragomeni, Fu, Gebreselasie,
  Gonzalez, Hillis, Huang, Huang, Jia, Khoo, Kolar, Kottur, Kumar, Landini, Li,
  Li, Li, Mangalam, Modhugu, Munro, Murrell, Nishiyasu, Price, Puentes,
  Ramazanova, Sari, Somasundaram, Southerland, Sugano, Tao, Vo, Wang, Wu, Yagi,
  Zhao, Zhu, Arbelaez, Crandall, Damen, Farinella, Fuegen, Ghanem, Ithapu,
  Jawahar, Joo, Kitani, Li, Newcombe, Oliva, Park, Rehg, Sato, Shi, Shou,
  Torralba, Torresani, Yan, and Malik]{grauman2022ego4d}
Grauman, K., Westbury, A., Byrne, E., Chavis, Z., Furnari, A., Girdhar, R.,
  Hamburger, J., Jiang, H., Liu, M., Liu, X., Martin, M., Nagarajan, T.,
  Radosavovic, I., Ramakrishnan, S.~K., Ryan, F., Sharma, J., Wray, M., Xu, M.,
  Xu, E.~Z., Zhao, C., Bansal, S., Batra, D., Cartillier, V., Crane, S., Do,
  T., Doulaty, M., Erapalli, A., Feichtenhofer, C., Fragomeni, A., Fu, Q.,
  Gebreselasie, A., Gonzalez, C., Hillis, J., Huang, X., Huang, Y., Jia, W.,
  Khoo, W., Kolar, J., Kottur, S., Kumar, A., Landini, F., Li, C., Li, Y., Li,
  Z., Mangalam, K., Modhugu, R., Munro, J., Murrell, T., Nishiyasu, T., Price,
  W., Puentes, P.~R., Ramazanova, M., Sari, L., Somasundaram, K., Southerland,
  A., Sugano, Y., Tao, R., Vo, M., Wang, Y., Wu, X., Yagi, T., Zhao, Z., Zhu,
  Y., Arbelaez, P., Crandall, D., Damen, D., Farinella, G.~M., Fuegen, C.,
  Ghanem, B., Ithapu, V.~K., Jawahar, C.~V., Joo, H., Kitani, K., Li, H.,
  Newcombe, R., Oliva, A., Park, H.~S., Rehg, J.~M., Sato, Y., Shi, J., Shou,
  M.~Z., Torralba, A., Torresani, L., Yan, M., and Malik, J.
\newblock {Ego4D: Around the World in 3,000 Hours of Egocentric Video}.
\newblock In \emph{Proceedings of the IEEE/CVF Conference on Computer Vision
  and Pattern Recognition (CVPR)}, 2022.

\bibitem[Guo et~al.(2026)Guo, Mo, Nie, Ma, Xu, and Long]{guo2026tar}
Guo, C., Mo, X., Nie, Y., Ma, F., Xu, X., and Long, C.
\newblock {TAR: Temporal Anchor-Constrained Reasoning for Video Temporal
  Grounding}.
\newblock In \emph{Proceedings of the European Conference on Computer Vision
  (ECCV)}, 2026.
\newblock arXiv:2508.07683.

\bibitem[Guo et~al.(2025{\natexlab{a}})Guo, Liu, Li, Cheng, Tang, Sui, Liu,
  Chen, and Zhao]{guo2024vtgllm}
Guo, Y., Liu, J., Li, M., Cheng, D., Tang, X., Sui, D., Liu, Q., Chen, X., and
  Zhao, K.
\newblock {VTG-LLM: Integrating Timestamp Knowledge into Video LLMs for
  Enhanced Video Temporal Grounding}.
\newblock In \emph{Proceedings of the AAAI Conference on Artificial
  Intelligence}, 2025{\natexlab{a}}.

\bibitem[Guo et~al.(2025{\natexlab{b}})Guo, Liu, Li, Liu, Chen, and
  Tang]{guo2024trace}
Guo, Y., Liu, J., Li, M., Liu, Q., Chen, X., and Tang, X.
\newblock {TRACE: Temporal Grounding Video LLM via Causal Event Modeling}.
\newblock In \emph{International Conference on Learning Representations
  (ICLR)}, 2025{\natexlab{b}}.

\bibitem[Gururangan et~al.(2018)Gururangan, Swayamdipta, Levy, Schwartz,
  Bowman, and Smith]{gururangan2018artifacts}
Gururangan, S., Swayamdipta, S., Levy, O., Schwartz, R., Bowman, S.~R., and
  Smith, N.~A.
\newblock {Annotation Artifacts in Natural Language Inference Data}.
\newblock In \emph{Proceedings of the Conference of the North American Chapter
  of the Association for Computational Linguistics (NAACL)}, pp.\  107--112,
  2018.

\bibitem[Han et~al.(2026)Han, Ahn, Kim, and Choi]{han2026slotvtg}
Han, J., Ahn, G., Kim, Y., and Choi, J.
\newblock {SlotVTG: Object-Centric Adapter for Generalizable Video Temporal
  Grounding}.
\newblock \emph{arXiv preprint arXiv:2603.25733}, 2026.

\bibitem[Hao et~al.(2022)Hao, Sun, Ren, Wang, Qi, and Liao]{hao2022shuffling}
Hao, J., Sun, H., Ren, P., Wang, J., Qi, Q., and Liao, J.
\newblock {Can Shuffling Video Benefit Temporal Bias Problem: A Novel Training
  Framework for Temporal Grounding}.
\newblock In \emph{Proceedings of the European Conference on Computer Vision
  (ECCV)}, 2022.

\bibitem[Hendricks et~al.(2017)Hendricks, Wang, Shechtman, Sivic, Darrell, and
  Russell]{hendricks2017localizing}
Hendricks, L.~A., Wang, O., Shechtman, E., Sivic, J., Darrell, T., and Russell,
  B.
\newblock {Localizing Moments in Video with Natural Language}.
\newblock In \emph{Proceedings of the IEEE International Conference on Computer
  Vision (ICCV)}, 2017.

\bibitem[Huang et~al.(2024{\natexlab{a}})Huang, Wang, Chen, Song, and
  Zhu]{huang2024vtimellm}
Huang, B., Wang, X., Chen, H., Song, Z., and Zhu, W.
\newblock {VTimeLLM: Empower LLM to Grasp Video Moments}.
\newblock In \emph{Proceedings of the IEEE/CVF Conference on Computer Vision
  and Pattern Recognition (CVPR)}, 2024{\natexlab{a}}.

\bibitem[Huang et~al.(2018)Huang, Ramanathan, Mahajan, Torresani, Paluri,
  Fei-Fei, and Niebles]{huang2018whatmakes}
Huang, D.-A., Ramanathan, V., Mahajan, D., Torresani, L., Paluri, M., Fei-Fei,
  L., and Niebles, J.~C.
\newblock {What Makes a Video a Video: Analyzing Temporal Information in Video
  Understanding Models and Datasets}.
\newblock In \emph{Proceedings of the IEEE Conference on Computer Vision and
  Pattern Recognition (CVPR)}, 2018.

\bibitem[Huang et~al.(2024{\natexlab{b}})Huang, Liao, Radhakrishnan, Yin,
  Molchanov, Yu, and Kautz]{huang2024lita}
Huang, D.-A., Liao, S., Radhakrishnan, S., Yin, H., Molchanov, P., Yu, Z., and
  Kautz, J.
\newblock {LITA: Language Instructed Temporal-Localization Assistant}.
\newblock In \emph{Proceedings of the European Conference on Computer Vision
  (ECCV)}, pp.\  202--218, 2024{\natexlab{b}}.

\bibitem[Hwang et~al.(2025)Hwang, Gong, Kim, and Cho]{hwang2025diffgebd}
Hwang, J., Gong, D., Kim, M., and Cho, M.
\newblock {Generic Event Boundary Detection via Denoising Diffusion}.
\newblock In \emph{Proceedings of the IEEE/CVF International Conference on
  Computer Vision (ICCV)}, 2025.

\bibitem[Jin et~al.(2026)Jin, Zhao, Tao, Huang, and Luo]{evidence2026}
Jin, Z., Zhao, S., Tao, H., Huang, C., and Luo, L.
\newblock {Accuracy Is Not Evidence: Measuring and Training Evidence Dependence
  in Video Temporal Grounding}.
\newblock \emph{arXiv preprint arXiv:2611.30320}, 2026.

\bibitem[Jung et~al.(2026)Jung, Zhang, and Torresani]{jung2026evoground}
Jung, M., Zhang, B.-T., and Torresani, L.
\newblock {EvoGround: Self-Evolving Video Agents for Video Temporal Grounding}.
\newblock In \emph{Advances in Neural Information Processing Systems
  (NeurIPS)}, 2026.
\newblock arXiv:2605.13803.

\bibitem[Kang et~al.(2022)Kang, Kim, Kim, and Kim]{kang2022uboco}
Kang, H., Kim, J., Kim, T., and Kim, S.~J.
\newblock {UBoCo : Unsupervised Boundary Contrastive Learning for Generic Event
  Boundary Detection}.
\newblock In \emph{Proceedings of the IEEE/CVF Conference on Computer Vision
  and Pattern Recognition (CVPR)}, 2022.

\bibitem[Kang et~al.(2026)Kang, Lee, Song, Jung, Cho, and Lee]{lvlmgebd2026}
Kang, H., Lee, J., Song, Y., Jung, W., Cho, J., and Lee, J.
\newblock {Can an LVLM Perceive Event Boundaries Like a Human?}
\newblock \emph{arXiv preprint arXiv:2611.16452}, 2026.

\bibitem[Kay et~al.(2017)Kay, Carreira, Simonyan, Zhang, Hillier,
  Vijayanarasimhan, Viola, Green, Back, Natsev, Suleyman, and
  Zisserman]{kay2017kinetics}
Kay, W., Carreira, J., Simonyan, K., Zhang, B., Hillier, C., Vijayanarasimhan,
  S., Viola, F., Green, T., Back, T., Natsev, P., Suleyman, M., and Zisserman,
  A.
\newblock {The Kinetics Human Action Video Dataset}.
\newblock \emph{arXiv preprint arXiv:1705.06950}, 2017.

\bibitem[Kim et~al.(2026)Kim, Hong, Choi, Nam, Oh, Byeon, Kim, Lee, Jeong, Cho,
  Kim, Kang, and Jeong]{twelvelabs2026pegasus15}
Kim, D., Hong, S., Choi, S., Nam, J., Oh, W., Byeon, M., Kim, S., Lee, K.,
  Jeong, H.~W., Cho, H., Kim, M., Kang, K., and Jeong, H.
\newblock {Building Pegasus 1.5: From Clip-Based QA to Time-Based Metadata}.
\newblock \url{https://www.twelvelabs.io/research/introducing-pegasus-1-5},
  2026.
\newblock Accessed December 2026.

\bibitem[Kim et~al.(2022)Kim, Choi, Choi, Lee, and Yoon]{kim2022tsad}
Kim, S., Choi, K., Choi, H.-S., Lee, B., and Yoon, S.
\newblock {Towards a Rigorous Evaluation of Time-series Anomaly Detection}.
\newblock In \emph{Proceedings of the AAAI Conference on Artificial
  Intelligence}, pp.\  7194--7201, 2022.

\bibitem[{Kimi Team}(2026)]{kimi2026k3}
{Kimi Team}.
\newblock {Kimi K3: Open Frontier Intelligence}.
\newblock \emph{arXiv preprint arXiv:2607.24653}, 2026.

\bibitem[Krishna et~al.(2017)Krishna, Hata, Ren, Fei-Fei, and
  Niebles]{krishna2017densecap}
Krishna, R., Hata, K., Ren, F., Fei-Fei, L., and Niebles, J.~C.
\newblock {Dense-Captioning Events in Videos}.
\newblock In \emph{Proceedings of the IEEE International Conference on Computer
  Vision (ICCV)}, 2017.

\bibitem[Kuehne et~al.(2011)Kuehne, Jhuang, Garrote, Poggio, and
  Serre]{kuehne2011hmdb}
Kuehne, H., Jhuang, H., Garrote, E., Poggio, T., and Serre, T.
\newblock {HMDB: A Large Video Database for Human Motion Recognition}.
\newblock In \emph{Proceedings of the IEEE International Conference on Computer
  Vision (ICCV)}, pp.\  2556--2563, 2011.

\bibitem[Lan et~al.(2022)Lan, Yuan, Wang, Chen, Wang, Ma, and
  Zhu]{lan2022debiased}
Lan, X., Yuan, Y., Wang, X., Chen, L., Wang, Z., Ma, L., and Zhu, W.
\newblock {A Closer Look at Debiased Temporal Sentence Grounding in Videos:
  Dataset, Metric, and Approach}.
\newblock \emph{ACM Transactions on Multimedia Computing, Communications and
  Applications}, 2022.

\bibitem[Lei et~al.(2021)Lei, Berg, and Bansal]{lei2021momentdetr}
Lei, J., Berg, T.~L., and Bansal, M.
\newblock {QVHighlights: Detecting Moments and Highlights in Videos via Natural
  Language Queries}.
\newblock In \emph{Advances in Neural Information Processing Systems
  (NeurIPS)}, 2021.

\bibitem[Lei et~al.(2023)Lei, Berg, and Bansal]{lei2022singleframe}
Lei, J., Berg, T.~L., and Bansal, M.
\newblock {Revealing Single Frame Bias for Video-and-Language Learning}.
\newblock In \emph{Proceedings of the 61st Annual Meeting of the Association
  for Computational Linguistics (ACL)}, 2023.

\bibitem[Li et~al.(2024{\natexlab{a}})Li, Zhang, Guo, Zhang, Li, Zhang, Zhang,
  et~al.]{li2024llavaonevision}
Li, B., Zhang, Y., Guo, D., Zhang, R., Li, F., Zhang, H., Zhang, K., et~al.
\newblock {LLaVA-OneVision: Easy Visual Task Transfer}.
\newblock \emph{Transactions on Machine Learning Research}, 2024{\natexlab{a}}.

\bibitem[Li et~al.(2027)Li, Gou, and Cai]{li2027reze}
Li, B., Gou, C., and Cai, J.
\newblock {REZE: Recognition-Based Zero-Shot Extraction for Video Temporal
  Grounding}.
\newblock In \emph{Proceedings of the AAAI Conference on Artificial
  Intelligence}, 2027.
\newblock arXiv:2608.04480.

\bibitem[Li et~al.(2024{\natexlab{b}})Li, Wang, Yu, Zeng, Zhu, Huang, Gao, Li,
  et~al.]{li2024videochatflash}
Li, X., Wang, Y., Yu, J., Zeng, X., Zhu, Y., Huang, H., Gao, J., Li, K., et~al.
\newblock {VideoChat-Flash: Hierarchical Compression for Long-Context Video
  Modeling}.
\newblock \emph{arXiv preprint arXiv:2501.00574}, 2024{\natexlab{b}}.

\bibitem[Li et~al.(2025{\natexlab{a}})Li, Yan, Meng, Dong, Zeng, He, Wang,
  Qiao, Wang, and Wang]{li2025videochatr1}
Li, X., Yan, Z., Meng, D., Dong, L., Zeng, X., He, Y., Wang, Y., Qiao, Y.,
  Wang, Y., and Wang, L.
\newblock {VideoChat-R1: Enhancing Spatio-Temporal Perception via Reinforcement
  Fine-Tuning}.
\newblock \emph{arXiv preprint arXiv:2504.06958}, 2025{\natexlab{a}}.

\bibitem[Li et~al.(2025{\natexlab{b}})Li, Cheng, Jia, Kuang, Jiao, Hou,
  et~al.]{li2025tempsamp}
Li, Y., Cheng, J., Jia, S., Kuang, H., Jiao, S., Hou, Q., et~al.
\newblock {TempSamp-R1: Effective Temporal Sampling with Reinforcement
  Fine-Tuning for Video LLMs}.
\newblock In \emph{Advances in Neural Information Processing Systems
  (NeurIPS)}, 2025{\natexlab{b}}.
\newblock arXiv:2509.18056.

\bibitem[Li et~al.(2025{\natexlab{c}})Li, Di, Zhai, Huang, Wang, and
  Xie]{li2025unitime}
Li, Z., Di, S., Zhai, Z., Huang, W., Wang, Y., and Xie, W.
\newblock {Universal Video Temporal Grounding with Generative Multi-modal Large
  Language Models}.
\newblock In \emph{Advances in Neural Information Processing Systems
  (NeurIPS)}, 2025{\natexlab{c}}.

\bibitem[Lin et~al.(2023)Lin, Zhang, Chen, Pramanick, Gao, Wang, Yan, and
  Shou]{lin2023univtg}
Lin, K.~Q., Zhang, P., Chen, J., Pramanick, S., Gao, D., Wang, A.~J., Yan, R.,
  and Shou, M.~Z.
\newblock {UniVTG: Towards Unified Video-Language Temporal Grounding}.
\newblock In \emph{Proceedings of the IEEE/CVF International Conference on
  Computer Vision (ICCV)}, pp.\  2794--2804, 2023.

\bibitem[Liu et~al.(2022)Liu, Qu, and Hu]{liu2022reducing}
Liu, D., Qu, X., and Hu, W.
\newblock {Reducing the Vision and Language Bias for Temporal Sentence
  Grounding}.
\newblock In \emph{Proceedings of the 30th ACM International Conference on
  Multimedia (MM)}, pp.\  4092--4101, 2022.

\bibitem[Liu et~al.(2024{\natexlab{a}})Liu, Li, Liu, Wang, Ren, Li, Chen, Sun,
  and Hou]{liu2024tempcompass}
Liu, Y., Li, S., Liu, Y., Wang, Y., Ren, S., Li, L., Chen, S., Sun, X., and
  Hou, L.
\newblock {TempCompass: Do Video LLMs Really Understand Videos?}
\newblock In \emph{Findings of the Association for Computational Linguistics:
  ACL 2024}, 2024{\natexlab{a}}.

\bibitem[Liu et~al.(2024{\natexlab{b}})Liu, Ma, Qi, Wu, Shan, and
  Chen]{liu2024etbench}
Liu, Y., Ma, Z., Qi, Z., Wu, Y., Shan, Y., and Chen, C.~W.
\newblock {E.T. Bench: Towards Open-Ended Event-Level Video-Language
  Understanding}.
\newblock In \emph{Advances in Neural Information Processing Systems (NeurIPS),
  Datasets and Benchmarks Track}, 2024{\natexlab{b}}.

\bibitem[{Moonshot AI}(2026)]{moonshot2026kimik31}
{Moonshot AI}.
\newblock {Kimi K3.1 Pro Tech Blog: Advancing Open Intelligence}.
\newblock \url{https://www.kimi.ai/blog/kimi-k3-1-pro}, 2026.
\newblock Accessed December 2026.

\bibitem[Murphy(1988)]{murphy1988skill}
Murphy, A.~H.
\newblock {Skill Scores Based on the Mean Square Error and Their Relationships
  to the Correlation Coefficient}.
\newblock \emph{Monthly Weather Review}, 116\penalty0 (12):\penalty0
  2417--2424, 1988.

\bibitem[Nan et~al.(2021)Nan, Qiao, Xiao, Liu, Leng, Zhang, and
  Lu]{nan2021interventional}
Nan, G., Qiao, R., Xiao, Y., Liu, J., Leng, S., Zhang, H., and Lu, W.
\newblock {Interventional Video Grounding with Dual Contrastive Learning}.
\newblock In \emph{Proceedings of the IEEE/CVF Conference on Computer Vision
  and Pattern Recognition (CVPR)}, 2021.

\bibitem[Northcutt et~al.(2021)Northcutt, Athalye, and
  Mueller]{northcutt2021labelerrors}
Northcutt, C.~G., Athalye, A., and Mueller, J.
\newblock {Pervasive Label Errors in Test Sets Destabilize Machine Learning
  Benchmarks}.
\newblock In \emph{Advances in Neural Information Processing Systems (NeurIPS),
  Datasets and Benchmarks Track}, 2021.

\bibitem[Ok \& Lee(2026)Ok and Lee]{ok2026tempcore}
Ok, H. and Lee, J.
\newblock {TempCore: Are Video QA Benchmarks Temporally Grounded?}
\newblock In \emph{Proceedings of the Conference on Empirical Methods in
  Natural Language Processing (EMNLP)}, 2026.
\newblock arXiv:2509.01167.

\bibitem[Otani et~al.(2019)Otani, Nakashima, Rahtu, and
  Heikkil{\"a}]{otani2019summaries}
Otani, M., Nakashima, Y., Rahtu, E., and Heikkil{\"a}, J.
\newblock {Rethinking the Evaluation of Video Summaries}.
\newblock In \emph{Proceedings of the IEEE/CVF Conference on Computer Vision
  and Pattern Recognition (CVPR)}, 2019.

\bibitem[Otani et~al.(2020)Otani, Nakashima, Rahtu, and
  Heikkil{\"a}]{otani2020moment}
Otani, M., Nakashima, Y., Rahtu, E., and Heikkil{\"a}, J.
\newblock {Uncovering Hidden Challenges in Query-Based Video Moment Retrieval}.
\newblock In \emph{British Machine Vision Conference (BMVC)}, 2020.

\bibitem[Poliak et~al.(2018)Poliak, Naradowsky, Haldar, Rudinger, and
  Durme]{poliak2018hypothesis}
Poliak, A., Naradowsky, J., Haldar, A., Rudinger, R., and Durme, B.~V.
\newblock {Hypothesis Only Baselines in Natural Language Inference}.
\newblock In \emph{Proceedings of the Joint Conference on Lexical and
  Computational Semantics (*SEM)}, pp.\  180--191, 2018.

\bibitem[Qian et~al.(2024)Qian, Li, Wu, Ye, Fei, Chua, Zhuang, and
  Tang]{qian2024momentor}
Qian, L., Li, J., Wu, Y., Ye, Y., Fei, H., Chua, T.-S., Zhuang, Y., and Tang,
  S.
\newblock {Momentor: Advancing Video Large Language Model with Fine-Grained
  Temporal Reasoning}.
\newblock In \emph{Proceedings of the 41st International Conference on Machine
  Learning (ICML)}, 2024.

\bibitem[{Qwen Team}(2026)]{qwen2026qwen35}
{Qwen Team}.
\newblock {Qwen3.5: Towards Native Multimodal Agents}.
\newblock \url{https://qwen.ai/blog?id=qwen3.5}, 2026.
\newblock Accessed December 2026.

\bibitem[Recht et~al.(2019)Recht, Roelofs, Schmidt, and
  Shankar]{recht2019imagenet}
Recht, B., Roelofs, R., Schmidt, L., and Shankar, V.
\newblock {Do ImageNet Classifiers Generalize to ImageNet?}
\newblock In \emph{Proceedings of the 36th International Conference on Machine
  Learning (ICML)}, pp.\  5389--5400, 2019.

\bibitem[Regneri et~al.(2013)Regneri, Rohrbach, Wetzel, Thater, Schiele, and
  Pinkal]{regneri2013tacos}
Regneri, M., Rohrbach, M., Wetzel, D., Thater, S., Schiele, B., and Pinkal, M.
\newblock {Grounding Action Descriptions in Videos}.
\newblock \emph{Transactions of the Association for Computational Linguistics},
  1:\penalty0 25--36, 2013.

\bibitem[Ren et~al.(2024)Ren, Yao, Li, Sun, and Hou]{ren2024timechat}
Ren, S., Yao, L., Li, S., Sun, X., and Hou, L.
\newblock {TimeChat: A Time-sensitive Multimodal Large Language Model for Long
  Video Understanding}.
\newblock In \emph{Proceedings of the IEEE/CVF Conference on Computer Vision
  and Pattern Recognition (CVPR)}, 2024.

\bibitem[Sarfraz et~al.(2021)Sarfraz, Murray, Sharma, Diba, Gool, and
  Stiefelhagen]{sarfraz2021twfinch}
Sarfraz, M.~S., Murray, N., Sharma, V., Diba, A., Gool, L.~V., and
  Stiefelhagen, R.
\newblock {Temporally-Weighted Hierarchical Clustering for Unsupervised Action
  Segmentation}.
\newblock In \emph{Proceedings of the IEEE/CVF Conference on Computer Vision
  and Pattern Recognition (CVPR)}, 2021.

\bibitem[Seo \& Kim(2026)Seo and Kim]{extremewhen2026}
Seo, S. and Kim, G.
\newblock {Natural-Language Temporal Grounding in Hour-Long Videos is a Search
  Problem: A Benchmark and Empirical Decomposition}.
\newblock In \emph{Proceedings of the 2026 Conference on Empirical Methods in
  Natural Language Processing (EMNLP)}, 2026.

\bibitem[Shao et~al.(2020)Shao, Zhao, Dai, and Lin]{shao2020tapos}
Shao, D., Zhao, Y., Dai, B., and Lin, D.
\newblock {Intra- and Inter-Action Understanding via Temporal Action Parsing}.
\newblock In \emph{Proceedings of the IEEE/CVF Conference on Computer Vision
  and Pattern Recognition (CVPR)}, 2020.

\bibitem[Shen et~al.(2025)Shen, Chen, Wang, Elhoseiny, and
  Hachiuma]{shen2025zoomzero}
Shen, X., Chen, M.-H., Wang, Y.-C.~F., Elhoseiny, M., and Hachiuma, R.
\newblock {Zoom-Zero: Reinforced Coarse-to-Fine Video Understanding via
  Temporal Zoom-in}.
\newblock \emph{arXiv preprint arXiv:2512.14273}, 2025.

\bibitem[Shou et~al.(2021)Shou, Lei, Wang, Ghadiyaram, and
  Feiszli]{shou2021gebd}
Shou, M.~Z., Lei, S.~W., Wang, W., Ghadiyaram, D., and Feiszli, M.
\newblock {Generic Event Boundary Detection: A Benchmark for Event
  Segmentation}.
\newblock In \emph{Proceedings of the IEEE/CVF International Conference on
  Computer Vision (ICCV)}, 2021.

\bibitem[Soldan et~al.(2022)Soldan, Pardo, Alc{\'a}zar, Heilbron, Zhao,
  Giancola, and Ghanem]{soldan2022mad}
Soldan, M., Pardo, A., Alc{\'a}zar, J.~L., Heilbron, F.~C., Zhao, C., Giancola,
  S., and Ghanem, B.
\newblock {MAD: A Scalable Dataset for Language Grounding in Videos from Movie
  Audio Descriptions}.
\newblock In \emph{Proceedings of the IEEE/CVF Conference on Computer Vision
  and Pattern Recognition (CVPR)}, 2022.

\bibitem[Song et~al.(2026)Song, Xu, Yang, Chai, and Gu]{videoindex2026}
Song, E., Xu, Y., Yang, S., Chai, W., and Gu, J.
\newblock {Video-Index: A Curated Meta-Benchmark for Video Understanding}.
\newblock \emph{arXiv preprint arXiv:2610.00960}, 2026.

\bibitem[Tan et~al.(2022)Tan, Wang, Wu, and Wang]{tan2023temporalperceiver}
Tan, J., Wang, Y., Wu, G., and Wang, L.
\newblock {Temporal Perceiver: A General Architecture for Arbitrary Boundary
  Detection}.
\newblock \emph{IEEE Transactions on Pattern Analysis and Machine
  Intelligence}, 2022.

\bibitem[Tang et~al.(2022)Tang, Liu, Qian, Wu, and Wang]{tang2022ddm}
Tang, J., Liu, Z., Qian, C., Wu, W., and Wang, L.
\newblock {Progressive Attention on Multi-Level Dense Difference Maps for
  Generic Event Boundary Detection}.
\newblock In \emph{Proceedings of the IEEE/CVF Conference on Computer Vision
  and Pattern Recognition (CVPR)}, 2022.

\bibitem[{Vidi Team}(2025{\natexlab{a}})]{vidi2025}
{Vidi Team}.
\newblock {Vidi: Large Multimodal Models for Video Understanding and Editing}.
\newblock \emph{arXiv preprint arXiv:2504.15681}, 2025{\natexlab{a}}.

\bibitem[{Vidi Team}(2025{\natexlab{b}})]{vidi2025v2}
{Vidi Team}.
\newblock {Vidi2.5: Large Multimodal Models for Video Understanding and
  Creation}.
\newblock \emph{arXiv preprint arXiv:2511.19529}, 2025{\natexlab{b}}.

\bibitem[Wang et~al.(2024{\natexlab{a}})Wang, Xu, Cheng, Diao, Zhou, Cao, Wang,
  Ge, and Huang]{wang2024groundedvideollm}
Wang, H., Xu, Z., Cheng, Y., Diao, S., Zhou, Y., Cao, Y., Wang, Q., Ge, W., and
  Huang, L.
\newblock {Grounded-VideoLLM: Sharpening Fine-grained Temporal Grounding in
  Video Large Language Models}.
\newblock \emph{arXiv preprint arXiv:2410.03290}, 2024{\natexlab{a}}.

\bibitem[Wang et~al.(2025{\natexlab{a}})Wang, Gao, Gu, Pu, Cui, Wei,
  et~al.]{wang2025internvl35}
Wang, W., Gao, Z., Gu, L., Pu, H., Cui, L., Wei, X., et~al.
\newblock {InternVL3.5: Advancing Open-Source Multimodal Models in Versatility,
  Reasoning, and Efficiency}.
\newblock \emph{arXiv preprint arXiv:2508.18265}, 2025{\natexlab{a}}.

\bibitem[Wang et~al.(2021)Wang, Liu, Mei, and Luo]{wang2021coseg}
Wang, X., Liu, J., Mei, T., and Luo, J.
\newblock {CoSeg: Cognitively Inspired Unsupervised Generic Event
  Segmentation}.
\newblock \emph{arXiv preprint arXiv:2109.15170}, 2021.

\bibitem[Wang et~al.(2024{\natexlab{b}})Wang, Meng, Liang, Wang, Liu, and
  Zhao]{wang2024hawkeye}
Wang, Y., Meng, X., Liang, J., Wang, Y., Liu, Q., and Zhao, D.
\newblock {HawkEye: Training Video-Text LLMs for Grounding Text in Videos}.
\newblock \emph{arXiv preprint arXiv:2403.10228}, 2024{\natexlab{b}}.

\bibitem[Wang et~al.(2025{\natexlab{b}})Wang, Wang, Xu, Du, Lin, Xiao, Yue, Ju,
  Zhang, Yang, Fang, He, Luo, Wang, Lin, Luan, and Jin]{wang2025timer1}
Wang, Y., Wang, Z., Xu, B., Du, Y., Lin, K., Xiao, Z., Yue, Z., Ju, J., Zhang,
  L., Yang, D., Fang, X., He, Z., Luo, Z., Wang, W., Lin, J., Luan, J., and
  Jin, Q.
\newblock {Time-R1: Post-Training Large Vision Language Model for Temporal
  Video Grounding}.
\newblock In \emph{Advances in Neural Information Processing Systems
  (NeurIPS)}, 2025{\natexlab{b}}.

\bibitem[Wu et~al.(2024)Wu, Liu, Qiao, and Sun]{wu2024dibs}
Wu, H., Liu, H., Qiao, Y., and Sun, X.
\newblock {DIBS: Enhancing Dense Video Captioning with Unlabeled Videos via
  Pseudo Boundary Enrichment and Online Refinement}.
\newblock In \emph{Proceedings of the IEEE/CVF Conference on Computer Vision
  and Pattern Recognition (CVPR)}, 2024.
\newblock arXiv:2404.02755.

\bibitem[Wu \& Keogh(2021)Wu and Keogh]{wu2021tsadflawed}
Wu, R. and Keogh, E.~J.
\newblock {Current Time Series Anomaly Detection Benchmarks are Flawed and are
  Creating the Illusion of Progress}.
\newblock \emph{IEEE Transactions on Knowledge and Data Engineering}, 2021.

\bibitem[Wu et~al.(2025)Wu, Hu, Sun, Zhou, Zhu, Rao, Schiele, and
  Yang]{wu2024numberit}
Wu, Y., Hu, X., Sun, Y., Zhou, Y., Zhu, W., Rao, F., Schiele, B., and Yang, X.
\newblock {Number it: Temporal Grounding Videos like Flipping Manga}.
\newblock In \emph{Proceedings of the IEEE/CVF Conference on Computer Vision
  and Pattern Recognition (CVPR)}, 2025.

\bibitem[Xiao et~al.(2024)Xiao, Yao, Li, and Chua]{xiao2024nextgqa}
Xiao, J., Yao, A., Li, Y., and Chua, T.~S.
\newblock {Can I Trust Your Answer? Visually Grounded Video Question
  Answering}.
\newblock In \emph{Proceedings of the IEEE/CVF Conference on Computer Vision
  and Pattern Recognition (CVPR)}, 2024.

\bibitem[{Xiaomi LLM-Core Team}(2025)]{xiaomi2025mimovl}
{Xiaomi LLM-Core Team}.
\newblock {MiMo-VL Technical Report}.
\newblock \emph{arXiv preprint arXiv:2506.03569}, 2025.

\bibitem[Yang et~al.(2021)Yang, Feng, Ji, Wang, and Chua]{yang2021deconfounded}
Yang, X., Feng, F., Ji, W., Wang, M., and Chua, T.-S.
\newblock {Deconfounded Video Moment Retrieval with Causal Intervention}.
\newblock In \emph{Proceedings of the 44th International ACM SIGIR Conference
  on Research and Development in Information Retrieval (SIGIR)}, pp.\  1--10,
  2021.

\bibitem[Yang et~al.(2025)Yang, Yu, Zhao, Lu, and Bai]{yang2025timeexpert}
Yang, Z., Yu, Y., Zhao, Y., Lu, S., and Bai, S.
\newblock {TimeExpert: An Expert-Guided Video LLM for Video Temporal
  Grounding}.
\newblock In \emph{Proceedings of the IEEE/CVF International Conference on
  Computer Vision (ICCV)}, 2025.

\bibitem[Yuan et~al.(2025)Yuan, Ni, Liu, Wang, Zhou, Liang, Zhao, Cao, Dou, and
  Wen]{yuan2025momentseeker}
Yuan, H., Ni, J., Liu, Z., Wang, Y., Zhou, J., Liang, Z., Zhao, B., Cao, Z.,
  Dou, Z., and Wen, J.-R.
\newblock {MomentSeeker: A Task-Oriented Benchmark For Long-Video Moment
  Retrieval}.
\newblock In \emph{Advances in Neural Information Processing Systems
  (NeurIPS)}, 2025.

\bibitem[Yuan et~al.(2021)Yuan, Lan, Wang, Chen, Wang, and Zhu]{yuan2021closer}
Yuan, Y., Lan, X., Wang, X., Chen, L., Wang, Z., and Zhu, W.
\newblock {A Closer Look at Temporal Sentence Grounding in Videos: Dataset and
  Metric}.
\newblock In \emph{Proceedings of the 2nd International Workshop on
  Human-centric Multimedia Analysis (ACM MM Workshops)}, 2021.

\bibitem[Zeng et~al.(2025)Zeng, Li, Wang, Li, Jiang, Yan, Li, Shi, Yue, Wang,
  Wang, Qiao, and Wang]{zeng2024timesuite}
Zeng, X., Li, K., Wang, C., Li, X., Jiang, T., Yan, Z., Li, S., Shi, Y., Yue,
  Z., Wang, Y., Wang, Y., Qiao, Y., and Wang, L.
\newblock {TimeSuite: Improving MLLMs for Long Video Understanding via Grounded
  Tuning}.
\newblock In \emph{International Conference on Learning Representations
  (ICLR)}, 2025.

\bibitem[Zhang et~al.(2021)Zhang, Sun, Jing, and Zhou]{zhang2021debiasing}
Zhang, H., Sun, A., Jing, W., and Zhou, J.~T.
\newblock {Towards Debiasing Temporal Sentence Grounding in Video}.
\newblock \emph{arXiv preprint arXiv:2111.04321}, 2021.

\bibitem[Zhang et~al.(2026)Zhang, Wang, Ge, Ge, Li, and
  Wang]{zhang2025timelens}
Zhang, J., Wang, T., Ge, Y., Ge, Y., Li, X., and Wang, L.
\newblock {TimeLens: Rethinking Video Temporal Grounding with Multimodal LLMs}.
\newblock In \emph{Proceedings of the IEEE/CVF Conference on Computer Vision
  and Pattern Recognition (CVPR)}, pp.\  10419--10429, 2026.

\bibitem[Zheng et~al.(2026)Zheng, Yin, Yang, Peng, and Liu]{zheng2026taro}
Zheng, M., Yin, Z., Yang, Y., Peng, Y., and Liu, Y.
\newblock {Temporal-Aware Reasoning Optimization for Video Temporal Grounding}.
\newblock In \emph{Proceedings of the International Conference on Machine
  Learning (ICML)}, 2026.
\newblock arXiv:2606.09248.

\bibitem[Zheng et~al.(2024{\natexlab{a}})Zheng, He, Yang, and
  Li]{zheng2024dybdet}
Zheng, Z., He, L., Yang, L., and Li, F.
\newblock {Fine-grained Dynamic Network for Generic Event Boundary Detection}.
\newblock In \emph{European Conference on Computer Vision (ECCV)},
  2024{\natexlab{a}}.

\bibitem[Zheng et~al.(2024{\natexlab{b}})Zheng, Zhang, Wang, Song, Huang, and
  Yang]{zheng2024efficientgebd}
Zheng, Z., Zhang, Z., Wang, Y., Song, S., Huang, G., and Yang, L.
\newblock {Rethinking the Architecture Design for Efficient Generic Event
  Boundary Detection}.
\newblock In \emph{Proceedings of the 32nd ACM International Conference on
  Multimedia}, 2024{\natexlab{b}}.

\bibitem[Zhou et~al.(2021)Zhou, Zhang, Luo, Chen, and Hu]{zhou2021embracing}
Zhou, H., Zhang, C., Luo, Y., Chen, Y., and Hu, C.
\newblock {Embracing Uncertainty: Decoupling and De-bias for Robust Temporal
  Grounding}.
\newblock In \emph{Proceedings of the IEEE/CVF Conference on Computer Vision
  and Pattern Recognition (CVPR)}, pp.\  8445--8454, 2021.

\bibitem[Zhou et~al.(2018)Zhou, Xu, and Corso]{zhou2018youcook2}
Zhou, L., Xu, C., and Corso, J.~J.
\newblock {Towards Automatic Learning of Procedures from Web Instructional
  Videos}.
\newblock In \emph{Proceedings of the AAAI Conference on Artificial
  Intelligence}, 2018.

\bibitem[Zhu et~al.(2026)Zhu, Fang, Fu, Zhang, Wei, Pan, et~al.]{zhu2026mesd}
Zhu, W., Fang, H., Fu, H., Zhang, Y., Wei, X., Pan, Z., et~al.
\newblock {MeSD: Multi-Evidence Self-Distillation for VideoLLM}.
\newblock \emph{arXiv preprint arXiv:2610.06342}, 2026.

\end{thebibliography}
\end{document}